%% file: main.tex
\PassOptionsToPackage{table}{xcolor}
\pdfoutput=1
\documentclass{article}
\usepackage{iclr2027_conference,times}
\input{math_commands.tex}

\usepackage[T1]{fontenc}
\usepackage{amsmath,amssymb,amsthm,mathtools}
\usepackage{booktabs,multirow,array}
\usepackage{graphicx}
\usepackage{xcolor}
\usepackage{algorithm}
\usepackage{algpseudocode}
\usepackage{tikz}
\usepackage{placeins}  %
\usetikzlibrary{arrows.meta,decorations.pathreplacing,positioning,calc,fit}
\usepackage{hyperref}
\definecolor{paperlink}{HTML}{183F8A}
\hypersetup{colorlinks=true,allcolors=paperlink,pdfborder={0 0 0}}
\usepackage{url}
\usepackage[capitalise,nameinlink]{cleveref}

\definecolor{cgAccent}{HTML}{2A78D6}
\definecolor{cgFail}{HTML}{EB6834}
\definecolor{cgOk}{HTML}{2E9E5B}
\definecolor{cgOkText}{HTML}{166B39}
\definecolor{cgFailText}{HTML}{AD4519}
\algrenewcommand{\algorithmiccomment}[1]{\hfill{\color{black!78}\footnotesize$\triangleright$~#1}}
\newcommand{\method}{ExactTTO}
\newcommand{\Pending}[1]{\textcolor{red}{[#1]}\typeout{PENDING: #1}}
\definecolor{revcol}{HTML}{183F8A}  %
\newif\ifrevhl \revhlfalse
\newcommand{\rev}[1]{\ifrevhl{\color{revcol}#1}\else#1\fi}
\definecolor{revcolb}{HTML}{7A1E6E}
\newcommand{\revb}[1]{\ifrevhl{\color{revcolb}#1}\else#1\fi}

\newtheorem{theorem}{Theorem}
\newtheorem{proposition}{Proposition}
\newtheorem{lemma}{Lemma}

\theoremstyle{definition}

\theoremstyle{remark}

\newcommand{\qref}{q_i^{\mathrm{ref}}}
\newcommand{\dq}{\Delta q_i}
\newcommand{\head}{H_{di}}
\newcommand{\jstar}{j^\star}
\newcommand{\fl}{\mathrm{fl}}

\input{numbers/iclr_numbers}

\input{numbers/iclr_v2_numbers}
\input{numbers/iclr_v3_numbers}

\input{numbers/rebuttal_numbers}

\input{numbers/lean_numbers}
\input{numbers/pending_placeholders}

\title{Exact, Batch-Invariant and Fast Test-Time\\Query Optimization for Late-Interaction\\Retrieval}

\iclrfinalcopy
\input{authors.tex}

\begin{document}
\maketitle
\suppressfloats[t]  %

\input{sections/abstract}
\input{sections/intro}
\input{sections/setup}
\input{sections/theory}
\input{sections/tensorcore}
\input{sections/system}
\input{sections/experiments}

\input{sections/related}
\input{sections/conclusion}
\input{sections/statements}

\bibliography{refs}
\bibliographystyle{iclr2027_conference}

\appendix
\input{sections/appendix}

\end{document}

%% file: math_commands.tex
\usepackage{amsmath,amsfonts,bm}

\def\eqref#1{equation~\ref{#1}}

\def\1{\bm{1}}

\DeclareMathAlphabet{\mathsfit}{\encodingdefault}{\sfdefault}{m}{sl}
\SetMathAlphabet{\mathsfit}{bold}{\encodingdefault}{\sfdefault}{bx}{n}

%% file: numbers/iclr_numbers.tex
\newcommand{\LamMinusOne}{4.11{\times}10^{-6}}
\newcommand{\EpsCoef}{3.05{\times}10^{-5}}
\newcommand{\RhoTwentyFive}{1.228}
\newcommand{\RhoHundred}{2.243}
\newcommand{\RhoTwoHundred}{3.096}

\newcommand{\EtGraphOldCertOverFlashQ}{1.26}

\newcommand{\HierQueries}{32}

\newcommand{\PadShare}{23.4}
\newcommand{\PadQueryShare}{85.9}

\newcommand{\VfCases}{36}

\newcommand{\VfCertOverVtwo}{1.53}
\newcommand{\VfDenseOverVtwo}{1.35}

\newcommand{\PatchLrBCost}{5.2}
\newcommand{\PatchLrBGapRadius}{13.9}
\newcommand{\PatchLrBOracle}{3.8}

\newcommand{\PatchLrCCost}{36.2}
\newcommand{\PatchLrCGapRadius}{72.4}
\newcommand{\PatchLrCOracle}{4.1}

\newcommand{\PatchLrDCost}{69.3}
\newcommand{\PatchLrDGapRadius}{85.3}
\newcommand{\PatchLrDOracle}{5.2}

%% file: numbers/iclr_v2_numbers.tex
\newcommand{\TcCoef}{1.69{\times}10^{-4}}
\newcommand{\TcAccumOurs}{6.1{\times}10^{-5}}
\newcommand{\TcAccumKm}{1.9{\times}10^{-5}}
\newcommand{\TcKmRatio}{3.2}

\newcommand{\SKhGsA}{0.16}

\newcommand{\SKhTfA}{6.01}

\newcommand{\SKhDfA}{5.30}

\newcommand{\SKhCtA}{9.19}
\newcommand{\SKhCtB}{6.90}

\newcommand{\SKhPagesA}{3.8}

\newcommand{\SKhPagesD}{84.5}

\newcommand{\VsixCases}{64}
\newcommand{\VsixSpeedLo}{0.51}
\newcommand{\VsixSpeedHi}{0.70}

\newcommand{\QNomQwVtwoBase}{60.4}

\newcommand{\QNomQwVtwoDelta}{$+$1.0}

\newcommand{\QNomLqVtwoDelta}{$+$4.9}

\newcommand{\QCbQwBeirTeacher}{49.2}

\newcommand{\QCbQwBeirDelta}{$+$10.2}

\newcommand{\QPairQw}{$+$0.05}
\newcommand{\QPairQwQueries}{4{,}523}
\newcommand{\QPairLq}{$-$0.20}

\newcommand{\QPoolNomQwVtwoDelta}{$-$0.4}

\newcommand{\TNomQwFiftyOursVsScorer}{1.22}

\newcommand{\TCbQwFiftyOursVsScorer}{0.85}

\newcommand{\DevTfSelDiffPct}{0.13}

\newcommand{\ExQueries}{7{,}688}

\newcommand{\ExCap}{96}
\newcommand{\ExTestTotal}{26{,}125}

\newcommand{\ExRelStoredSame}{100.0}
\newcommand{\ExQMargin}{81}
\newcommand{\ExRelTopPhrase}{equals that of GQR's released loop for every query}
\newcommand{\ExRelTopPhraseApp}{its final top-5 equals the twin's for every audited query}
\newcommand{\ExTfTop}{0.9}

\newcommand{\TcMeasRealPairsB}{1.2}
\newcommand{\TcMeasMax}{1.7{\times}10^{-6}}
\newcommand{\TcMeasSynMax}{2.5{\times}10^{-6}}
\newcommand{\TcMeasKmTimes}{7}
\newcommand{\TcMeasOursTimes}{24}
\newcommand{\OtParamUsDocVidore}{298}
\newcommand{\OtParamUsDocBeir}{231}
\newcommand{\OtCaptureMs}{161}
\newcommand{\OtAmortize}{32}
\newcommand{\LockAllTokensM}{57.6}

%% file: numbers/iclr_v3_numbers.tex
\newcommand{\FvCases}{39}
\newcommand{\FvExactChecks}{216}

\newcommand{\FvKernelRel}{1.6\times10^{-5}}
\newcommand{\FvKernelMix}{1.7\times10^{-7}}
\newcommand{\FvInvN}{192}
\newcommand{\FvInvOurs}{192}
\newcommand{\FvInvGqr}{96}
\newcommand{\FvInvGqrOld}{6}

\newcommand{\FvSemTopPhrase}{for all 219 queries}
\newcommand{\LNomQwEager}{30.5}

\newcommand{\LNomQwGqr}{0.78}

\newcommand{\LNomQwOurs}{0.73}

\newcommand{\SvOursOne}{1.03}

\newcommand{\SvOursTcMid}{2.51}

\newcommand{\SvTfVsOursTcMid}{1.67}

\newcommand{\SvOursTcBig}{3.05}

\newcommand{\SvOursTcVsIeeeBig}{3.95}

\newcommand{\SvTfVsOursTcBig}{1.50}

\newcommand{\SvNomQwOursTcBig}{3.88}

\newcommand{\SvCbQwOursTcBig}{2.87}

\newcommand{\InvGqrNotBig}{19.6}

\newcommand{\InvGqrRangeBig}{from 0.0\% (official ColNomic) to 100.0\% (ColBERTv2)}

\newcommand{\DetTimed}{528}
\newcommand{\DetOldGqr}{528}
\newcommand{\DetOldIeee}{528}
\newcommand{\DetOldTf}{528}
\newcommand{\DetOldGqrVsFused}{524}

\newcommand{\SvDevFlip}{4 of 44}
\newcommand{\SvDevPairRight}{all four of them}
\newcommand{\SvDevWorstX}{2.03}
\newcommand{\SvExactChecks}{8{,}346}
\newcommand{\SvSplits}{44}

\newcommand{\CeAvgBase}{37.1}
\newcommand{\CeAvgTto}{41.5}

\newcommand{\CeExactChecks}{568}
\newcommand{\CeExactQueries}{264}

\newcommand{\CeNdcgSigPhrase}{on all four datasets}

\newcommand{\CeGridLr}{\{1,2,5,10,20,50,100,200,500,1000\}\times10^{-3}}
\newcommand{\CeGridT}{\{5,10,15,20,25,30,40,50\}}
\newcommand{\CeBoundaryPhrase}{; FiQA selects the largest step count}
\newcommand{\CeOursVsGqrBig}{4.13}
\newcommand{\CeOursVsIeeeBig}{4.39}

\newcommand{\CeTfVsOursBig}{1.22}

\newcommand{\CeOursPhrase}{with the exact dense operator on every dataset, whose selected steps are large}
\newcommand{\StCases}{4}
\newcommand{\StQueries}{192}
\newcommand{\StGqrQ}{550}

\newcommand{\StIeeeQ}{960}

\newcommand{\StTfQ}{960}

\newcommand{\StDenseQ}{960}

\newcommand{\StDenseN}{960}
\newcommand{\StCertQ}{960}

\newcommand{\KfNomQwOursTcBig}{4.84}
\newcommand{\KfNomQwTfVsOursTcBig}{1.03}

\newcommand{\KfCbQwOursTcBig}{3.12}
\newcommand{\KfCbQwTfVsOursTcBig}{1.21}

\newcommand{\KfInvGqrNotBig}{0.7}

\newcommand{\SrOursTcBig}{3.04}

\newcommand{\SrOursTcVsIeeeBig}{3.87}

\newcommand{\SrTfVsOursTcBig}{1.53}

\newcommand{\SrInvGqrNotBig}{17.8}

\newcommand{\SrInvGqrTopParenBig}{none with another top-5}

\newcommand{\SrInvDenseNotBig}{0.0}

\newcommand{\SrInvCertNotBig}{0.0}

\newcommand{\SrRatioLo}{0.72}
\newcommand{\SrRatioHi}{1.30}
\newcommand{\SrWithinTen}{41 of 44}
\newcommand{\SrFaster}{all 44}
\newcommand{\SrMinSpeed}{1.77}
\newcommand{\SrRegret}{2.3}
\newcommand{\SrOverlap}{41.0}
\newcommand{\TbCases}{192}
\newcommand{\TbComparisonsM}{9.1}

\newcommand{\TbTiePairs}{1{,}184}
\newcommand{\TbFbLo}{1.8}
\newcommand{\TbFbHi}{3.9}
\newcommand{\TbInjShare}{3.1}
\newcommand{\TbManyRefreshLo}{83.4}
\newcommand{\TbManyRefreshHi}{100.0}
\newcommand{\TbOneRefresh}{39.7}
\newcommand{\TbManyCases}{48}
\newcommand{\TbManyCertFbLo}{2.4}
\newcommand{\TbManyCertFbHi}{3.1}
\newcommand{\SdPairs}{3{,}935}
\newcommand{\SdDevMin}{5}
\newcommand{\SdDevMax}{16}
\newcommand{\SdBestPct}{82.1}
\newcommand{\SdLossMean}{3.5}
\newcommand{\SdLossMax}{2.03}
\newcommand{\SdAgree}{34 of 44}
\newcommand{\SdWorstWhere}{ColPali on DocVQA}
\newcommand{\SdWorstBOne}{1.03}
\newcommand{\SdWorstBBig}{2.03}

\newcommand{\MxOursTcMid}{2.34}

\newcommand{\MxTfVsOursTcMid}{1.77}

\newcommand{\MxInvGqrNotMid}{19.6}

\newcommand{\MxInvDenseNotMid}{0.0}

\newcommand{\MxInvCertNotMid}{0.0}

\newcommand{\MxPadMixed}{14.7}
\newcommand{\MxPadGrouped}{5.2}
\newcommand{\MxPadBig}{19.5}
\newcommand{\DbSplits}{44}
\newcommand{\DbDevMin}{5}
\newcommand{\DbDevMax}{16}

\newcommand{\DbBatchRight}{38}
\newcommand{\DbBatchLoss}{1.4}
\newcommand{\DbBatchLossMax}{26.6}

\newcommand{\DbSingleRight}{35}
\newcommand{\DbSingleLoss}{2.5}
\newcommand{\DbSingleLossMax}{31.1}

\newcommand{\DbAllRight}{34}
\newcommand{\DbAllLoss}{4.2}

\newcommand{\DbAllLossMaxX}{2.03}
\newcommand{\DbRandBatchRight}{39}

\newcommand{\DbRandSingleRight}{36}

\newcommand{\DbRandAllRight}{35}

%% file: numbers/rebuttal_numbers.tex
\newcommand{\DcN}{2{,}045}

\newcommand{\DcAgBatchTopHundred}{43}

\newcommand{\DcIeeeVsRefTopHundred}{40}

\newcommand{\DcAgReplayBits}{0}

\newcommand{\DcAgReplayTopHundredPct}{97.9}
\newcommand{\DcAgReplayMissTopHundredPct}{2.1}
\newcommand{\DcAgNoiseRelMaxPct}{2.2}
\newcommand{\DcAgNoiseMedMin}{1.5{\times}10^{-7}}
\newcommand{\DcAgNoiseMedMax}{5.1{\times}10^{-7}}

\newcommand{\DcTfVsFpTopTenOrdPct}{6.8}
\newcommand{\DcTfVsFpTopTenSet}{35}

\newcommand{\DcTfVsFpTopHundredOrdPct}{81.6}
\newcommand{\DcTfVsFpNdcgChanged}{8}
\newcommand{\DcTfVsFpNdcgMaxAbs}{0.18}

\newcommand{\DcTfVsFpTopHundredSetPct}{23.3}

\newcommand{\RgEpsAgMissedPct}{9.0}

\newcommand{\RgEpsTopHundred}{1{,}820}
\newcommand{\RgEpsTopTen}{262}

\newcommand{\RgStepAgMissedPct}{28.5}

\newcommand{\RgStepTopTen}{1{,}393}

\newcommand{\RgFixedBatchAgDetectedPct}{100.0}

\newcommand{\BiN}{2{,}782}

\newcommand{\BiVsFixedOne}{55.7}

\newcommand{\BiVsGqrMid}{4.54}

\newcommand{\BiVsIeeeBig}{19.9}
\newcommand{\BiVsFixedBig}{6.03}
\newcommand{\BiVsBmmTfBig}{1.89}
\newcommand{\BiVsBmmIeeeBig}{11.1}

\newcommand{\BiVsDenseBig}{1.19}

\newcommand{\TnN}{2{,}782}

\newcommand{\TnVsBmmBig}{4.76}

\newcommand{\TnVsFusedIeeeBig}{19.2}

\newcommand{\TnVsRecheckBig}{3.49}

\newcommand{\TnFusedTfFasterBig}{1.12}
\newcommand{\TnFallbackBfPct}{3.1}
\newcommand{\TnFallbackTfPct}{11.4}

\newcommand{\TnCoefRatio}{12}
\newcommand{\TnConfigsBmm}{48}
\newcommand{\TnConfigsFused}{72}
\newcommand{\BiProbeIeee}{1.8{\times}10^{-7}}
\newcommand{\BiProbeTf}{3.2{\times}10^{-4}}

\newcommand{\GrVsGqrBig}{3.37}
\newcommand{\GrVsGqrMid}{3.02}

\newcommand{\GrFreshVsGqrBig}{5.93}
\newcommand{\GrReplayVsGqrBig}{5.84}

\newcommand{\GrOursInputShareBigPct}{38.1}
\newcommand{\GrCaptureMs}{85}
\newcommand{\GrPrecomputeMs}{110}

\newcommand{\GrBitsChecks}{16{,}692}
\newcommand{\GrSingleVsGqrOne}{0.96}
\newcommand{\GrSingleFreshVsGqrOne}{1.03}

\newcommand{\GrSingleBits}{5{,}564}
\newcommand{\KbSplits}{44}

\newcommand{\KbDenseVerifyPct}{39}

\newcommand{\KbVerifyBlocks}{2}

\newcommand{\KbGemmBlocks}{136}
\newcommand{\KbCertifyBlocks}{15}

\newcommand{\KbRefreshBlocks}{120}
\newcommand{\KbFilterBlocks}{174}

\newcommand{\KbSmallCertCertifyPct}{25}

\newcommand{\KbSmallVerifyBlocks}{60}
\newcommand{\KbSmallRefreshBlocks}{384}

\newcommand{\KbStepUsGqr}{36}
\newcommand{\KbStepUsDense}{75}
\newcommand{\KbStepUsSmallDense}{35}

\newcommand{\KbStepUsSmallCertNoTest}{48}
\newcommand{\KbNoTestFaster}{11}
\newcommand{\KbNoTestGain}{1.03}
\newcommand{\KbNoTestGainMax}{1.59}
\newcommand{\WmPairsB}{1.3}
\newcommand{\WmMaxRatio}{2.5{\times}10^{-6}}
\newcommand{\WmBelowOurs}{24}

\newcommand{\EeNomEncodeOne}{80.7}

\newcommand{\EeNomTtoOne}{1.84}

\newcommand{\EeNomTotalOne}{83.9}
\newcommand{\EeNomGqrTotalOne}{83.9}
\newcommand{\EeNomShareOurs}{2.2}

\newcommand{\EeNomTotalBig}{7.20}
\newcommand{\EeNomGqrTotalBig}{8.16}

\newcommand{\HpMaxRatio}{1.6{\times}10^{-6}}
\newcommand{\HpBelowOurs}{38}
\newcommand{\HpPairsB}{2.6}
\newcommand{\HpLockTokensM}{8.6}
\newcommand{\HpBoundaryCompM}{9.1}
\newcommand{\HpServingN}{2{,}782}
\newcommand{\HpServingSplits}{44}
\newcommand{\HpDeployN}{8{,}180}
\newcommand{\HpTfSame}{0}
\newcommand{\HpAgSame}{6{,}135}
\newcommand{\HpVsGqrBig}{2.03}
\newcommand{\HpVsGqrMid}{1.01}

\newcommand{\TcGpuList}{the A100 and an H20 (Hopper)}
\newcommand{\HpSingleOne}{0.86}
\newcommand{\HpSingleBatchedOne}{0.45}
\newcommand{\HpSingleN}{2{,}782}

\newcommand{\DkVtwoGainOcr}{$+$4.9}
\newcommand{\DkVtwoGainDocling}{$+$3.2}
\newcommand{\DkVtwoCiLo}{$+$2.1}
\newcommand{\DkVtwoCiHi}{$+$4.3}

\newcommand{\DkVtwoTeachDocling}{52.6}

\newcommand{\DkEsgTeachOcr}{58.8}
\newcommand{\DkEsgTeachDocling}{46.6}
\newcommand{\DkEsghGainOcr}{$+$5.6}
\newcommand{\DkEsghGainDocling}{$+$0.9}
\newcommand{\DkEsghTeachOcr}{66.4}
\newcommand{\DkEsghTeachDocling}{56.4}

%% file: numbers/lean_numbers.tex
\newcommand{\LnBeatsTfBig}{39}
\newcommand{\LnCertDenseBigCb}{0.69}
\newcommand{\LnCertDenseBigNomClean}{1.88}
\newcommand{\LnCertDenseBigNomOff}{1.02}
\newcommand{\LnCertDenseBigPali}{1.42}
\newcommand{\LnCertDenseFaster}{31}
\newcommand{\LnCertDenseMax}{2.77}
\newcommand{\LnCertDenseMedian}{1.28}
\newcommand{\LnCertDenseMin}{0.67}
\newcommand{\LnCertDenseOldFaster}{19}
\newcommand{\LnCertDenseOldMedian}{0.89}
\newcommand{\LnCertDenseSmallEtaMedian}{1.92}
\newcommand{\LnCertEightOverFourBig}{0.73}
\newcommand{\LnCertLargeEtaN}{7}
\newcommand{\LnCertNearTieBig}{0.96}
\newcommand{\LnCertNearTieN}{1}
\newcommand{\LnCertSlowZero}{5}

\newcommand{\LnChoiceCert}{10}

\newcommand{\LnDevbatchChoiceCert}{25}
\newcommand{\LnDevbatchRight}{38}
\newcommand{\LnDevbatchVsGqrBig}{6.88}
\newcommand{\LnDevbatchVsGqrSixteen}{4.67}
\newcommand{\LnFallbackDenseMedPct}{0.03}
\newcommand{\LnHpLockPairs}{27.7}
\newcommand{\LnHpN}{2{,}782}
\newcommand{\LnHpVsGqrBig}{4.46}
\newcommand{\LnHpVsGqrOne}{0.92}
\newcommand{\LnHpVsGqrSixteen}{2.01}

\newcommand{\LnInvQueries}{2{,}782}
\newcommand{\LnLockCalls}{13{,}887}
\newcommand{\LnLockPairs}{27.7}
\newcommand{\LnNewOracleBig}{7.06}
\newcommand{\LnNewOverIeeeBig}{7.69}

\newcommand{\LnNewOverOldBig}{1.94}
\newcommand{\LnNewOverOldBigCb}{1.29}

\newcommand{\LnNewOverTfBig}{1.29}

\newcommand{\LnNewOverTfSixteen}{1.07}
\newcommand{\LnNewThreeVsGqrBig}{5.99}

\newcommand{\LnNewVsGqrBig}{5.93}

\newcommand{\LnNewVsGqrOne}{1.04}
\newcommand{\LnNewVsGqrSixteen}{4.53}

\newcommand{\LnRefreshCertEightMed}{18}
\newcommand{\LnRefreshCertFourMed}{39}
\newcommand{\LnRuleRight}{23}
\newcommand{\LnSimFbOnePct}{1.8}
\newcommand{\LnSimFbTwoPct}{0.09}
\newcommand{\LnSimRefreshBothFour}{41}
\newcommand{\LnSimRefreshBothNine}{18}
\newcommand{\LnSimRefreshRelFour}{54}
\newcommand{\LnSimRefreshRelNine}{25}
\newcommand{\LnSplits}{44}

\newcommand{\LnZeroRefreshHi}{98}
\newcommand{\LnZeroRefreshLo}{68}

%% file: numbers/pending_placeholders.tex
\providecommand{\FloatBarrier}{\Pending{FloatBarrier}}

%% file: authors.tex
\author{%
  Chenyu Wang$^{1,2,}$\thanks{Equal contribution.}\hphantom{$^{\ast}$}\qquad
  Yi Liu$^{3,}$\footnotemark[1]\hphantom{$^{\ast}$}\qquad
  Baoqing Li$^{1}$\qquad
  Min Tu$^{1,4}$\\
  \normalfont $^{1}$Shanghai Institute of Microsystem and Information Technology, Chinese Academy of Sciences\\
  \normalfont $^{2}$University of Chinese Academy of Sciences\quad $^{3}$Independent Researcher\\
  \normalfont $^{4}$Materials Genome Institute, Shanghai University}

%% file: sections/abstract.tex
\begin{abstract}
\rev{Test-time query optimization (TTO) refines a query embedding with a few gradient steps against a frozen candidate pool. With late-interaction retrievers, the outcome depends on how each step's scans are executed: TF32 tensor cores change maxima and selected vectors, and the batch shape can change the reduction order of FP32 matrix products, so the same request can return different rankings under different traffic or kernels. We present \method{}, an executor whose TTO runs are bitwise identical to a fixed-order FP32 reference and therefore independent of batching. Approximation only decides which products are computed: tensor cores filter candidates whose FP32 maxima are then recomputed exactly, certified working sets skip rescans that cannot change the result, and a fused loop applies each step's gradient and Adam update in a fixed order. Under the protocols of GQR and ReFIT on ViDoRe and BEIR, every query keeps its reference ranking under every batching we test, whereas switching FLASH-MaxSim from FP32 to TF32 reorders the full-corpus top-100 of $\DcTfVsFpTopHundredOrdPct\%$ of refined ReFIT queries and changes its membership for $\DcTfVsFpTopHundredSetPct\%$. On an A100 at batch size 64, \method{} serves \revb{$\LnNewVsGqrBig\times$} as many queries per second as GQR's FP32 scorer in the same fused loop\revb{,} $\TnVsBmmBig\times$ as many as a tuned batch-invariant FP32 matrix product \revb{and $\LnNewOverTfBig\times$ as many as FLASH-MaxSim's inexact TF32 path}.}
\end{abstract}

%% file: sections/intro.tex
\section{Introduction}
\label{sec:intro}

Adapting a model to each input at inference time is now standard~\citep{sun2020ttt,wang2021tent,snell2024scaling}. In retrieval, test-time optimization (TTO) takes a few gradient steps on a query embedding so that its scores over a frozen candidate pool agree with a stronger or complementary signal~\citep{sung2023tour,reddy2023refit}. Guided Query Refinement (GQR) applies this to multimodal retrieval: a text retriever guides the multi-vector query of a vision retriever, which then matches models with much larger representations at a fraction of their cost~\citep{uzan2026gqr}.

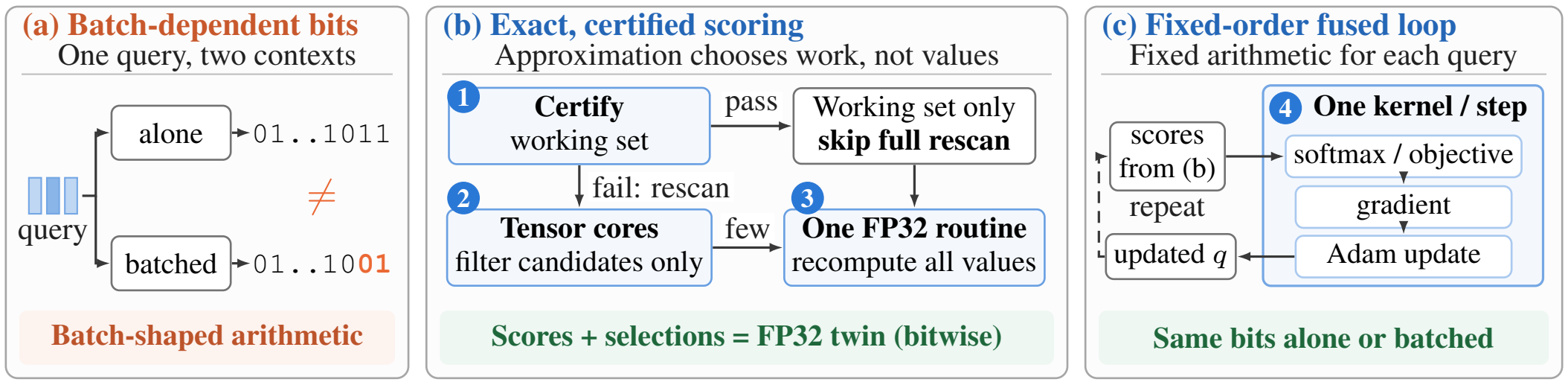
\begin{figure}[t]
\centering
\input{figs/overview}
\caption{\textbf{Exact, batch-invariant TTO} (schematic). (a) Served alone or in a batch, the same request can end with different bits: library matrix products choose their kernel and summation order by problem shape, and TF32 changes maxima and selected vectors. (b) \method{} lets approximation decide only \emph{which} products are computed: certificates skip rescans that cannot change the result, and tensor cores pick candidates that one fixed-order FP32 routine recomputes. (c) After scoring, one kernel per step applies each query's gradient and Adam update in a fixed order.}
\label{fig:overview}
\end{figure}

With late-interaction retrievers~\citep{khattab2020colbert,santhanam2022colbertv2,faysse2025colpali}, every TTO step rescans every vector of every candidate for every query token, and \textbf{how these scans are executed changes the result} (\cref{fig:overview}a). Tensor-core kernels make a scan cheaper~\citep{pony2026flashmaxsim}, but in TF32 they change maxima and sometimes the selected vector, which the gradient of MaxSim follows. Even FP32 is not one computation: library matrix products choose their kernel, and with it their summation order, by problem shape, and the shape includes the batch a request is served in. In batches of 64, GQR's own FP32 scorer changes the final scores of $\InvGqrNotBig\%$ of our test queries. \revb{A TTO result thus depends on both its implementation and its traffic, mirroring the batch-invariance problem in LLM inference}~\citep{he2025nondeterminism}.

\revb{This matters whenever a request is replayed or audited. Under ReFIT's objective on BEIR (\cref{sec:deploy}), replaying a batched request alone in GQR's autograd loop reproduces \DcAgReplayBits{} of \DcN{} refined queries and changes the top-100 for $\DcAgReplayMissTopHundredPct\%$. A per-query check against single-request outputs, set to avoid false alarms from batching, misses $\RgEpsAgMissedPct\%$ of the queries altered by a different Adam $\epsilon$ and $\RgStepAgMissedPct\%$ of those altered by a missing step, which changes every top-100. Dataset-level checks and reruns of the production batch catch both, whereas exact replay flags every changed query at zero tolerance. Batch invariance suffices to replay a request with the same kernel. A shared FP32 reference also lets us switch kernels with the request shape and preserve every bit.} \textbf{Can bitwise-exact, batch-invariant TTO be fast on tensor cores?}

We answer yes with \method{}, built on one principle: \emph{approximation may decide which products are computed, never their values}, and every operation that follows runs in a fixed order. A TTO run is then \emph{exact}, i.e., bitwise identical at every step to a full FP32 computation with a fixed summation order, and \emph{batch-invariant}. \rev{Three components implement it; \revb{exact tensor-core maxima give most of the batched speedup, and certification adds to it in most of our settings}.}
\begin{itemize}
\item \rev{\textbf{A fixed-order reference and a fused, batch-invariant loop} (\cref{sec:system}). One FP32 routine computes every value that leaves a scoring operator, and one kernel per step computes every query's gradient and Adam update in a fixed order, so a query's trajectory does not depend on its batch (\cref{prop:batch}).}
\item \textbf{Exact maxima from tensor cores} (\cref{sec:tc}). A two-term BF16 split of the query, a rigorous accumulation bound and an FP32 recomputation of the surviving candidates return the FP32 maximum and its index bitwise (\cref{thm:tc}).
\item \textbf{Certified working sets} (\cref{sec:theory}). For each query-token--document pair we keep the best few vectors of its last full scan and certify, from the query's displacement \revb{and the working set's current products}, that no other vector can overtake them, rigorously in FP32 (\cref{thm:fp32,thm:path}).
\end{itemize}

\textbf{Results.} Under GQR's released protocol on fourteen ViDoRe splits and four BEIR datasets (\cref{sec:exp}), we recover GQR's gains. \rev{\revb{In batches of 64, \method{} serves $\LnNewVsGqrBig\times$ as many queries per second as GQR's FP32 scorer in the same fused loop ($\GrVsGqrBig\times$ when every batch pays for its input updates), $\LnNewOverIeeeBig\times$ as many as FLASH-MaxSim in FP32, $\LnNewOverTfBig\times$ as many as its inexact TF32 path and $\TnVsBmmBig\times$ as many as our tuned batch-invariant FP32 product (\cref{tab:bi}).} Single requests, spread over more thread blocks, run on par with GQR's scorer ($\LnNewVsGqrOne\times$); with the 7B query encoder and first-stage retrieval, TTO with \method{} takes \EeNomShareOurs\% of a single ColNomic request.} \rev{ReFIT's objective~\citep{reddy2023refit} runs on the same executor, $\CeOursVsGqrBig\times$ faster in batches than with GQR's scorer.}

%% file: figs/overview.tex
\begin{tikzpicture}[
  x=1cm, y=1cm,
  font=\fontsize{7.5}{8.5}\selectfont,
  >={Latex[length=1.2mm,width=0.85mm]},
  panel/.style={draw=black!35,fill=black!1,rounded corners=3pt,line width=0.5pt},
  title/.style={anchor=west,inner sep=0pt,font=\fontsize{8.1}{9.1}\selectfont\bfseries},
  sub/.style={inner sep=0pt,font=\fontsize{7.8}{8.8}\selectfont,text=black!88,align=center},
  box/.style={draw=black!55,fill=white,rounded corners=2pt,line width=0.5pt,
    align=center,inner sep=2pt,outer sep=0.3pt},
  stage/.style={box,draw=cgAccent!70,fill=cgAccent!5},
  badge/.style={circle,fill=cgAccent,text=white,inner sep=0pt,
    minimum size=0.29cm,font=\fontsize{6.6}{7.2}\selectfont\bfseries},
  flow/.style={->,draw=black!78,line width=0.6pt},
  route/.style={sub,fill=white,inner sep=1pt},
  outcome/.style={inner sep=0pt,font=\fontsize{7.5}{8.5}\selectfont\bfseries,align=center}
]

\draw[panel] (0,0) rectangle (3.58,3.30);
\draw[panel] (3.74,0) rectangle (9.44,3.30);
\draw[panel] (9.60,0) rectangle (13.84,3.30);
\foreach \l/\r in {0.14/3.44,3.88/9.30,9.74/13.70}
  \draw[black!25,line width=0.4pt] (\l,2.70) -- (\r,2.70);

\node[title,text=cgFail!85!black] at (0.14,3.12) {(a) Batch-dependent bits};
\node[sub] at (1.79,2.85) {One query, two contexts};
\foreach \x/\shade in {0.26/30,0.42/55,0.58/30}
  \draw[draw=cgAccent!65,fill=cgAccent!\shade,line width=0.4pt]
    (\x-0.055,1.46) rectangle (\x+0.055,1.78);
\node[sub] at (0.42,1.27) {query};
\node[box,minimum width=1.06cm,minimum height=0.48cm] (alone) at (1.47,2.18) {alone};
\node[box,minimum width=1.06cm,minimum height=0.48cm] (batch) at (1.47,1.02) {batched};
\draw[flow] (0.68,1.62) -- (0.80,1.62) |- (alone.west);
\draw[flow] (0.80,1.62) |- (batch.west);
\node[inner sep=0pt,font=\fontsize{7.4}{8.4}\selectfont\ttfamily] (bitsA)
  at (2.81,2.18) {01..1011};
\node[inner sep=0pt,font=\fontsize{7.4}{8.4}\selectfont\ttfamily] (bitsB)
  at (2.81,1.02) {01..10{\color{cgFail}\bfseries 01}};
\draw[flow] (alone.east) -- (bitsA.west);
\draw[flow] (batch.east) -- (bitsB.west);
\node[text=cgFail,font=\fontsize{10}{11}\selectfont,inner sep=0pt]
  at (2.81,1.61) {$\neq$};
\path[fill=cgFail!8,rounded corners=2pt] (0.12,0.12) rectangle (3.46,0.60);
\node[outcome,text=cgFail!80!black] at (1.79,0.36) {Batch-shaped arithmetic};

\node[title,text=cgAccent!85!black] at (3.88,3.12) {(b) Exact, certified scoring};
\node[sub] at (6.59,2.85) {Approximation chooses work, not values};
\node[stage,minimum width=2.32cm,minimum height=0.62cm] (cert)
  at (5.10,2.24) {\textbf{Certify}\\working set};
\node[badge] at (4.07,2.50) {1};
\node[box,minimum width=2.15cm,minimum height=0.62cm] (reuse)
  at (8.08,2.24) {Working set only\\\textbf{skip full rescan}};
\node[stage,minimum width=2.32cm,minimum height=0.67cm] (filter)
  at (5.10,1.16) {\textbf{Tensor cores}\\filter candidates only};
\node[badge] at (4.07,1.60) {2};
\node[stage,minimum width=2.15cm,minimum height=0.67cm] (fp)
  at (8.08,1.16) {\textbf{One FP32 routine}\\recompute all values};
\node[badge] at (7.13,1.60) {3};
\draw[flow] (cert.east) -- node[route,above=1pt] {pass} (reuse.west);
\draw[flow] (cert.south) -- node[route,right=2pt] {fail: rescan} (filter.north);
\draw[flow] (reuse.south) -- (fp.north);
\draw[flow] (filter.east) -- node[route,above=1pt] {few} (fp.west);
\path[fill=cgOk!8,rounded corners=2pt] (3.86,0.12) rectangle (9.32,0.60);
\node[outcome,text=cgOk!65!black] at (6.59,0.36)
  {Scores + selections = FP32 twin (bitwise)};

\node[title,text=cgAccent!85!black] at (9.74,3.12) {(c) Fixed-order fused loop};
\node[sub] at (11.72,2.85) {Fixed arithmetic for each query};
\draw[draw=cgAccent!65,fill=cgAccent!5,rounded corners=2pt,line width=0.6pt]
  (11.18,0.82) rectangle (13.67,2.60);
\node[badge] at (11.38,2.40) {4};
\node[font=\fontsize{7.5}{8.5}\selectfont\bfseries,inner sep=0pt]
  at (12.58,2.40) {One kernel / step};
\node[box,minimum width=1.02cm,minimum height=0.53cm] (scores)
  at (10.33,1.97) {scores\\\fontsize{7.3}{8.3}\selectfont from (b)};
\node[box,minimum width=1.02cm,minimum height=0.40cm,font=\fontsize{7.3}{8.3}\selectfont] (next)
  at (10.36,1.08) {updated $q$};
\node[box,draw=cgAccent!40,minimum width=1.92cm,minimum height=0.31cm,
  font=\fontsize{7.3}{8.3}\selectfont] (loss)
  at (12.43,1.97) {softmax / objective};
\node[box,draw=cgAccent!40,minimum width=1.92cm,minimum height=0.31cm,
  font=\fontsize{7.3}{8.3}\selectfont] (grad)
  at (12.43,1.52) {gradient};
\node[box,draw=cgAccent!40,minimum width=1.92cm,minimum height=0.31cm,
  font=\fontsize{7.3}{8.3}\selectfont] (adam)
  at (12.43,1.08) {Adam update};
\draw[flow] (scores.east) -- (loss.west);
\draw[flow] (loss.south) -- (grad.north);
\draw[flow] (grad.south) -- (adam.north);
\draw[flow] (adam.west) -- (next.east);
\draw[flow,densely dashed] (next.west) -- (9.72,1.08) -- (9.72,1.97) -- (scores.west);
\node[sub] at (10.33,1.49) {repeat};
\path[fill=cgOk!8,rounded corners=2pt] (9.72,0.12) rectangle (13.72,0.60);
\node[outcome,text=cgOk!65!black] at (11.72,0.36) {Same bits alone or batched};
\end{tikzpicture}%

%% file: sections/setup.tex
\section{Test-time query optimization over late interaction}
\label{sec:setup}

\paragraph{Late interaction.} A query is a matrix $q=(q_i)_{i=1}^{N}$ of token embeddings $q_i\in\mathbb{R}^h$, and a document $d$ is a set of vectors $\{v_{dj}\}_{j=1}^{S}$ (image patches or passage tokens). MaxSim scores the document as
\begin{equation}
\label{eq:maxsim}
s_d(q)=\frac1N\sum_{i=1}^{N}\max_{1\le j\le S}\langle q_i,v_{dj}\rangle,
\qquad
\hat\jmath_{di}(q)=\min\operatorname*{arg\,max}_{j}\;\langle q_i,v_{dj}\rangle ,
\end{equation}
where $\hat\jmath_{di}$ indexes the \emph{selected} vector of the token--document pair $(d,i)$ (ties go to the smallest index). Almost everywhere, $\nabla_{q_i}s_d(q)=v_{d\hat\jmath_{di}}/N$, the gradient that automatic differentiation propagates.

\paragraph{Guided query refinement.} GQR~\citep{uzan2026gqr} refines the query of a primary late-interaction retriever with the help of a complementary retriever, in our experiments a single-vector text embedder with cosine scores $s^{\mathrm{fb}}$. We follow its released pool and tuning protocol. The candidate pool $\mathcal{C}$ is the union of the two retrievers' top-10 documents over the whole corpus ($10\le C\le20$). The target distribution over the pool is fixed at the start,
\begin{equation}
\label{eq:target}
p=(1-\alpha)\,\mathrm{softmax}\big(s(q^{(0)})/\tau\big)+\alpha\,\mathrm{softmax}\big(s^{\mathrm{fb}}/\tau\big),\qquad \alpha=\tfrac12,\ \tau=1,
\end{equation}
and Adam~\citep{kingma2015adam} minimizes $\mathrm{KL}\big(p\,\|\,\mathrm{softmax}(s(q)/\tau)\big)$ over the query tokens for $T$ steps with step size $\eta$; the pool is then re-ranked by the refined primary scores $s(q^{(T)})$. For every dataset, $(\eta,T)$ is selected on a random 10\% development split from six step sizes between $10^{-5}$ and $5{\times}10^{-3}$ and $T\in\{5,10,\dots,100\}$, and nDCG@5 is reported on the remaining 90\%. We call the selected pair the dataset's \emph{operating point}. Our guarantees need only that the optimizer is a deterministic function of the gradients it has seen, which covers Adam and SGD with momentum.

\paragraph{Exactness.} A scoring operator is \emph{exact} if, at every call, it returns the same scores $s_d(q)$ and selected indices $\hat\jmath_{di}(q)$ as a full scan; it then leaves the gradients, the optimizer state and the whole trajectory $q^{(0)},\dots,q^{(T)}$ unchanged (\cref{thm:exact}). In floating point, the reference is a \emph{dense twin} that computes every product in IEEE binary32 (FP32) with one fixed routine, and our operators must reproduce its scores and selections bit for bit. Unlike library matrix products, whose summation order depends on the GPU, the library version and the problem shape, a fixed-order routine returns the same bits for the same inputs on any device with binary32 fused multiply--adds and round-to-nearest. A TTO run makes $T{+}1$ calls of $CNSh$ multiply--adds each for a query that barely moves; \cref{sec:theory} skips scans that cannot change the result, and \cref{sec:tc} runs the rest on tensor cores.

%% file: sections/theory.tex
\section{Certified working sets}
\label{sec:theory}

\subsection{Skipping scans without changing the trajectory}
\label{sec:cert}

We cache the best vectors of each token--document pair and rescan the pair only when a vector outside the cache could overtake them. For a pair $(d,i)$, at its last full scan, performed at the reference query $\qref$, we store the \emph{working set} $\head$: the indices of the $r{+}1$ largest products $\langle\qref,v_{dj}\rangle$ (ties by index), its first element $\jstar$, and the \emph{gap}
\begin{equation}
\label{eq:gap}
m_{di}=\langle\qref,v_{d\jstar}\rangle-\max_{j\notin\head}\langle\qref,v_{dj}\rangle ,
\end{equation}
with $m_{di}=\infty$ if $\head$ covers the document. Let $R_{dj}=\max_{j'}\|v_{dj'}-v_{dj}\|_2$ be the radius of the document around vector $j$, computed once per corpus, and let $\dq=q_i-\qref$ be the displacement since the last scan.

\begin{proposition}[Working-set certificate]
\label{prop:cert}
\revb{Let $s^{\mathrm{out}}_{di}=\max_{j\notin\head}\langle\qref,v_{dj}\rangle$ and $V_d=\max_j\|v_{dj}\|_2$.} Every maximizer of $j\mapsto\langle q_i,v_{dj}\rangle$ lies in $\head$ \revb{if (a)} $m_{di}>R_{d\jstar}\|\dq\|_2$\revb{, or (b) $\max_{j\in\head}\langle q_i,v_{dj}\rangle>s^{\mathrm{out}}_{di}+V_d\|\dq\|_2$}. Consequently $\max_{j\in\head}\langle q_i,v_{dj}\rangle=\max_j\langle q_i,v_{dj}\rangle$, and the smallest maximizing index within $\head$ is $\hat\jmath_{di}(q)$.
\end{proposition}

Test (a) depends on the query only through $\|\dq\|_2$ and costs $h$ multiply--adds. \revb{Test (b) reuses the products on $\head$, which the operator computes anyway, and passes more often when a step raises them.} Unlike the drift bounds of exact $k$-means~\citep{elkan2003triangle,hamerly2010kmeans}, it does not track the maximizer: while the test passes, the maximizer may change within $\head$ without any refresh. The \emph{certified operator} evaluates a pair on $\head$ when the test passes; otherwise the certificate \emph{fails} and the pair is \emph{refreshed}: the operator scans the document and replaces $(\qref,\head,\jstar,m_{di}\revb{,s^{\mathrm{out}}_{di}})$. Each pair keeps its own reference, so many small steps cannot silently exhaust an old gap.

\begin{theorem}[Exact trajectories]
\label{thm:exact}
Run TTO with any optimizer whose update is a deterministic function of the gradients seen so far. In real arithmetic, replacing the full scan by the certified operator leaves every score, selected vector, gradient, optimizer state and iterate $q^{(t)}$ unchanged, for all $t$.
\end{theorem}

The proof (\cref{app:proofs}) is an induction on $t$: each certified call returns the full-scan values and selections, which determine the gradient $\nabla_{q_i}\mathcal{L}=\sum_d \partial\mathcal{L}/\partial s_d\cdot v_{d\hat\jmath_{di}}/N$. The operator's internal state depends on the history, but its outputs never do. The radius $m_{di}/R_{d\jstar}$ is a cheap lower bound on the best radius that a test observing only $\|\dq\|_2$ can certify for this anchor (\cref{prop:ball}), and along GQR trajectories it certifies nearly as many interactions as that test (\cref{app:hierarchy}).

\subsection{Exactness in floating point}
\label{sec:fp32}

\Cref{prop:cert} is a statement about real numbers; in FP32 the stored gap, the current products and the test are all rounded. Let $u=2^{-24}$, $\gamma_n=nu/(1-nu)$, and let $Q$ and $V$ bound the norms of all query tokens along the trajectory and of all vectors of the document.

\begin{theorem}[FP32 certificate]
\label{thm:fp32}
Assume IEEE binary32 arithmetic with round-to-nearest, no underflow or overflow, and that every product $\langle q_i,v_{dj}\rangle$ is evaluated as an $h$-term dot product in some order (possibly different at the reference and at the current call). Let $\hat m$ be the gap computed in FP32 from computed products, $\hat t=\fl\big(\sqrt{\fl(\sum_k\fl(q_{ik}-q^{\mathrm{ref}}_{ik})^2)}\big)$ with correctly rounded square root, and $\tilde R\ge\lambda_h R_{d\jstar}$ with $\lambda_h=(1+u)/\big((1-u)^4\sqrt{1-\gamma_h}\big)$. If the FP32 test $\hat m>\fl(\fl(\tilde R\,\hat t)+\varepsilon)$ passes with $\varepsilon\ge 4\gamma_hQV(1+u)/(1-u)$, then (i) the conclusion of \cref{prop:cert} holds exactly, and (ii) every computed tail product is strictly smaller than the computed product of $\jstar$. \revb{(iii) Likewise, if $\hat U$ bounds every computed tail product at the reference, $\tilde V\ge\lambda_hV_d$, and the largest computed product on $\head$ exceeds $\hat U+\tilde V\hat t+\varepsilon$ rounded upward, every computed tail product is strictly smaller than it.} Hence a working-set evaluation that computes each product with the same arithmetic as the full scan returns the full scan's FP32 maximum and selected index bitwise.
\end{theorem}

For $h=128$, $\lambda_h-1=\LamMinusOne$ and $\varepsilon=\EpsCoef\,QV$: the certificate enlarges the stored radii by a few parts per million and adds a guard of about 256 units in the last place of a unit-norm product. $Q$ follows from the Adam bound of \cref{lem:adam}, which \cref{lem:adam-fp32} extends to binary32 (\cref{app:fp32}). Part (ii) makes bitwise identity with the dense twin a matter of construction (\cref{sec:system}).

\paragraph{Refreshes are paid per unit of path length.} Refreshes follow the distance a token travels, not the number of steps:

\begin{theorem}[Refreshes and path length]
\label{thm:path}
Let a pair be refreshed at calls $t_1<t_2<\dots<t_K$\revb{, after $t_1$ only when its own test fails,} and let $\rho^{(k)}=m^{(k)}/R^{(k)}$ be the certified radius set at refresh $k$. Then $\sum_{t=t_k}^{t_{k+1}-1}\|q_i^{(t+1)}-q_i^{(t)}\|_2\ge\rho^{(k)}$, and therefore $K\le 1+L_i/\rho_{\min}$ whenever $\rho_{\min}>0$, where $L_i$ is the path length of token $i$ and $\rho_{\min}$ the smallest certified radius set along the run.
\end{theorem}

With Adam, every coordinate moves by at most $\rho_t\eta$ at step $t$ ($\rho_1=1$, $\rho_{25}=\RhoTwentyFive$; \cref{lem:adam}), so $L_i\le\eta\sqrt h\sum_{t\le T}\rho_t$; \revb{pairs with a radius below one step, common for zero-initialized tokens, may be refreshed} at every call (\cref{sec:exactness}).

%% file: sections/tensorcore.tex
\section{Exact scoring on tensor cores}
\label{sec:tc}

A refreshed pair, and every pair of a dense run, still needs the maximum of $S$ products. On an A100, tensor cores multiply BF16 matrices $16\times$ faster than the FP32 units, but they round the inputs and accumulate with truncation. We use them only to \emph{filter}: a tensor-core product with a rigorous error bound decides which vectors could attain the FP32 maximum, and those few are recomputed with the dense twin's own FP32 routine, as in filter-and-refine exact search~\citep{weber1998vafile} but with the approximation error bounded by rounding analysis.

\paragraph{Two-term BF16 queries.} All document vectors in our experiments are stored in BF16 (ColNomic and ColPali emit BF16, and we store ColBERTv2's vectors in BF16), so converting them for the tensor cores is exact, and the dense twin reads the same values in FP32. A query token is split as $q=q^{\mathrm{hi}}+q^{\mathrm{lo}}+r$ with $q^{\mathrm{hi}}=\mathrm{bf16}(q)$ and $q^{\mathrm{lo}}=\mathrm{bf16}(q-q^{\mathrm{hi}})$, rounding to nearest, so that $|r_k|\le2^{-16}|q_k|$~\citep{ootomo2022recovering}. Products of two BF16 numbers are exact in FP32, and the approximate score $\tilde s_j=\langle q^{\mathrm{hi}},v_{dj}\rangle+\langle q^{\mathrm{lo}},v_{dj}\rangle$ costs two tensor-core products.

\begin{theorem}[Exact maxima from tensor cores]
\label{thm:tc}
Assume no underflow or overflow, let the vectors of document $d$ be BF16 numbers with $\|v_{dj}\|_2\le V_d$, and let $\tilde s_j$ be the sum of the $2h$ exact products $q^{\mathrm{hi}}_kv_{djk}$ and $q^{\mathrm{lo}}_kv_{djk}$, accumulated in binary32 with an error of at most $\gamma'$ times the sum of their magnitudes. Let $H$ be the indices of the $R$ largest $\tilde s_j$ (ties by index), $U=\max_{j\notin H}\tilde s_j+c_h\|q\|_2V_d$ with
\begin{equation}
\label{eq:tccoef}
c_h=(1+2^{-7}+2^{-16})\,\gamma'+2^{-16}+\gamma_h,
\end{equation}
and let $m$ and $w$ be the largest value and the smallest maximizing index of the dense twin's FP32 products $\hat s_j$ over $j\in H$. If $m>U$, then $m=\max_j\hat s_j$ and $w$ is the smallest index attaining it, i.e., the dense twin's value and selection. Moreover $m-U$ is a lower bound on the FP32 gap between $w$ and every vector outside $H$.
\end{theorem}

The proof (\cref{app:tc}) bounds $|\tilde s_j-\hat s_j|\le c_h\|q\|_2V_d$ for every $j$ by combining the split error, the accumulation error and the FP32 error of the dense twin~\citep{higham2002accuracy}; ties and near-ties can only make the test fail, never make it wrong. We take $\gamma'=\gamma'_{2h}=2hu'/(1-2hu')$ with $u'=2^{-22}$~\citep{higham2002accuracy}, which covers the measured behavior of NVIDIA tensor cores~\citep{fasi2021tensorcores}; the bit-accurate A100 model of \citet{khattak2025tensorcores} gives $\gamma'\le\TcAccumKm$, $\TcKmRatio\times$ below our $\gamma'_{256}=\TcAccumOurs$ (\cref{app:tc}). We use $2c_h=\TcCoef$ as the coefficient and round $U$ up and $m-U$ down; lockstep audits compare every call with the dense twin.

\paragraph{Two uses.} \revb{With $R=2$, \cref{thm:tc} yields an \emph{exact dense} operator: per token, the two best tensor-core candidates are recomputed in FP32 and the better one is accepted when it exceeds the bound $U$ built from the third, so near-ties with the runner-up rarely force an FP32 scan (\cref{app:lean}).} With $R=r{+}1$, it yields an exact \emph{refresh} for the certified operator: the working set, its FP32 values\revb{, the bound $U$ on the rest,} and a gap $\fl_\downarrow(m-U)$ no larger than the FP32 gap, so \cref{thm:fp32} continues to hold.

%% file: sections/system.tex
\section{Executing exact TTO on a GPU}
\label{sec:system}

\paragraph{Document-major execution.} A skipped interaction saves time only if its memory is not read, and a pair-parallel kernel reads a document once per failing token (\cref{app:system}). We therefore refresh by document. \revb{A certified call runs two kernels. \emph{Certify} gives each token--document pair $r{+}1$ threads, which compute $\|\dq\|_2$ against a reference query stored once per query and call, evaluate the working set from the document's BF16 copy (exact, \cref{sec:tc}) and apply both tests of \cref{prop:cert}; a failing pair marks its document. \emph{Refresh} rescans each marked document once for all its tokens with the tensor-core filter below and renews their certificates (\cref{app:lean}). The FP32 operators of \cref{alg:ccr} remain the reference path for GPUs without a validated tensor-core bound.}

\paragraph{Tensor-core kernels.} \revb{Both tensor-core operators share a Triton filter derived from FLASH-MaxSim~\citep{pony2026flashmaxsim} that splits the query tokens into two BF16 terms in registers and keeps, per token and document segment, the $R{+}1$ largest tensor-core scores with their indices. A second kernel recomputes the first $R$ in FP32 and applies \cref{thm:tc}; rejected tokens, a few in ten thousand, are rescanned in FP32. The exact dense operator filters all documents with $R=2$; the certified operator filters its marked ones with $R=r{+}1=4$.}

\paragraph{Bitwise identity by construction.} Every FP32 value that leaves our operators is computed by one routine: a single lane accumulates $\sum_k q_{ik}v_{djk}$ with fused multiply--adds in the order $k=0,\dots,h-1$, starting from zero, without fast-math. Working-set evaluation, FP32 refreshes, the verification of tensor-core candidates and the dense twin all use it, so a product has the same bits wherever it is computed. By \cref{thm:fp32}(ii) and \cref{thm:tc}, every operator returns the twin's values and selections, and since the deterministic backward pass needs only the selected vectors, gradients and iterates match bitwise.

\paragraph{A fused, batch-invariant loop.} After scoring, a step needs the document scores, the softmax and the gradient of the loss with respect to them, the gradient of every query token (a sum over documents of selected vectors weighted by these document gradients), and the Adam update. Automatic differentiation launches many small kernels for this, and at GQR's pool sizes they can take longer than the scoring itself. We compute all of it in one kernel per step. Each block of its grid owns one query and 128 of its coordinates: it recomputes the query's document scores, softmax and document gradients with a reduction tree that depends only on the thread layout, accumulates each coordinate's gradient over the pool in document order with fused multiply--adds, and applies Adam in binary32 with explicitly rounded operations (\cref{lem:adam-fp32}). The kernel takes any scorer that returns per-token maxima (or their sums) and the selected vectors (or their indices), so GQR's scorer and FLASH-MaxSim run in it unchanged. No kernel synchronizes with the host, so an entire run is captured once in a CUDA graph. A batch pads short queries and small pools; padding is masked out of every sum and never updated.

\begin{proposition}[Batch invariance]
\label{prop:batch}
Let every query of a batch occupy the leading positions of its rows, with padded tokens and documents after them. If the scorer's outputs for a query's real tokens and documents (maxima and selected vectors, or sums over its real tokens) depend only on those tokens and documents, then on a given GPU the fused loop returns every query's iterates, optimizer state and final scores bit for bit as when the query runs alone, whatever the other queries, their order and the amount of padding.
\end{proposition}

\rev{The proof (\cref{app:system}) follows each operation of a query through the fused kernel: a block reads only its own query's inputs, and every reduction runs in an order fixed by the thread layout or by token and pool order, with padded entries contributing identities. Our exact operators meet the hypothesis; a library matrix product does not, as its kernel and summation order follow the batch shape~\citep{he2025nondeterminism}.}

%% file: sections/experiments.tex
\section{Experiments}
\label{sec:exp}

We ask five questions: do we reproduce GQR's gains under its protocol (\cref{sec:quality}), \rev{what does exactness buy a retrieval system (\cref{sec:deploy})}, how fast is \method{} in batches, for single requests and end to end (\cref{sec:main}), what do its guarantees rest on (\cref{sec:exactness}), and does it carry over to another TTO objective (\cref{sec:ce})?

\subsection{Protocol}
\label{sec:setup-exp}

\paragraph{Benchmarks and retrievers.} We use the ten ViDoRe v1 and four ViDoRe v2 splits~\citep{faysse2025colpali,mace2025vidore2} with ColNomic-7B~\citep{nomic2025colnomic} (747--779 vectors per page) and ColPali-v1.3~\citep{faysse2025colpali} (1{,}030), and four BEIR datasets~\citep{thakur2021beir} (SciFact, NFCorpus, FiQA, SciDocs) with ColBERTv2~\citep{santhanam2022colbertv2} (up to 180 vectors per passage), all with $h=128$. The complementary retrievers are Qwen3-Embedding-4B~\citep{zhang2025qwen3embedding} and, on ViDoRe, Linq-Embed-Mistral~\citep{choi2024linq} on OCR text (\cref{app:setup}). GQR's pipeline pads ColNomic's queries with zero vectors ($\PadShare\%$ of all query tokens) that TTO moves like real tokens (\cref{app:padding}); we run ColNomic both \emph{official}, as released, and \emph{clean}, without them.

\paragraph{Loops, baselines and timing.} Every scorer runs in two graph-captured loops with the same objective and optimizer: GQR's \emph{autograd loop} and our fused loop (\cref{sec:system}). \revb{The baselines are GQR's released loop, run eagerly, GQR's FP32 scorer (\texttt{einsum} and \texttt{max}) and FLASH-MaxSim~\citep{pony2026flashmaxsim}, differentiated for the query only, with IEEE FP32 products or its released, inexact TF32 path. We also test three simpler routes to batch invariance: per-query batch-invariant matrix kernels~\citep{he2025nondeterminism,tml2025batchinvariantops} and our batched batch-invariant Triton product (fixed tiles and reduction order), each in TF32 and IEEE FP32, and padding every batch to 64 queries before GQR's \texttt{einsum}.} \revb{\method{} runs our dense or certified exact operator ($R=2$ and $r{+}1=4$; \cref{sec:system}) in FP32 or on tensor cores, timing each dataset's first two development queries alone to choose among all exact operators for single requests and between the two tensor-core ones for batches.} We time the first twelve test queries alone and serve the first 64 as one batch or as length-grouped batches of 16, with medians of five warm graph replays on one A100-SXM4-80GB (\cref{app:setup}).

\subsection{Quality under GQR's protocol}
\label{sec:quality}

\input{tables/quality_table}

We recover GQR's gains where it reports numbers (\cref{tab:quality}): on ViDoRe v2, ColNomic alone scores \QNomQwVtwoBase{} nDCG@5 (60.3 reported), and GQR adds \QNomQwVtwoDelta{} points with Qwen3 ($+$0.7 reported) and \QNomLqVtwoDelta{} with Linq ($+$2.5 reported). \rev{Page text explains most of the gap: with Docling text for Linq, as in GQR, the gain is \DkVtwoGainDocling{} (95\% CI [\DkVtwoCiLo, \DkVtwoCiHi], \cref{tab:docling}).} On BEIR, GQR improves ColBERTv2 by \QCbQwBeirDelta{} points but stays below Qwen3 alone (\QCbQwBeirTeacher). On ViDoRe v2, larger pools barely change nDCG@5 (\QPoolNomQwVtwoDelta{} points with top-50 pools, \cref{app:setup}), so GQR's requests stay small; more work comes from batching requests.

\subsection{What exactness buys}
\label{sec:deploy}

\input{tables/deploy_table}

\rev{Under ReFIT's objective on BEIR (\cref{sec:ce}), every refined query retrieves again from the full corpus. For the \DcN{} test queries we run every executor alone, in length-grouped batches of 16 and 64 and in random batches of 64, and score every distinct refined query against the full corpus in FP64 on one GPU, so differences come only from the refined queries (\cref{app:deploy}).}

\rev{\paragraph{Deployment changes.} \Cref{tab:deploy} counts the queries whose refined query, top-10 or top-100 changes. On these fixed-size ReFIT pools, every fused-loop executor is batch-invariant. GQR's autograd loop is not: its refined queries change with the batch for every query and its top-100 for \DcAgBatchTopHundred{}. Changing the kernel changes results too: switching FLASH-MaxSim from FP32 to TF32 reorders the top-10 of $\DcTfVsFpTopTenOrdPct\%$ and the top-100 of $\DcTfVsFpTopHundredOrdPct\%$ of the queries and changes the documents in the top-100 of $\DcTfVsFpTopHundredSetPct\%$, mostly without changing quality: the top-10 set changes for \DcTfVsFpTopTenSet{} queries and nDCG@10 for \DcTfVsFpNdcgChanged{} (by at most \DcTfVsFpNdcgMaxAbs). Even the FP32 path differs from the twin in the top-100 of \DcIeeeVsRefTopHundred{} queries, since its summation order differs. All three exact operators reproduce the dense twin in every condition, so a deployment may switch between them, as \method{} does by request shape (\cref{sec:main}), without changing any result.}

\rev{\paragraph{Replay and regression tests.} A request served in a random batch of 64 and replayed alone returns the same refined query for \DcAgReplayBits{} of \DcN{} queries with the autograd loop and the same top-100 for $\DcAgReplayTopHundredPct\%$; with \method{}, all replays are bitwise identical. Batching alone moves the autograd loop's refined queries by up to $\DcAgNoiseRelMaxPct\%$ in relative norm, so a per-query check that must not fire on a batching change needs at least that tolerance. We introduce two semantic changes, Adam $\epsilon=10^{-7}$ instead of $10^{-8}$ and one step fewer, and compare the changed loop's batched outputs with the unchanged loop's single-request outputs, using per dataset the smallest tolerance without false alarms. It misses $\RgEpsAgMissedPct\%$ of the queries changed by $\epsilon$ and $\RgStepAgMissedPct\%$ of those changed by the missing step, which alters every top-100; dataset-level checks and exact reruns of the production batch catch both (\cref{app:deploy}). With \method{}, a single replay in any batch flags every changed query at zero tolerance.}

\subsection{Speed: batches, single requests and the full pipeline}
\label{sec:main}

\begin{figure}[t]
\centering
\IfFileExists{figs/serving_lean.pdf}{\includegraphics[width=\linewidth]{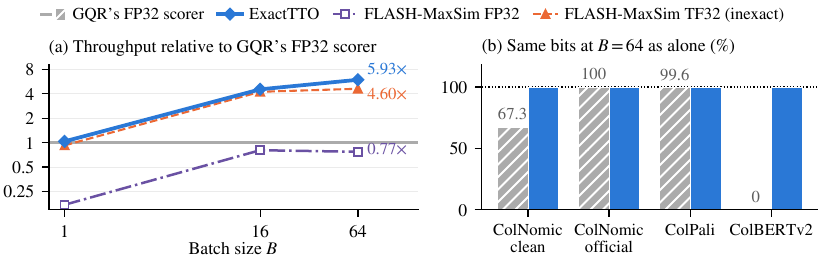}}{\Pending{serving figure}}
\caption{\textbf{Serving TTO in batches} (first 64 test queries of \LnSplits{} dataset--retriever combinations, one fused loop; \method: selected as in \cref{tab:serving}\revb{, optimized operators}). (a) Throughput over GQR's scorer at equal $B$ (geometric mean). (b) Queries scored bit-identically at $B=64$ and alone.}
\label{fig:serving}
\end{figure}

\paragraph{Batches.} At $B=64$ (\cref{fig:serving,tab:serving}), \method{} processes $\LnNewVsGqrBig\times$ as many queries per second as GQR's FP32 scorer in the same fused loop and $\LnNewOverIeeeBig\times$ as many as FLASH-MaxSim in FP32 (geometric means over \LnSplits{} combinations). \revb{This is $\LnNewOverOldBig\times$ the throughput of the base operators and $\LnNewOverTfBig\times$ that of FLASH-MaxSim's inexact TF32 path (ahead on \LnBeatsTfBig{} combinations), which is $\SvTfVsOursTcBig\times$ faster than the base operators.}

\input{tables/bi_table}

\rev{\paragraph{Simpler routes to batch invariance.} Both IEEE FP32 products match the twin on all \BiN{} queries (\cref{tab:bi}). At $B=64$, \method{} serves $\BiVsIeeeBig\times$ as many queries per second as the per-query kernels and $\TnVsBmmBig\times$ as many as the batched product with tiles tuned per shape ($\BiVsBmmIeeeBig\times$ with fixed tiles; tuning keeps the bits). \revb{TF32 products never match the twin: at $B=64$, the batched one is $\BiVsBmmTfBig\times$ slower than \method{}, while a fused TF32 maximum with tuned tiles is $\TnFusedTfFasterBig\times$ faster (\cref{app:setup}).} Padding every batch to 64 queries also reproduces the twin, at $\BiVsFixedBig\times$ the cost at $B=64$ and $\BiVsFixedOne\times$ for single requests. A TF32 filter with an error bound and FP32 recheck is exact, but its bound is $\TnCoefRatio\times$ wider than our two-term BF16 filter's: $\TnFallbackTfPct\%$ of token--document pairs fall back instead of $\TnFallbackBfPct\%$ \revb{(both with $R=1$)}, and \method{} is $\TnVsRecheckBig\times$ faster. At $B=64$, certification raises throughput by a factor of $\BiVsDenseBig$.}

\paragraph{New requests in persistent graphs.} The timings above replay each batch unchanged. A server reuses one graph per shape and gathers each batch's documents and certificates from tensors precomputed per corpus (median \GrPrecomputeMs\,ms). Including these updates in a serial loop, \method{} achieves $\GrVsGqrBig\times$ GQR's throughput at $B=64$ ($\GrFreshVsGqrBig\times$ on replay) and $\GrVsGqrMid\times$ at $B=16$. Both exact operators match single-request execution in all \GrBitsChecks{} checks (\cref{app:serving}).

\paragraph{Single requests.} Capturing and fusing the loop removes most framework overhead. A ColNomic refinement takes \LNomQwEager\,ms in the released eager loop, \LNomQwGqr\,ms with GQR's scorer in the fused loop and \LNomQwOurs\,ms with \method{} (\cref{tab:latency-fused}). With the batched launch, FP32 verification takes $\KbDenseVerifyPct\%$ of the exact dense operator's time on just \KbVerifyBlocks{} thread blocks (\cref{tab:kernels}). Spreading the same ordered multiply--add chains over more blocks cuts a step from \KbStepUsDense{} to \KbStepUsSmallDense\,$\mu$s, close to GQR's \KbStepUsGqr\,$\mu$s (\cref{app:profile}). Single-request throughput reaches $\LnNewVsGqrOne\times$ GQR's (\cref{tab:serving}).

\paragraph{The full pipeline.} These ratios measure refinement alone. \Cref{tab:e2e} also includes live query encoding, first-stage retrieval and final ranking on the same GPU, with a second retrieval for ReFIT. A single ColNomic request takes \EeNomTotalOne\,ms with \method{} and \EeNomGqrTotalOne\,ms with GQR's scorer. Encoding takes \EeNomEncodeOne\,ms and TTO \EeNomTtoOne\,ms (\EeNomShareOurs\%). At $B=64$, switching from GQR's scorer to \method{} reduces total time per query from \EeNomGqrTotalBig{} to \EeNomTotalBig\,ms.

\subsection{What the guarantees rest on}
\label{sec:exactness}

\paragraph{Batch invariance and audits.} GQR's scorer changes the final scores of $\InvGqrNotBig\%$ of the queries at $B=64$, \InvGqrRangeBig{} per retriever (\cref{fig:serving}b), and in its autograd loop all but \FvInvGqrOld{} of \FvInvN{} queries of controlled batches of 16 change. \method{} returns every query's bits unchanged (\cref{prop:batch}), also in random mixed-length and reversed batches and under extra padding (\StDenseN{} comparisons each, \cref{app:system}), as do both FLASH-MaxSim kernels, which score each query--document pair in one program.

No bit differed between any exact operator and the dense twin over $\LockAllTokensM$ million token--document maxima in lockstep \revb{(and $\LnLockPairs$ million per optimized operator, \cref{app:lean})}, \FvExactChecks{} comparisons of final queries and scores in the fused loop (\cref{app:system}), \SvExactChecks{} query checks of \cref{sec:main} and $\TbComparisonsM$ million comparisons under injected ties and near-ties (\cref{app:tc}). On the first $\ExCap$ test queries of every dataset ($\ExQueries$ queries), the twin's top-5 \ExRelTopPhrase, so on them our exact operators, run in the autograd loop, give the rankings behind \cref{tab:quality}. TF32 selects a different vector than FP32 for $\DevTfSelDiffPct\%$ of the maxima and changes the top-5 of $\ExTfTop\%$ of the audited queries.

\rev{\paragraph{Portability.} Batch invariance (\cref{prop:batch}) holds on each GPU, since all our operators fix their thread layouts and summation orders. Bitwise identity of the FP32 operators with the reference needs binary32 fused multiply--adds with round-to-nearest and no underflow or overflow; \cref{thm:fp32} allows any summation order in the products it compares. The tensor-core operators add one hardware assumption, the accumulation bound $\gamma'$ of \cref{thm:tc}, which we validate empirically: the largest measured error is $\WmMaxRatio$ of the summed magnitudes on the A100 and $\HpMaxRatio$ on an H20 (Hopper), $\WmBelowOurs\times$ and $\HpBelowOurs\times$ below our $\gamma'$, and every exact operator returns identical bits on both GPUs for every query we served (\cref{app:tc,app:hopper,app:lean}). Measurements cannot prove $\gamma'$, so on a new GPU one checks it and runs the lockstep audit before enabling tensor cores; until then, the FP32 operators remain exact.}

\paragraph{What certification adds.} A document is refreshed whenever a token's certificate fails on it (\cref{fig:scaling}): on controlled 100-document pools, $\SKhPagesA\%$ of the documents per call at $\eta=10^{-5}$ but $\SKhPagesD\%$ at $10^{-3}$ (\cref{tab:stepsize}). \revb{At the selected operating points, the certified operator ($r{+}1=4$) serves $\LnCertDenseMedian\times$ as many queries as the exact dense one at $B=64$ (median over \LnSplits{} combinations, range $\LnCertDenseMin$--$\LnCertDenseMax$, faster on \LnCertDenseFaster{}; base: $\LnCertDenseOldMedian\times$, \LnCertDenseOldFaster{}), and $\LnCertDenseSmallEtaMedian\times$ for $\eta\le10^{-4}$. It is slower on all \LnCertLargeEtaN{} combinations with $\eta\ge10^{-3}$ and on \LnCertSlowZero{} official ColNomic ones, whose zero tokens fail often (\cref{app:lean}). In a float64 replay without test (b) of \cref{prop:cert}, the median share of documents refreshed per call rises from $\LnSimRefreshBothFour\%$ to $\LnSimRefreshRelFour\%$.}

\subsection{A second objective: distilling a reranker}
\label{sec:ce}

ReFIT~\citep{reddy2023refit} distills a reranker's scores over the first-stage top-100 into the query and retrieves again; we apply it to ColBERTv2 on BEIR with bge-reranker-v2-m3 as the teacher ($\alpha=1$) and select $(\eta,T)$ on development queries, $T=0$ allowed (\cref{app:setup}). \rev{The gain is due to ReFIT's objective and serves here as a check of the exact executor:} full-corpus nDCG@10 rises significantly \CeNdcgSigPhrase{}, from \CeAvgBase{} to \CeAvgTto{} on average (\cref{tab:ce}). With 100-document pools, at $B=64$, \method{} (\CeOursPhrase) runs $\CeOursVsGqrBig\times$ faster than GQR's scorer and $\CeOursVsIeeeBig\times$ than FLASH-MaxSim in FP32 (\revb{its TF32 path is} $\CeTfVsOursBig\times$ faster), with final scores identical to the dense twin's in all \CeExactChecks{} checks of \CeExactQueries{} queries.

%% file: tables/quality_table.tex
\begin{table}[t]
\centering
\caption{\textbf{GQR under its released protocol} (clean ColNomic queries; test nDCG@5, \%, macro-averaged over datasets, number in parentheses). Primary and Guide score the whole corpus alone; GQR runs at the operating point selected on the development split. $\Delta$: GQR minus Primary (points) with a 95\% stratified bootstrap interval, bold and colored when it excludes zero; $\uparrow$/$\downarrow$: datasets with a significant paired change ($p<0.05$). \Cref{tab:quality-full} adds zero-padded queries and fusion.}
\label{tab:quality}
\small
\setlength{\tabcolsep}{4.5pt}
\begin{tabular}{lllrrrr@{\hspace{3pt}}r@{\hspace{2.5pt}}lc}
\toprule
 & \multicolumn{2}{c}{Retrievers} & \multicolumn{2}{c}{Alone} & & & & & \\
\cmidrule(lr){2-3}\cmidrule(lr){4-5}
Benchmark & Primary & Guide & Primary & Guide & GQR & $\Delta$ & \multicolumn{2}{c}{95\% CI} & $\uparrow$/$\downarrow$ \\
\midrule
ViDoRe v1 (10) & ColNomic & Qwen3 & 89.4 & 74.1 & 89.3 & 0.0 & [$-$0.2, & $+$0.1] & 1/0 \\
 & ColNomic & Linq & 89.4 & 71.5 & 89.3 & $-$0.1 & [$-$0.2, & \phantom{+}0.0] & 0/2 \\
 & ColPali (9) & Qwen3 & 86.4 & 77.7 & 87.8 & \textcolor{cgOkText}{{\bfseries\boldmath $+$1.4}} & \textcolor{cgOkText}{{\bfseries\boldmath [$+$0.8,}} & \textcolor{cgOkText}{{\bfseries\boldmath $+$1.9]}} & 3/0 \\
 & ColPali (9) & Linq & 86.4 & 75.3 & 87.3 & \textcolor{cgOkText}{{\bfseries\boldmath $+$0.9}} & \textcolor{cgOkText}{{\bfseries\boldmath [$+$0.2,}} & \textcolor{cgOkText}{{\bfseries\boldmath $+$1.6]}} & 0/0 \\
\midrule
ViDoRe v2 (4) & ColNomic & Qwen3 & 60.4 & 50.3 & 61.4 & $+$1.0 & [$-$0.5, & $+$2.6] & 0/0 \\
 & ColNomic & Linq & 60.4 & 58.8 & 65.3 & \textcolor{cgOkText}{{\bfseries\boldmath $+$4.9}} & \textcolor{cgOkText}{{\bfseries\boldmath [$+$2.7,}} & \textcolor{cgOkText}{{\bfseries\boldmath $+$7.0]}} & 3/0 \\
 & ColPali (3) & Qwen3 & 54.4 & 48.6 & 55.2 & $+$0.8 & [$-$0.6, & $+$2.1] & 1/0 \\
 & ColPali (3) & Linq & 54.4 & 56.2 & 59.9 & \textcolor{cgOkText}{{\bfseries\boldmath $+$5.5}} & \textcolor{cgOkText}{{\bfseries\boldmath [$+$3.9,}} & \textcolor{cgOkText}{{\bfseries\boldmath $+$7.1]}} & 3/0 \\
\midrule
BEIR (4) & ColBERTv2 & Qwen3 & 36.2 & 49.2 & 46.4 & \textcolor{cgOkText}{{\bfseries\boldmath $+$10.2}} & \textcolor{cgOkText}{{\bfseries\boldmath [$+$9.2,}} & \textcolor{cgOkText}{{\bfseries\boldmath $+$11.2]}} & 4/0 \\
\bottomrule
\end{tabular}
\end{table}

%% file: tables/deploy_table.tex
\begin{table}[t]
\centering
\caption{\textbf{What changes a TTO result} (ReFIT on BEIR, 2{,}045 test queries, one A100). Number of queries whose refined query (bits), full-corpus top-10 or top-100 is not the same in all four batch compositions (\cref{sec:deploy}), and that differ from the FP32 dense twin when served alone.}
\label{tab:deploy}
\small
\setlength{\tabcolsep}{4pt}
\begin{tabular}{llrrrrrr}
\toprule
 & & \multicolumn{3}{c}{changes with batching} & \multicolumn{3}{c}{differs from twin at $B=1$} \\
\cmidrule(lr){3-5}\cmidrule(lr){6-8}
Executor & loop & query & top-10 & top-100 & query & top-10 & top-100 \\
\midrule
FP32 dense twin & fused & 0 & 0 & 0 & \multicolumn{3}{c}{reference} \\
\method{}, exact dense (TC) & fused & 0 & 0 & 0 & 0 & 0 & 0 \\
\method{}, certified (TC) & fused & 0 & 0 & 0 & 0 & 0 & 0 \\
GQR scorer (FP32) & fused & 0 & 0 & 0 & 0 & 0 & 0 \\
FLASH-MaxSim FP32 & fused & 0 & 0 & 0 & 2{,}045 & 1 & 40 \\
FLASH-MaxSim TF32 & fused & 0 & 0 & 0 & 2{,}045 & 140 & 1{,}667 \\
GQR scorer (FP32) & autograd & 2{,}045 & 1 & 43 & 2{,}045 & 1 & 52 \\
\bottomrule
\end{tabular}
\end{table}

%% file: tables/bi_table.tex
\begin{table}[t]
\centering
\caption{\textbf{Simpler routes to batch invariance} (same fused loop and inputs; geometric means over 44 combinations). Batch-invariant: final scores at $B=16$ and $64$ equal those alone; equals twin: at $B=1$, those of the FP32 dense twin. Per query: kernels of \citet{tml2025batchinvariantops}; batched: our Triton product, one call per batch, with fixed $32{\times}64{\times}32$ or per-shape tuned tiles (\cref{app:setup}). At $B{=}1$, \method{} and the filters use the single-request launch (\cref{app:profile}).}
\label{tab:bi}
\footnotesize
\setlength{\tabcolsep}{3.5pt}
\begin{tabular}{lrrrrr}
\toprule
 & \multicolumn{3}{c}{\method{} speedup} & batch- & equals \\
\cmidrule(lr){2-4}
Route to batch invariance & $B{=}1$ & 16 & 64 & invariant (\%) & twin (\%) \\
\midrule
GQR scorer (\texttt{einsum}) & 1.04 & 4.54 & 5.93 & 80.4 & 80.4 \\
batch-invariant kernels, per query, TF32 & 1.93 & 9.14 & 12.5 & 100.0 & 0.0 \\
batch-invariant kernels, per query, FP32 & 2.62 & 13.8 & 19.9 & 100.0 & 100.0 \\
batch-invariant batched product, TF32 & 0.91 & 1.48 & 1.89 & 100.0 & 0.0 \\
batch-invariant batched product, FP32 & 1.98 & 6.81 & 11.1 & 100.0 & 100.0 \\
\quad tiles tuned per shape & 1.48 & 3.42 & 4.76 & 100.0 & 100.0 \\
fixed-shape padding ($B{=}64$) & 55.7 & 17.6 & 6.03 & 100.0 & 100.0 \\
TF32 filter + error bound + FP32 recheck & 1.15 & 2.90 & 3.49 & 100.0 & 100.0 \\
BF16${\times}$2 filter + FP32 recheck ($R{=}2$), no certificate & 1.01 & 1.14 & 1.19 & 100.0 & 100.0 \\
\bottomrule
\end{tabular}
\end{table}

%% file: sections/related.tex
\section{Related work}
\label{sec:related}

\paragraph{Test-time optimization for retrieval.} Query refinement from feedback dates to \citet{rocchio1971relevance} and was adapted to dense and multi-vector retrievers~\citep{yu2021anceprf,wang2021colbertprf}. TOUR, ReFIT and ranking-aware reward maximization optimize a query embedding against a cross-encoder or a ranking reward~\citep{sung2023tour,reddy2023refit,chen2026tttembed}, and GQR guides a vision retriever with a text retriever~\citep{uzan2026gqr}.

\paragraph{Efficient late interaction.} Compression, centroid pruning and filtering~\citep{khattab2020colbert,santhanam2022colbertv2,santhanam2022plaid,scheerer2025warp,nardini2024emvb} and reductions to token or single-vector retrieval~\citep{lee2023xtr,dhulipala2024muvera} accelerate a first-stage call, mostly approximately; FLASH-MaxSim fuses a call into an IO-aware tensor-core kernel~\citep{pony2026flashmaxsim,dao2022flashattention}. \rev{Col-Bandit~\citep{pony2026colbandit} estimates one call's top-$K$ by revealing some MaxSim entries and pruning with confidence bounds, trading fidelity for compute, whereas an exact TTO step needs the exact maxima and selected vectors of the whole pool.} We exploit the structure \emph{between} the calls of an optimization loop, deterministically and exactly.

\paragraph{Skipping work exactly.} Exact inner-product search~\citep{ram2012mips,teflioudi2015lemp,li2017fexipro}, filter-and-refine search~\citep{weber1998vafile}, exact $k$-means with drifting centers~\citep{elkan2003triangle,hamerly2010kmeans,ding2015yinyang} and safe screening~\citep{elghaoui2012safe,fercoq2015gap,ndiaye2017gap} skip provably useless work. Our certificates hold inside a nonconvex objective whose gradient flows through the selected vector, and in finite precision.

\paragraph{Numerics and reproducibility.} Tensor-core rounding has been modeled bit-accurately~\citep{fasi2021tensorcores,khattak2025tensorcores}, and multi-term splits recover single-precision accuracy~\citep{ootomo2022recovering} but not bitwise reproducibility. Batch-invariant kernels remove the main source of irreproducible LLM inference~\citep{he2025nondeterminism}; \rev{their released kernels~\citep{tml2025batchinvariantops} fix each output's reduction order for any batch size. On GQR's scorer they are inexact in TF32 and slower than \method{} in FP32 (\cref{tab:bi}).}

%% file: sections/conclusion.tex
\section{Limitations and conclusion}
\label{sec:conclusion}

\paragraph{Limitations.} Exactness means agreement with one FP32 routine. Other FP32 implementations can differ (\cref{sec:deploy}). The tensor-core bound measured on \TcGpuList{} needs validation on new GPUs (\cref{sec:exactness}). We support $h=128$ and up to 96 query tokens. Single requests run at best on par with GQR's scorer. Large steps and zero tokens limit reuse, and inexact TF32 kernels can still be faster (\cref{sec:main,sec:ce}).

\paragraph{Conclusion.} \method{} uses approximation to select products and fixed-order FP32 to compute their values: tensor cores only filter candidates, certified working sets only skip rescans that cannot change the result, and a fused loop applies every update in a fixed order. This lets us replay a request bit for bit across batches and exact kernels while improving batched throughput.

%% file: sections/statements.tex
\subsubsection*{Reproducibility statement}
The proof of \cref{prop:batch} is in \cref{app:system}; all other proofs are in \cref{app:proofs}, with the floating-point analysis of \cref{thm:fp32} in \cref{app:fp32} and that of \cref{thm:tc}, including the tensor-core accumulation model, in \cref{app:tc}. \Cref{app:system} specifies the kernels, their state, the fused loop and the bitwise-identity construction. \Cref{app:setup} describes the data, the embeddings and text extraction, our implementation of GQR's released protocol and its check against the released code, the selected operating points, the timing and serving protocols, the reranker-distillation protocol, the lockstep audit and the test-set audit. Every number in the paper is generated by a script from logged measurements, and the code, the scripts that prepare embeddings, the logs and the generators will be released.

\subsubsection*{Ethics statement}
This work accelerates an existing retrieval procedure while matching a fixed FP32 reference; it introduces no new data, models or human-subject studies. We use public benchmarks and released model checkpoints under their licenses.

\subsubsection*{AI use statement}
LLM-based assistants helped polish the writing and helped modify and implement the code of our kernels and experiments.

%% file: sections/appendix.tex
\section{Proofs}
\label{app:proofs}

\paragraph{Proof of \cref{prop:cert}.} Let $j\notin\head$. By the definition of the gap and the Cauchy--Schwarz inequality,
\begin{align*}
\langle q_i,v_{d\jstar}-v_{dj}\rangle
&=\langle\qref,v_{d\jstar}-v_{dj}\rangle+\langle\dq,v_{d\jstar}-v_{dj}\rangle\\
&\ge m_{di}-\|\dq\|_2\,\|v_{d\jstar}-v_{dj}\|_2\;\ge\; m_{di}-R_{d\jstar}\|\dq\|_2\;>\;0 .
\end{align*}
Hence every tail product is strictly below the product of $\jstar\in\head$\revb{ under test (a). Under test (b), $\langle q_i,v_{dj}\rangle=\langle\qref,v_{dj}\rangle+\langle\dq,v_{dj}\rangle\le s^{\mathrm{out}}_{di}+V_d\|\dq\|_2<\max_{a\in\head}\langle q_i,v_{da}\rangle$. In both cases} all maximizers lie in $\head$, the maximum over $\head$ equals the maximum over the document, and the smallest maximizing index over the document is found in $\head$. \qed

\paragraph{Proof of \cref{thm:exact}.} Index the scoring calls of a TTO run by $c=0,1,\dots$ and let $q^{(c)}$ and $\tilde q^{(c)}$ be the queries of the full-scan run and the certified run. We show by induction that $\tilde q^{(c)}=q^{(c)}$ and that the optimizer states coincide. The base case holds because both runs start from $q^{(0)}$ with the same fresh optimizer. Assume the claim for $c$. For each pair, the certified operator either scans the document, or evaluates $\head$ when the test passes, in which case \cref{prop:cert} gives the same maximum and the same smallest maximizing index as a full scan. Hence both runs obtain identical scores $s(q^{(c)})$ and selected indices $\hat\jmath_{di}(q^{(c)})$. The loss depends on the scores only (in GQR also on the target $p$, computed from the scores of the initial call, which coincide by the same argument), and its gradient with respect to $q_i$ is $\sum_d\partial\mathcal{L}/\partial s_d\cdot v_{d\hat\jmath_{di}}/N$, which is therefore identical. A deterministic optimizer fed identical gradients from identical states produces identical updates, so $\tilde q^{(c+1)}=q^{(c+1)}$. The certified operator's internal state (references, working sets, gaps) never enters the loss. \qed

\begin{proposition}[Optimal norm-based certificate]
\label{prop:ball}
Let $g_j=\langle\qref,v_{d\jstar}-v_{dj}\rangle$ and $\delta_j=\|v_{d\jstar}-v_{dj}\|_2$ for $j\notin\head$, and $\rho_{di}=\min_{j\notin\head} g_j/\delta_j$. Then (i) $\|\dq\|_2<\rho_{di}$ implies that $v_{d\jstar}$ strictly beats every tail vector at $q_i$; (ii) no larger radius has this property: for every $\rho>\rho_{di}$ there is a $\dq$ with $\|\dq\|_2<\rho$ at which some tail vector ties or beats $v_{d\jstar}$; and (iii) $m_{di}/R_{d\jstar}\le\rho_{di}$.
\end{proposition}
Thus $\rho_{di}$ is the radius of the largest ball around $\qref$ inside the polyhedral cone where $\jstar$ beats the tail, the best that any test of the form ``$\|\dq\|_2<\tau$'' can certify for this anchor; the gap--radius test is its cheap lower bound, which needs one stored scalar instead of the distances from $\jstar$ to the whole tail.

\paragraph{Proof of \cref{prop:ball}.} (i) For $j\notin\head$, $\langle q_i,v_{d\jstar}-v_{dj}\rangle\ge g_j-\|\dq\|_2\delta_j>g_j-\rho_{di}\delta_j\ge 0$ whenever $\delta_j>0$; if $\delta_j=0$ the two vectors coincide, which the convention $g_j/\delta_j=+\infty$ for $g_j>0$ and $0$ for $g_j=0$ handles. (ii) If the tail is empty, $\rho_{di}=+\infty$ and there is nothing to show. Otherwise let $k$ attain the minimum. If $\delta_k=0$, then $v_{dk}=v_{d\jstar}$, the two vectors tie at every query and $\dq=0$ serves. Otherwise set $\dq=-\rho_{di}(v_{d\jstar}-v_{dk})/\delta_k$; then $\|\dq\|_2=\rho_{di}<\rho$ and $\langle\qref+\dq,v_{d\jstar}-v_{dk}\rangle=g_k-\rho_{di}\delta_k=0$, a tie. (iii) For every $j\notin\head$, $g_j\ge m_{di}$ by \eqref{eq:gap} and $\delta_j\le R_{d\jstar}$ by the definition of the radius, so $g_j/\delta_j\ge m_{di}/R_{d\jstar}$. \qed

\begin{lemma}[Displacement of bias-corrected Adam]
\label{lem:adam}
For Adam with $\beta_1,\beta_2\in(0,1)$, zero-initialized moments and bias correction, every coordinate moves by at most $\rho_t\,\eta$ at step $t$ for any gradient sequence, with
$\rho_t=\frac{1-\beta_1}{1-\beta_1^t}\sqrt{\frac{1-\beta_2^t}{1-\beta_2}}\big(\sum_{k=0}^{t-1}(\beta_1^2/\beta_2)^{k}\big)^{1/2}$; for the default $(0.9,0.999)$, $\rho_1=1$, $\rho_{25}=\RhoTwentyFive$ and $\rho_{100}=\RhoHundred$, so $L_i\le\eta\sqrt h\sum_{t\le T}\rho_t$.
\end{lemma}

\paragraph{Proof of \cref{lem:adam}.} With zero-initialized moments, $m_t=\sum_{s=1}^{t}a_sg_s$ and $v_t=\sum_{s=1}^{t}b_sg_s^2$ coordinatewise, where $a_s=(1-\beta_1)\beta_1^{t-s}$ and $b_s=(1-\beta_2)\beta_2^{t-s}$. By Cauchy--Schwarz,
$|m_t|\le\sum_s (a_s/\sqrt{b_s})\,\sqrt{b_s}|g_s|\le\big(\sum_s a_s^2/b_s\big)^{1/2}\sqrt{v_t}$, and $\sum_s a_s^2/b_s=\frac{(1-\beta_1)^2}{1-\beta_2}\sum_{k=0}^{t-1}(\beta_1^2/\beta_2)^k$. The bias-corrected step is $\eta\,\hat m_t/(\sqrt{\hat v_t}+\epsilon)$ with $\hat m_t=m_t/(1-\beta_1^t)$ and $\hat v_t=v_t/(1-\beta_2^t)$; dropping $\epsilon\ge0$ gives $|\eta\,\hat m_t/(\sqrt{\hat v_t}+\epsilon)|\le\eta\,\frac{\sqrt{1-\beta_2^t}}{1-\beta_1^t}\,\frac{|m_t|}{\sqrt{v_t}}\le\eta\rho_t$. If $v_t=0$, all $g_s=0$ and the step is zero. \qed

\paragraph{Proof of \cref{thm:path}.} The test fails at call $t_{k+1}$, so $m^{(k)}\le R^{(k)}\|q_i^{(t_{k+1})}-q_i^{(t_k)}\|_2$, i.e., $\|q_i^{(t_{k+1})}-q_i^{(t_k)}\|_2\ge\rho^{(k)}$, and the triangle inequality bounds this distance by the path length between the two calls. Summing over the $K-1$ refreshes after the first gives $(K-1)\rho_{\min}\le L_i$. In binary32, the test fails at $t_{k+1}$ only if $\hat m^{(k)}\le\fl(\fl(\tilde R^{(k)}\hat t)+\varepsilon)\le(1+u)^2\tilde R^{(k)}\hat t+(1+u)\varepsilon$, and the computed displacement satisfies $\hat t\le(1+u)^{3}\sqrt{1+\gamma_h}\,\|\dq\|_2$ by the argument of \cref{app:fp32}; the same bound therefore holds with the certified radius $\rho^{(k)}=\big(\hat m^{(k)}-(1+u)\varepsilon\big)/\big((1+u)^{5}\sqrt{1+\gamma_h}\,\tilde R^{(k)}\big)$ whenever $\tilde R^{(k)}>0$ and $\rho^{(k)}>0$. \revb{With test (b) of \cref{prop:cert} added, a pair still fails only if test (a) fails, so the bound holds unchanged; a refresh forced by another token of the same document (\cref{sec:system}) gives the pair a fresh reference and starts a new interval.} \qed

\section{Floating-point analysis}
\label{app:fp32}

We prove \cref{thm:fp32}. Write $p_j=\langle q_i,v_{dj}\rangle$ and $p^{\mathrm{ref}}_j=\langle\qref,v_{dj}\rangle$ for exact products and $\hat p_j,\hat p^{\mathrm{ref}}_j$ for their FP32 values. For an $h$-term dot product in any order, with or without fused multiply-adds, $|\hat p_j-p_j|\le\gamma_h\sum_k|q_{ik}||v_{djk}|\le\gamma_h\|q_i\|_2\|v_{dj}\|_2\le\gamma_hQV=:\delta$~\citep[Eq.~(3.5)]{higham2002accuracy}, and likewise at the reference.

\emph{Stored gap.} Let $a=\hat p^{\mathrm{ref}}_{\jstar}$ and $b=\max_{j\notin\head}\hat p^{\mathrm{ref}}_j\le a$. Then $\hat m=\fl(a-b)\le(1+u)(a-b)$, and the exact reference gap satisfies $m^\star:=p^{\mathrm{ref}}_{\jstar}-\max_{j\notin\head}p^{\mathrm{ref}}_j\ge(a-\delta)-(b+\delta)\ge\hat m/(1+u)-2\delta$.

\emph{Displacement.} Each difference is rounded once, $\fl(q_{ik}-q^{\mathrm{ref}}_{ik})=\Delta_k(1+\theta_k)$ with $|\theta_k|\le u$, so the squared differences are at least $(1-u)^2\Delta_k^2$. Their computed sum $s$ of $h$ nonnegative terms satisfies $s\ge(1-\gamma_h)\sum_k\fl(\Delta_k)^2$, and the correctly rounded square root gives $\sqrt s\le\hat t/(1-u)$. Hence $\|\dq\|_2\le\kappa\,\hat t$ with $\kappa=1/\big((1-u)^2\sqrt{1-\gamma_h}\big)$.

\emph{Test.} With two roundings, $\fl(\fl(\tilde R\hat t)+\varepsilon)\ge(1-u)^2\tilde R\hat t+(1-u)\varepsilon$; a fused multiply-add only increases the right-hand side. If the test passes and $\tilde R\ge\lambda_hR_{d\jstar}$ with $\lambda_h=\kappa(1+u)/(1-u)^2$, then
\begin{align*}
m^\star-R_{d\jstar}\|\dq\|_2
&\ge\frac{\hat m}{1+u}-2\delta-R_{d\jstar}\kappa\hat t
\;>\;\frac{(1-u)^2\tilde R\hat t+(1-u)\varepsilon}{1+u}-2\delta-R_{d\jstar}\kappa\hat t\\
&\ge\frac{1-u}{1+u}\,\varepsilon-2\delta\;\ge\;2\delta ,
\end{align*}
using $\varepsilon\ge4\delta(1+u)/(1-u)$. (i) Since $m^\star-R_{d\jstar}\|\dq\|_2>0$, \cref{prop:cert} applies at $q_i$. (ii) For every $j\notin\head$, as in the proof of \cref{prop:cert}, $p_{\jstar}-p_j\ge m^\star-R_{d\jstar}\|\dq\|_2>2\delta$, so $\hat p_{\jstar}-\hat p_j\ge(p_{\jstar}-\delta)-(p_j+\delta)>0$. Thus the computed full-scan maximum is attained only inside $\head$; if the working-set evaluation computes each product exactly as the full scan does, it sees the same values on $\head$ and returns the same maximum and the same smallest maximizing index. \qed

\revb{\emph{Value test (iii).} For $j\notin\head$, $p_j=p^{\mathrm{ref}}_j+\langle\dq,v_{dj}\rangle\le\hat p^{\mathrm{ref}}_j+\delta+V_d\|\dq\|_2\le\hat U+\delta+\kappa V_d\hat t$, so $\hat p_j\le p_j+\delta\le\hat U+\tilde V\hat t+2\delta$ because $\lambda_h\ge\kappa$. A right-hand side rounded upward is at least $\hat U+\tilde V\hat t+\varepsilon$, and $\varepsilon\ge2\delta$, so a passing test gives $\hat p_j<\max_{a\in\head}\hat p_a$ for every $j\notin\head$; the conclusion follows as in (ii). The test compares computed values directly, so no real-arithmetic gap enters. After a tensor-core refresh (\cref{thm:tc}), $\hat U=\fl_\uparrow(U)$ satisfies the hypothesis, since $U$ bounds every computed product outside the candidate set. \qed}

\paragraph{Implementation of the parameters.} Radii are computed once per corpus in FP64 from the Gram identity $\|v_j-v_{j'}\|_2^2=\|v_j\|_2^2+\|v_{j'}\|_2^2-2\langle v_j,v_{j'}\rangle$. The FP64 error of this \emph{squared} distance is at most $4\gamma^{(64)}_{h+3}V^2$; we add this bound to the squared radius (itself enlarged by $1+2^{-50}$) before taking the square root, multiply the result by $\lambda_h(1+10^{-12})$ and round it up to FP32. $V$ is the largest vector norm of the pool computed in FP64 and multiplied by $1+10^{-12}$, which dominates its rounding error. $Q$ is the largest initial token norm, likewise inflated, plus $3.2\,\eta\sqrt h\,T$. Here $\sum_{t\le T}\rho_t\le 3.2\,T/1.4$ for all $T\le200$ (the ratio is tightest at $T=200$, where $\rho_{200}=\RhoTwoHundred$), and the following lemma shows that this $Q$ bounds every token norm of the FP32 trajectory. $\varepsilon$ is rounded up to FP32, and the kernel is unchanged.

\begin{lemma}[Adam in binary32]
\label{lem:adam-fp32}
Evaluate the update of \cref{lem:adam} in binary32 as our loops do, with each multiply--add rounded once or twice: $m\leftarrow\beta_1m+(1-\beta_1)g$, $v\leftarrow\beta_2v+(1-\beta_2)g^2$ and $q\leftarrow q-a_t\cdot m/\big(\sqrt v/b_t+\epsilon\big)$, where $\beta_1$, $\beta_2$, $1-\beta_1$, $1-\beta_2$, $a_t=\eta/(1-\beta_1^t)$ and $b_t=\sqrt{1-\beta_2^t}$ are each rounded to binary32 once, $\epsilon>0$, and no operation underflows (without flushing subnormals to zero) or overflows. Then for $1\le t\le200$, at step $t$ every coordinate moves by at most $\rho_t\eta(1+\delta_t)+u'|q^{(t)}_{ik}|$, with $\delta_t=(5t+10)u$, $u'=u/(1-u)$ and $q^{(t)}$ the updated query, and therefore $\max_{t\le T}\|q_i^{(t)}\|_2\le\big(\|q_i^{(0)}\|_2+\eta\sqrt h\sum_{t\le T}\rho_t(1+\delta_t)\big)/(1-Tu')$ for $T\le200$.
\end{lemma}

\emph{Proof.} Every term of the computed first moment is rounded at most twice when it enters and twice per later step (once when the multiply--add is fused), and every term of the computed second moment at most three times when it enters and twice per later step, so the computed moments are $\sum_s\hat a_sg_s(1+\theta_s)$ and $\sum_s\hat b_sg_s^2(1+\phi_s)$ with $|\theta_s|\le\gamma_{2t}$ and $|\phi_s|\le\gamma_{2t+1}$, where $\hat a_s$ and $\hat b_s$ are the weights of \cref{lem:adam} formed with the rounded constants. The Cauchy--Schwarz argument of \cref{lem:adam} bounds the first computed moment by $(1+\gamma_{2t})/\sqrt{1-\gamma_{2t+1}}$ times the bound of \cref{lem:adam} with these weights times the square root of the second, and replacing the exact constants by their binary32 values changes $\rho_t$ by a factor of at most $1+(1.6t+2)u$. The square root, the two divisions, the scaling by $a_t$ and the addition of $\epsilon>0$ contribute at most five further roundings, so the computed step $s$ satisfies $|s|\le\rho_t\eta\,(1+\gamma_{2t})\big(1+(1.6t+2)u\big)/\big(\sqrt{1-\gamma_{2t+1}}\,(1-u)^5\big)\le\rho_t\eta(1+\delta_t)$ for $t\le200$. The update $\fl(q-s)$ moves the coordinate by at most $|s|+u'|\fl(q-s)|$. Summing over coordinates and steps, $\|q_i^{(t)}\|_2\le\|q_i^{(0)}\|_2+\eta\sqrt h\sum_{s\le t}\rho_s(1+\delta_s)+tu'\max_{s\le t}\|q_i^{(s)}\|_2$, which gives the bound. \qed

For $T\le200$, $\delta_t\le6.1\times10^{-5}$ and $Tu'\le1.2\times10^{-5}$, so for $h=128$ our $Q$ dominates the bound of \cref{lem:adam-fp32} whenever $\eta\ge6\times10^{-9}\max_i\|q_i^{(0)}\|_2$; in all our experiments the initial token norms are at most $1.005$ and $\eta\ge10^{-5}$.

\section{Exact maxima from tensor cores}
\label{app:tc}

\paragraph{Proof of \cref{thm:tc}.} Fix $j$ and write $a=\sum_k|q_k||v_{djk}|\le\|q\|_2V_d$ (Cauchy--Schwarz). Rounding to nearest gives $|q_k-q^{\mathrm{hi}}_k|\le2^{-8}|q_k|$; the difference $q_k-q^{\mathrm{hi}}_k$ is exact in binary32, and $q^{\mathrm{lo}}_k$ rounds it with $|r_k|=|q_k-q^{\mathrm{hi}}_k-q^{\mathrm{lo}}_k|\le2^{-8}|q_k-q^{\mathrm{hi}}_k|\le2^{-16}|q_k|$. Hence $|q^{\mathrm{hi}}_k|+|q^{\mathrm{lo}}_k|\le(1+2^{-8})|q_k|+2^{-8}(1+2^{-8})|q_k|\le(1+2^{-7}+2^{-16})|q_k|$. Products of two BF16 numbers are exact in binary32, so by assumption
\begin{align*}
\Big|\tilde s_j-\sum_k(q_k-r_k)v_{djk}\Big|&\le\gamma'\sum_k\big(|q^{\mathrm{hi}}_k|+|q^{\mathrm{lo}}_k|\big)|v_{djk}|\le(1+2^{-7}+2^{-16})\,\gamma'a,\\
\Big|\sum_kr_kv_{djk}\Big|&\le2^{-16}a,
\end{align*}
and the dense twin's routine satisfies $|\hat s_j-\langle q,v_{dj}\rangle|\le\gamma_ha$~\citep[Eq.~(3.5)]{higham2002accuracy}. Together, $|\tilde s_j-\hat s_j|\le c_ha\le c_h\|q\|_2V_d$ for every $j$. For $j\notin H$, therefore, $\hat s_j\le\tilde s_j+c_h\|q\|_2V_d\le U<m$: no vector outside $H$ attains or exceeds $m$, the FP32 maximum over the document is $m$, all its maximizers lie in $H$, and the smallest one is $w$. The same inequality gives $m-\hat s_j\ge m-U$ for every $j\notin H$. If a stored gap $\tilde m\le m-\max_{j\notin H}\hat s_j$ replaces the computed gap $\hat m$ of \cref{thm:fp32}, the proof of that theorem (\cref{app:fp32}) goes through unchanged, since it uses only $\hat m\le(1+u)(a-b)$ for the computed products $a$ of $\jstar$ and $b$ of the best tail vector. \qed

\paragraph{The A100 accumulation model.} \Citet{khattak2025tensorcores} model the A100's BF16 multiply--accumulate with FP32 output bit-accurately: blocks of eight exact products and the running accumulator are aligned to the largest exponent among them in a 26-bit window (two integer and 24 fractional bits, i.e., one bit beyond the output precision), truncated, summed exactly, and the result is truncated to binary32. If the largest of the nine terms lies in $[2^E,2^{E+1})$, alignment loses less than $2^{E-24}$ on each of the at most eight other terms, and the final truncation less than $2^{-23}$ of the result, so a block errs by less than $(2^{-21}+2^{-23})$ times the sum of the magnitudes of its terms. In a chain of $2h/8$ blocks, the accumulator entering a block is bounded by the magnitudes of all earlier products, so the total error is at most $(2h/8)(2^{-21}+2^{-23})$ times the sum of the magnitudes of the $2h$ products, i.e., $\gamma'\le\TcAccumKm$ for $h=128$. Computing the two terms as separate chains and adding them in FP32, as our kernels do, halves the chain length and only lowers this bound.

\paragraph{Measured accumulation error.} We also measured the accumulation error of our filter directly: a kernel with the filter's tile computation writes every approximate score $\tilde s_j$, which we compare with the exact sum of its $2h$ products computed in FP64. Over $\TcMeasRealPairsB$ billion token--vector pairs of ColNomic, ColPali and ColBERTv2, and on synthetic vectors whose coordinates spread over many binades, the largest error was $\TcMeasMax$ and $\TcMeasSynMax$ times the sum of the product magnitudes, at least $\TcMeasKmTimes\times$ below the bound of the A100 model and $\TcMeasOursTimes\times$ below our $\gamma'$. \rev{The refresh path, whose WMMA tiles multiply both terms of the split into one FP32 accumulator, gives a largest error of $\WmMaxRatio$ over $\WmPairsB$ billion products of the same inputs, $\WmBelowOurs\times$ below our $\gamma'$.} A measurement does not prove the assumption, but it shows the margin by which it holds on our data.

\paragraph{Implementing the bound.} The token norm is computed in FP32 from the sum of squares, multiplied by $1+10^{-5}\ge1+\gamma_h$ and square-rooted with upward rounding; $V_d$ is computed per document in FP64 and rounded up to FP32; the error term $2c_h\|q\|_2V_d$ and $U$ are formed with upward rounding and the stored gap $m-U$ with downward rounding. Triton converts FP32 to BF16 by rounding to nearest even, which the analysis requires, and at start-up we check that the split computed inside the filter kernel matches PyTorch's bit for bit. In the exact dense operator ($R=1$) the segments of a document are merged by taking the largest maximum (the earliest segment on ties) as the candidate and the largest of all other approximate scores, including the other segments' maxima, as the runner-up, so a tie across segments makes the test fail rather than select the wrong vector.

\paragraph{Adversarial ties and near-ties.} Real trajectories rarely put two candidates within the error bound, so we also test the decision boundary directly. We use random BF16 pools with either one query of 32 tokens against 10 documents of 768 or 1{,}030 vectors, or four queries against 32 documents. We copy one token's winner in every document to a position about half a document away, before or after it (in another filter segment for the small pools), and keep the copy (an exact tie), change it at a coordinate where the token is zero (a tie in FP32 between different vectors, so the selection is observable), or move 1, 4, 16 or 64 of its coordinates by one BF16 ulp (near-ties). In \TbManyCases{} further runs we place twelve copies, exact or one ulp apart, across the document, more candidates than a working set holds ($r{+}1=9$). Over all \TbCases{} five-step TTO runs with $\eta\in\{10^{-5},10^{-3}\}$, all five exact variants agree bit for bit with the dense twin in all $\TbComparisonsM$ million comparisons, each of the \TbTiePairs{} observable ties goes to the smaller index, and in the single-copy runs the exact dense filter ($R=1$) falls back on \TbFbLo--\TbFbHi\% of the token--document pairs, against the \TbInjShare\% that carry an injected pair, so both the accepting and the falling-back branch are exercised. With twelve copies, the certified operators refresh \TbManyRefreshLo--\TbManyRefreshHi\% of the documents per call (\TbOneRefresh\% with one copy), and their tensor-core refresh falls back to FP32 on \TbManyCertFbLo--\TbManyCertFbHi\% of the token--document pairs.

\section{Execution details}
\label{app:system}

\begin{algorithm}[h]
\caption{One certified call, document-major. The certify kernel performs phases 1 and 2 of \cref{sec:system}; the three kernels run without host synchronization.}
\label{alg:ccr}
\begin{algorithmic}[1]
\Require query tokens $q_{1:N}$; documents $v_d$; per-pair state $(\qref,\head,\jstar,m_{di},\tilde R_{di})$; guard $\varepsilon$; split factor $P$
\Statex \textbf{Certify} (one thread block per query--document pair $d$)
\State load $q_{1:N}$ into shared memory; $F_d\gets\emptyset$
\For{each token $i$ \textbf{in parallel over warps}}
  \State $t\gets\|q_i-\qref\|_2$ \Comment{warp reduction}
  \If{$m_{di}>\tilde R_{di}\,t+\varepsilon$} \Comment{certificate, \cref{thm:fp32}}
    \State $(s_{di},\hat\jmath_{di})\gets\max_{j\in\head}\textsc{Dot}(q_i,v_{dj})$ \Comment{$r{+}1$ lanes, smallest index on ties}
  \Else\ append $i$ to the compact list $F_d$
  \EndIf
\EndFor
\Statex \textbf{Refresh} ($P$ thread blocks per document with $F_d\neq\emptyset$; block $p$ reads tiles $p,p{+}P,\dots$)
\For{each tile $\mathcal{T}$ of 32 vectors of the block} \Comment{each document vector read once per call}
  \State stage $v_{d\mathcal{T}}$ in shared memory; lane $j$ computes $\textsc{Dot}(q_i,v_{dj})$ for the tokens $i\in F_d$ of its warp
  \State merge into per-token top-$(r{+}2)$ lists by ballot on the current threshold
\EndFor
\Statex \textbf{Merge} (one thread block per document with $F_d\neq\emptyset$)
\For{$i\in F_d$}: merge the $P$ lists; write $\hat\jmath_{di}$, $s_{di}$ and the new $(\qref,\head,\jstar,m_{di},\tilde R_{di})$
\EndFor
\end{algorithmic}
\end{algorithm}

\paragraph{Proof of \cref{prop:batch}.} A block reads only its own query's inputs. Document-level reductions run over the 128 threads of a block in a tree fixed by the thread layout, in which masked and out-of-range threads contribute the same identities ($+0$ to sums, $-\infty$ to maxima); sums over tokens and documents run sequentially in token and pool order and skip padded entries. Every operation of a query thus receives the same operands in the same order as alone; induction over steps concludes. \qed

\paragraph{State.} For every token--document pair the certified operator stores the reference query ($h$ floats), the $r{+}1$ working-set indices in increasing index order (int32), the gap, the inflated radius and the winner, i.e., $4(h+r+4)$ bytes; for $h=128$ and $r=8$ this is 560 bytes per pair, or about 0.2\,MB for a query with $N=37$ tokens and $C=10$ documents. Working-set vectors are \emph{not} cached: the working-set phase reads them from the document by index, so the state is independent of the document length. The radius index holds one FP32 value per vector and is built once per corpus.

\paragraph{Kernel configuration.} The basic FP32 document-major kernels use 256 threads per block (8 warps), $N\le64$ tokens and $h=128$. Working-set products are computed by $\lfloor 32/(r{+}1)\rfloor$ tokens per warp and round, one lane per (token, working-set slot), reading the vector's row with 128-bit loads. The refresh kernel holds the failing tokens ($|F_d|h$ floats), one tile of 32 vectors with rows padded to $h{+}4$ floats, so that rows are 16-byte aligned and 128-bit shared-memory loads are free of bank conflicts, and per-token candidate lists of capacity $r{+}2$ (value and index), i.e., at most 56.5\,KB. It assigns failing tokens round-robin to warps (at most eight per warp) and one vector of the current tile to each lane, which reads four coordinates of its vector and of each of its tokens per shared-memory access. The split factor is $P=\min\{8,\lceil 4\,n_{\mathrm{SM}}/(BC)\rceil,\lceil S/32\rceil\}$ for $B$ queries with $C$ documents each, so that 100-document pools use one refresh block per page once $B\ge5$, and 10-page pools up to eight.

\paragraph{One product, one routine.} Every product is computed by a single lane as $a\leftarrow0$; $a\leftarrow\mathrm{fma}(q_{ik},v_{djk},a)$ for $k=0,\dots,h-1$. The working-set phase and the refresh phase unroll this loop differently (128-bit global loads versus 128-bit loads from shared-memory tiles) but perform the same sequence of fused multiply-adds on the same operands, so they produce identical bits, however the tiles of a document are split over blocks; the code is compiled without fast-math. Ties are broken everywhere by the total order ``larger value first, then smaller index''.

\paragraph{Backward pass and capture.} Both document-major kernels write the selected vector of every pair; the backward pass computes $\nabla_{q_i}=\sum_{d}g_{d}\,v_{d\hat\jmath_{di}}$ by a sequential sum over pages in a separate kernel shared by the certified and dense operators, which makes their gradients bitwise identical whenever their selections and scores are. No kernel synchronizes with the host, and the shared-memory attribute is set during warm-up, so the whole TTO loop can be captured in one CUDA graph.

\paragraph{The fused loop.} The kernel of \cref{sec:system} runs in three modes: an initial mode forms the target $p$ from the initial scores and the complementary scores, a step mode performs one TTO step, and a final mode writes the pool scores. In step mode, a query with $n$ tokens occupies $\lceil nh/128\rceil$ blocks of 128 threads. Thread $d$ of every block sums the $n$ maxima of document $d$ in token order (or reads their sum, which FLASH-MaxSim returns), so every block holds the same document scores; the maximum, the sum of exponentials and $\langle\sigma,r\rangle$ with $r_d=-p_d/(\sigma_d+10^{-8})$ are reduced by a fixed tree (five warp shuffles, then the four warp results in a fixed order), which gives the document gradients $g_d=\sigma_d(r_d-\langle\sigma,r\rangle)/(\tau n)$. Each thread then owns one coordinate $(i,k)$: it accumulates $\sum_d g_d v_{d\hat\jmath_{di}k}$ over the pool in document order with fused multiply--adds, reading the selected vector from the scorer's output or, for scorers that return indices, from the document, and applies $m\leftarrow\mathrm{fma}(\beta_1,m,(1-\beta_1)g)$, $v\leftarrow\mathrm{fma}(\beta_2,v,((1-\beta_2)g)g)$ and $q\leftarrow q-a_t\,(m/(\sqrt v/b_t+\epsilon))$, every other operation rounded once, with $a_t$ and $b_t$ formed in double precision and rounded to binary32 once. Padded tokens are neither summed nor updated, and padded documents are masked out of every sum. On \FvCases{} controlled configurations (the batches of \cref{tab:stepsize} and nine GQR pools from ArxivQA and ESG-human with official and clean queries, $\eta\in\{10^{-5},10^{-4},10^{-3}\}$), the kernel's target and first-step moments agree with a float64 evaluation of the same step to $\FvKernelMix$ and $\FvKernelRel$ relative error. Final queries and scores match the dense twin bitwise in all \FvExactChecks{} operator--configuration comparisons. The fused loop reproduces the autograd top-5 \FvSemTopPhrase, and batches of 16 return every query's bits unchanged for our operators and FLASH-MaxSim (\FvInvOurs{} of \FvInvN{} queries), against \FvInvGqr{} for GQR's scorer in the fused loop and \FvInvGqrOld{} in the autograd loop. A stress test of \cref{prop:batch} on \StCases{} datasets (\StQueries{} test queries at their operating points) draws batches of 16 at random without grouping by length, reverses each batch, and pads single queries to 64 tokens and 40 documents: of \StDenseN{} comparisons per method, the final query had the same bits as alone in \StDenseQ{} for our exact dense and \StCertQ{} for our certified operator, \StIeeeQ{} and \StTfQ{} for FLASH-MaxSim in FP32 and TF32, and \StGqrQ{} for GQR's scorer.

\paragraph{Tensor-core kernels.} The kernels of \cref{sec:tc} and the pipelined FP32 reference support up to 96 query tokens. Documents are kept in FP32 for the dense twin and in a BF16 copy, which is exact because the stored vectors are BF16 numbers (checked when the copy is made). The refresh kernel stages tiles of 32 BF16 document vectors in shared memory with asynchronous 16-byte copies into two buffers, so that the next tile loads while the current one is processed; each warp owns up to 4, 8 or 12 failing tokens (a template parameter chosen from the number of failures), whose two BF16 terms are staged once per call, and computes its tokens' approximate scores for the tile with $16\times16$ BF16 tensor-core fragments; per-token candidate lists of $r{+}2$ entries are updated by warp ballots against the current threshold. The merge kernel combines the lists of the blocks that share a document, recomputes the $r{+}1$ head candidates with the FP32 routine, applies \cref{thm:tc} with upward-rounded bounds, and sends failing tokens to the FP32 refresh of the same kernel family. The exact dense operator uses the Triton kernel of \cref{sec:system} with blocks of 32 tokens and 64 vectors; its grid has one program per document, token block and segment, with as many segments as needed to launch about two programs per streaming multiprocessor. The verification kernel assigns one thread per token--document pair, merges the segments, recomputes the winner with the FP32 routine and applies \cref{thm:tc} with $R=1$; the rejected pairs are refreshed in FP32 by the refresh kernel above. The counters of rejected pairs are reset by the filter kernel itself, so a call launches four kernels (filter, verification, and the refresh and merge of rejected pairs) and no memory initialization.

\paragraph{Design ablation.} \Cref{tab:ablation} adds the design steps one at a time. With 16 queries and 100-document pools, tensor-core filtering is what makes the exact dense operator competitive, and a FLASH-style streaming kernel doubles the gain of a WMMA filter; BF16 storage with double buffering and tensor-core refreshes speed up the certified operator most at large steps, where refreshes dominate. With a single request and a GQR pool, there is too little work per call for tensor cores to pay off, and the FP32 document-major kernels are as fast or faster; this is why the executor is chosen per dataset (\cref{sec:setup-exp}). Fusing the FP32 verification into the Triton filter kernel is also exact (\VsixCases{} configurations, no difference in lockstep) but runs at only $\VsixSpeedLo$--$\VsixSpeedHi\times$ the speed of the separate verification in every setting of \cref{tab:stepsize,tab:stepsize-all}; we attribute this to the sequential 128-term FMA chain of each token, whose operands the filter program loads with strided accesses, and keep the verification in a separate CUDA kernel.

\input{tables/ablation_table}

\paragraph{Refresh ablation.} \Cref{tab:v4} isolates the two refresh optimizations---128-bit shared-memory loads and the split over blocks---by comparing the kernels above with an otherwise identical variant that refreshes each page in a single block with scalar loads. The two variants compute every product with the same routine and are bitwise identical to each other and to the dense twin in all calls; the optimized refresh is $\VfCertOverVtwo\times$ faster for the certified kernel and $\VfDenseOverVtwo\times$ for the dense twin (geometric means over $\VfCases$ configurations).

\input{tables/v4_table}

\begin{figure}[h]
\centering
\includegraphics[width=\linewidth]{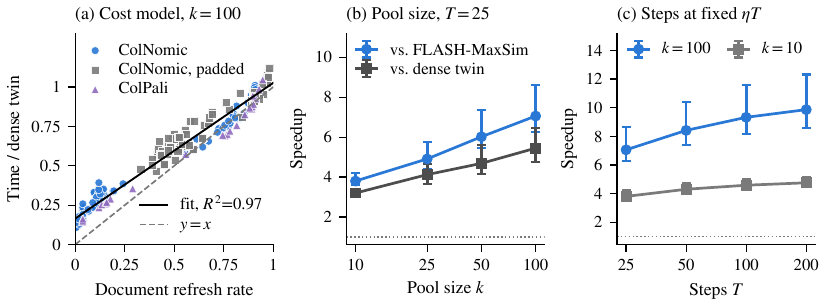}
\caption{Controlled workloads (primary-retriever pools, FP32 document-major kernels, whole-loop CUDA graphs). (a) Whole-loop time with the certified operator relative to the dense twin against the document refresh rate, for all 100-document configurations, with the least-squares line. (b) Speedup over FLASH-MaxSim in FP32 and over the dense twin as the pool grows, on four ColNomic batches from TAT-DQA and Biomedical-v2 ($\eta=10^{-5}$, $T=25$; geometric mean, bars show the range). (c) Speedup over FLASH-MaxSim for runs with more, smaller steps ($\eta T$ fixed).}
\label{fig:scaling}
\end{figure}

\paragraph{Cost model.} \Cref{fig:scaling}a plots the whole-loop time with the FP32 certified operator relative to that with its dense twin against the document refresh rate for every 100-document configuration of the controlled workloads of \cref{app:padding}, with a least-squares fit. Larger pools amortize the fixed cost of certification (\cref{fig:scaling}b), and more, smaller steps at a fixed $\eta T$ raise the certified fraction, as \cref{thm:path} suggests (\cref{fig:scaling}c).

\paragraph{Pair-parallel versus fused execution.} \Cref{tab:phase} compares execution schemes on 28 batches of GQR's padded ColNomic queries with 10-page pools, $T=25$ and step sizes up to $10^{-3}$, where tokens fail often. Under whole-loop CUDA graphs, the pair-parallel certified kernel, which reads a document once for every failing token, takes $\EtGraphOldCertOverFlashQ\times$ the time of FLASH-MaxSim in FP32, and document-major execution removes most of this penalty.

\input{tables/phase_table}

\paragraph{Step size and workload.} \Cref{tab:stepsize} separates step size, pool size and batch size on fixed batches outside the development-set selection, in the autograd loop with $T=25$. With 16 queries and 100-document pools, GQR's scorer, which materializes every product before taking the maxima, runs at only $\SKhGsA\times$ the speed of FLASH-MaxSim in FP32; the exact dense operator on tensor cores runs $\SKhDfA\times$ faster than FLASH-MaxSim in FP32 and close to its TF32 path ($\SKhTfA\times$), and certification adds the savings of skipped scans: at $\eta=10^{-5}$ the certified operator refreshes $\SKhPagesA\%$ of the documents per call and runs $\SKhCtA\times$ faster, and at $10^{-4}$ it still leads ($\SKhCtB\times$). As the step grows, token amplification takes over, and at $\eta=10^{-3}$ the exact dense operator is the better choice. \Cref{tab:stepsize-all} complements \cref{tab:stepsize} with 10-document pools and with the official, zero-padded ColNomic queries.

\input{tables/stepsize_table}

\input{tables/stepsize_all_table}

\section{Experimental details}
\label{app:setup}

\input{tables/splits_table}

\paragraph{Data and embeddings.} On ViDoRe we use the query and page embeddings of ColNomic-7B and ColPali-v1.3 produced by GQR's released embedding pipeline (\cref{tab:splits}); ColPali embeddings exist for twelve of the fourteen splits. ViDoRe v2 ESG-human has graded relevance labels, the other v2 splits a single grade and v1 binary labels; nDCG uses linear gains, as in \texttt{pytrec\_eval}. The complementary retrievers read the text of each page, which we extract with RapidOCR; GQR used Docling, and page text is the one known difference between our pipeline and the released one. On BEIR we use the test splits of SciFact, NFCorpus, FiQA and SciDocs; ArguAna is left out because its queries are corpus documents that the standard evaluation must exclude from their own rankings. ColBERTv2 runs the released checkpoint with its query and document encoders re-implemented in \texttt{transformers}: queries carry the \texttt{[Q]} marker and are augmented with \texttt{[MASK]} tokens to 32 positions, documents carry the \texttt{[D]} marker, are truncated to 180 tokens and lose punctuation tokens, and all vectors are 128-dimensional and L2-normalized, then stored in BF16. Documents shorter than the longest are padded with copies of their own vector nearest to their centroid. A duplicate never exceeds the maximum, and ties go to the smaller, real index, so every maximum and every selected vector equals that of the unpadded document (we verified this bitwise against masked scoring); Qwen3-Embedding-4B encodes BEIR with a maximum length of 512 tokens.

\paragraph{Protocol.} Pools are the union of the two retrievers' full-corpus top-10, with duplicates removed in index order as in the released code; targets use $\alpha=\tfrac12$ and $\tau=1$, the KL divergence uses the released stabilizer $10^{-8}$, and Adam uses its defaults. Every configuration records nDCG@5 and nDCG@10 of the re-ranked pool every five steps up to $T=100$. The development split is the first 10\% of a random permutation with seed 42, and $(\eta,T)$ is selected in the released order (step sizes ascending, then step counts ascending, replacing the incumbent only on strict improvement), which keeps $(\eta,T)=(10^{-5},5)$ when no configuration improves on the development split. Queries of a dataset are optimized in batches of up to 64 with token and pool masks, which is mathematically equivalent to per-query optimization because Adam acts coordinatewise and the losses are summed; on a test set of queries our batched implementation matches the released \texttt{optimize\_queries\_union} to within $2\times10^{-6}$ in every score. \Cref{tab:ops} lists the selected operating points.

\paragraph{Page text.} \rev{To measure how much page text matters, we converted all four ViDoRe v2 splits with Docling 2.94.0, the version GQR pins, using GQR's conversion code, encoded the text with Linq and reran the grid with the same ColNomic embeddings and selection rule, rebuilding each union pool from Linq's new top-10 as GQR's protocol does (\cref{tab:docling}); the runs on our OCR text reproduce \cref{tab:quality-full} exactly. Docling text weakens Linq alone on three splits, most on ESG (\DkEsgTeachOcr{} to \DkEsgTeachDocling{} nDCG@5) and ESG-human (\DkEsghTeachOcr{} to \DkEsghTeachDocling{}), and strengthens it on Economics. GQR's gain falls from \DkVtwoGainOcr{} to \DkVtwoGainDocling{} on average (95\% CI [\DkVtwoCiLo, \DkVtwoCiHi]), mostly on ESG-human (\DkEsghGainOcr{} to \DkEsghGainDocling{}), and the interval contains the $+$2.5 that GQR reports. Linq alone averages \DkVtwoTeachDocling{} on our Docling text against 55.3 reported, so the two conversions are close but not identical. All other tables keep OCR text.}

\input{tables/docling_table}

\input{tables/quality_full_table}

\input{tables/ops_table}

\paragraph{Larger pools.} GQR's official pools hold at most twenty documents. To test whether our conclusions depend on this choice, we rerun the grid with the union of the two retrievers' top-50 for ColNomic (clean queries) with both complementary retrievers and for ColBERTv2 with Qwen3, select $(\eta,T)$ again on the same development split (\cref{tab:pool}), and time the selected operating points on six test queries per dataset (\cref{tab:latency-k50}). With these pools and the autograd loop, our exact operator runs at $\TNomQwFiftyOursVsScorer\times$ the speed of GQR's FP32 scorer with ColNomic and $\TCbQwFiftyOursVsScorer\times$ with ColBERTv2, whose short passages and large selected steps leave little to certify, and whole-loop capture gains more over the released loop than with GQR's pools. Served in batches of 64 in the fused loop (first 64 test queries per dataset), our exact operator selected on development queries processes $\KfNomQwOursTcBig\times$ (ColNomic) and $\KfCbQwOursTcBig\times$ (ColBERTv2) as many queries per second as GQR's scorer with these pools, against $\SvNomQwOursTcBig\times$ and $\SvCbQwOursTcBig\times$ with GQR's pools; FLASH-MaxSim's TF32 path is $\KfNomQwTfVsOursTcBig\times$ and $\KfCbQwTfVsOursTcBig\times$ as fast as ours, and GQR's scorer changes the final bits of $\KfInvGqrNotBig\%$ of the queries (\cref{tab:serving-groups}).

\input{tables/pool_table}

\input{tables/latency_table}

\input{tables/latency_k50_table}

\paragraph{Timing.} For every dataset we time its first two development queries, which select our exact operator, and its first twelve test queries, which are reported. The autograd loop is a functional TTO loop whose Adam update uses the formulas of \texttt{torch.optim.Adam}, and all its methods are captured in the same way as the fused loop; we run it twice outside capture, capture one run, replay it twice, and report the median of five timed replays. The released loop runs eagerly with \texttt{torch.optim.Adam} and one optimizer per query (the release shares one optimizer across all queries, whose per-step cost grows with their number); we report the median wall-clock time of three runs after one warm-up. All methods of a query run in the same process on the same inputs. Replays include every cost of the captured loop, including the reset of the certified operator's state. Building the operator, two warm-up runs and the capture take $\OtCaptureMs$\,ms for the certified tensor-core operator (median), the time of $\OtAmortize$ replays. \rev{\Cref{app:serving} serves new requests from graphs captured once per shape, with updated inputs and corpus-level bounds.}

\Cref{tab:latency} reports the same single requests with every scorer in the autograd loop (measured in an earlier run with the same operating points and queries).

\paragraph{Serving.} Each dataset serves its first 64 test queries (all of them for smaller test sets) at its operating point. Queries are sorted by token count and cut into batches of 16 or 64, so a batch of 64 holds all served queries of a dataset, whatever their length; a batch pads its pools to the largest one by repeating a pool's first document and masks the padding, and pads short queries with copies of their first token, which the fused loop neither sums nor updates and FLASH-MaxSim masks through its query lengths (zero vectors would tie with every document vector and send the tensor-core filter to its FP32 fallback). Every method runs the same batches. These masks exclude only padding added for serving; the zero tokens of official ColNomic queries remain part of the optimized query. Each batch runs twice eagerly, which checks run-to-run determinism, and once captured (two warm-ups, capture, two replays, five timed replays); throughput is the number of queries divided by the sum of the batch medians. Invariance compares every query's final pool scores in a batch with those of its single request, and the exactness check compares the final scores of all our exact operators. On the timed queries, GQR's scorer reaches the same final top-5 in the fused and autograd loops for \DetOldGqrVsFused{} of \DetTimed{} queries, and repeated autograd-loop runs returned the same bits for \DetOldGqr{}, \DetOldIeee{} and \DetOldTf{} of them with GQR's scorer and FLASH-MaxSim in FP32 and TF32. A second run serves 64 test queries drawn at random from each test set (seed 1; all of them for smaller test sets) with the same operating points and development queries: at $B=64$, \method{} serves $\SrOursTcBig\times$ as many queries as GQR's scorer and $\SrOursTcVsIeeeBig\times$ as many as FLASH-MaxSim in FP32 (first 64: $\SvOursTcBig\times$ and $\SvOursTcVsIeeeBig\times$), TF32 is $\SrTfVsOursTcBig\times$ faster still, and GQR's scorer changes the final scores of $\SrInvGqrNotBig\%$ of the queries (\SrInvGqrTopParenBig), our exact operators of $\SrInvDenseNotBig\%$ and $\SrInvCertNotBig\%$. Per combination, the random sample's speedup over GQR's scorer is \SrRatioLo--\SrRatioHi{} times that of the first 64 (within 10\% for \SrWithinTen), \method{} is faster than GQR's scorer on \SrFaster{} combinations (at least $\SrMinSpeed\times$), and choosing the operator in hindsight would add \SrRegret\%; the two samples share \SrOverlap\% of their queries. Alone, the two development queries of a combination would choose different operators for \SvDevFlip{} combinations; for \SvDevPairRight{} the choice from both is the faster operator at $B=64$, whereas the other query alone would lose up to $\SvDevWorstX\times$. Summing the single-request times of every pair of the first \SdDevMin--\SdDevMax{} development queries of each combination (\SdPairs{} pairs), the rule picks the faster operator at $B=64$ for \SdBestPct\% of the pairs and is \SdLossMean\% slower than the faster one on average (geometric mean; at most $\SdLossMax\times$). Single requests predict the faster batch operator for \SdAgree{} combinations; the largest losses arise on \SdWorstWhere, where the certified operator takes $\SdWorstBOne\times$ the dense one's time alone but serves $\SdWorstBBig\times$ as many queries at $B=64$, so single-request and batch rankings disagree. Timing all \DbDevMin--\DbDevMax{} development queries of a combination as one batch instead picks the faster operator at $B=64$ for \DbBatchRight{} of \DbSplits{} combinations and loses \DbBatchLoss\% on average (at most \DbBatchLossMax\%); the same queries timed alone pick it for only \DbAllRight{} (\DbAllLoss\%, at most $\DbAllLossMaxX\times$) and the first two alone for \DbSingleRight{} (\DbSingleLoss\%, at most \DbSingleLossMax\%), so the gain comes from timing a batch, not from timing more queries. On the random test sample the three rules pick it for \DbRandBatchRight, \DbRandAllRight{} and \DbRandSingleRight{} combinations. Batches of 64 hold queries of all lengths, and \MxPadBig\% of their query tokens are padding; random instead of length-grouped batches of 16 raise the padded share from \MxPadGrouped\% to \MxPadMixed\%, and \method{} then serves $\MxOursTcMid\times$ as many queries as GQR's scorer ($\SvOursTcMid\times$ grouped), TF32 is $\MxTfVsOursTcMid\times$ faster ($\SvTfVsOursTcMid\times$), and GQR's scorer changes the final scores of $\MxInvGqrNotMid\%$ of the queries, our exact operators of $\MxInvDenseNotMid\%$ and $\MxInvCertNotMid\%$.

\input{tables/serving_lean_table}

\input{tables/serving_groups_table}

\paragraph{Reranker distillation.} Pools are ColBERTv2's full-corpus top-100 under GQR's scoring. The reranker bge-reranker-v2-m3~\citep{chen2024bgem3} scores every query--passage pair in FP16 with inputs truncated to 512 tokens, and the target is the softmax of its logits ($\tau=1$, $\alpha=1$). $(\eta,T)$ is selected from $\CeGridLr\times\CeGridT$ and $T=0$ on the development split (seed 42) by nDCG@10 of retrieval from the whole corpus with the refined query, ties going to fewer steps\CeBoundaryPhrase; the test split runs the selected point. Quality runs use our exact dense operator in batches of 64, which by \cref{prop:batch} gives every query the result it gets alone. Timing and bitwise checks at the selected point use the first 64 test queries at $B\in\{16,64\}$ and the first twelve at $B=1$; the first two development queries at $B=1$ select our exact operator, as in \cref{sec:setup-exp}.

\paragraph{Lockstep and FP64 checks.} Along the dense twin's trajectory, at each of the $T{+}1$ scoring calls, every exact operator is called on the same query with its own state; its values and selected vectors must equal the twin's bitwise, and the FP64 product of each selected vector must be within $10^{-6}$ of the FP64 maximum over the document. Queries longer than 64 tokens use the FP32 tensor-core-free path of our kernels as the reference.

\paragraph{Test-set audit.} At each dataset's operating point, we run TTO on its first $\ExCap$ test queries in index order (all of them for smaller test sets; $\ExQueries$ of $\ExTestTotal$ test queries overall) with the autograd loop, in batches of up to 64 queries of equal length, once with each scorer: the dense twin, the tensor-core exact dense and certified operators, GQR's einsum scorer, and FLASH-MaxSim in FP32 and TF32. We compare the final pool scores with the twin's bitwise and the rankings they induce, and we audit the premise of \cref{thm:fp32} by checking that the largest token norm along every trajectory stays below $Q$; at least $\ExQMargin\%$ of the additive margin $3.2\,\eta\sqrt h\,T$ remained unused. We also rerun the released loop of the grid (\texttt{torch.optim.Adam}, the grid's mixed batches of all queries) up to the selected step count; on the audited queries its nDCG@5 equals the stored grid value for $\ExRelStoredSame\%$ of them, and \ExRelTopPhraseApp. Differences in average nDCG@5 are tested with paired permutation tests. The queries served in \cref{sec:main} are the first 64 of these, and \cref{sec:exactness} compares their nDCG@5 in the fused loop with the released loop's.

\paragraph{Certificate parameters.} Radii, the BF16 copies and the norm bounds $V_d$ depend only on the document and would be computed once per corpus; our experiments compute them for the documents of each pool before timing ($\OtParamUsDocVidore$\,\textmu s per page and $\OtParamUsDocBeir$\,\textmu s per passage on the A100, including the guard). Radii are computed in FP64 by the Gram identity and inflated as described in \cref{app:fp32}. $V$ is the largest vector norm in the query's pool and $Q$ the largest initial token norm plus $3.2\,\eta\sqrt h\,T$, which dominates the Adam bounds of \cref{lem:adam,lem:adam-fp32} for all $T\le200$ ($\rho_{200}=\RhoTwoHundred$); the guard $\varepsilon$ is rounded up to FP32.

\paragraph{Hardware and software.} One NVIDIA A100-SXM4-80GB, PyTorch 2.8.0 with CUDA 12.6 and Triton 3.4.0; PyTorch's TF32 is disabled and matmul precision is ``highest'', so TF32 is used only by FLASH-MaxSim's released tensor-core path and by the TF32 modes of the batch-invariant baselines in \cref{tab:bi}. Our CUDA kernels are compiled with \texttt{-O3} for \texttt{sm\_80} and without fast-math. \rev{The batch-invariant products of \cref{tab:bi} set their precision explicitly; on a $256{\times}128$ by $128{\times}512$ product their largest normwise error against FP64 is $\BiProbeIeee$ in IEEE FP32 and $\BiProbeTf$ in TF32.}

\rev{\paragraph{Tuned baselines and TF32 recheck.} Each ratio in \cref{tab:bi} compares \method{} with a route timed in the same run, and runs are timed separately, so GQR's row can differ from \cref{tab:serving} in the last digit ($\BiVsGqrMid\times$ against \revb{$\LnNewVsGqrSixteen\times$} at $B=16$). For \cref{tab:bi} we also tuned the batched FP32 product: for each bucket of batch, token and pool size, we time all \TnConfigsBmm{} combinations of tile sizes, warps and pipeline stages and keep the fastest. A fused variant that keeps each token's maximum and index inside the kernel instead of materializing all scores (\TnConfigsFused{} configurations, including splitting a page across thread blocks) is slower: \method{} serves $\TnVsFusedIeeeBig\times$ as many queries at $B=64$. On a 16-query batch every configuration returns the same bits, since none changes the order of a dot product's multiply--adds, and both tuned products equal the twin on all \TnN{} test queries. The TF32 recheck operator is \revb{the base} exact dense operator \revb{($R=1$)} with the filter replaced by one TF32 product of the FP32 query and the BF16-exact page; its bound follows \cref{thm:tc} with a query representation error of $2^{-10}$ instead of $2^{-16}$, $\TnCoefRatio\times$ wider, and the FP32 recheck and fallback are unchanged. Over all test queries, $\TnFallbackTfPct\%$ of token--document pairs fall back, against $\TnFallbackBfPct\%$ with the two-term BF16 filter \revb{(also $R=1$; with $R=2$, a median $\LnFallbackDenseMedPct\%$, \cref{app:lean})}. The fastest tuned TF32 kernel serves $\TnFusedTfFasterBig\times$ as many queries as \method{} at $B=64$ and matches the twin on no query.}

\section{Padding tokens in the released pipeline}
\label{app:padding}

\emph{Setting of this and the next two appendices.} These analyses study the certificates themselves on controlled workloads: pools of the primary retriever's top-$k$ pages ($k=10$ or $100$), a fixed $T=25$ and step sizes $\eta\in\{10^{-5},10^{-4},5{\times}10^{-4},10^{-3}\}$, with float64 replays where stated. They are independent of GQR's union pools and development-set selection, and their conclusions concern the certificates, not GQR's quality.

GQR's released code encodes the queries of a split in batches and stores every output row of the retriever, including the positions that pad a batch to its longest query, and pads the stored queries once more to a common length for scoring. ColNomic's encoder returns zero vectors at the padding positions, so these positions become query tokens that are exactly zero; our embeddings follow the same procedure with batches of eight queries. Over the fourteen splits, $\PadShare\%$ of ColNomic's query tokens are such zeros, and $\PadQueryShare\%$ of the queries contain at least one (\cref{tab:splits}); ColPali's stored queries contain none. A zero token contributes $\max_j\langle 0,v_{dj}\rangle=0$ to every page, so initial scores and rankings are those of the query without it, up to the factor $1/N$, which is larger without padding and sharpens the softmax target of GQR. Its gradient is a weighted sum of the selected patches of all pages, each the first one in index order since all its products tie, and Adam moves it by at most $\eta\sqrt h$ in the first step. From then on it behaves like a free token that the optimization steers, so TTO on a padded query optimizes a different objective than on the query without padding. Such tokens resemble the query augmentation of ColBERT~\citep{khattab2020colbert}, except that ColBERT's \texttt{[MASK]} tokens receive contextual embeddings from the encoder, whereas these start at zero and are shaped only by TTO.

The first-round nDCG@5 of every ColNomic query is the same with and without its padding tokens, as it must be, and the effect of TTO barely changes: under GQR's official protocol, with each format's own selected operating point, the test nDCG@5 of the clean queries differs from that of the official ones by \QPairQw{} points with Qwen3 and \QPairLq{} with Linq, paired over $\QPairQwQueries$ test queries (\cref{sec:quality}).

\Cref{tab:padding} splits the certificate failures of the float64 replay by token type. Padding tokens fail on most calls at every step size, while real tokens fail rarely at small steps; since a page is read whenever any of its tokens fails, the padding tokens alone set the page refresh rate of padded queries, and removing them lowers it to that of the real tokens. \Cref{tab:hierarchy-asis} repeats the certificate hierarchy of \cref{tab:hierarchy} on the padded queries.

\input{tables/padding_table}

\input{tables/hierarchy_asis_table}

\section{Certificate hierarchy: protocol and full results}
\label{app:hierarchy}

\input{tables/hierarchy_table}

\paragraph{Protocol.} For each of TAT-DQA, Biomedical-v2 and Energy we draw $\HierQueries$ queries uniformly at random (fixed seed), remove their padding tokens (\cref{app:padding}), build top-10 pools by initial MaxSim, and run exact GQR in float64 (Adam, 25 steps, $\alpha=0.5$, $\tau=1$) at each step size. Every certificate is replayed along the same trajectory with its own per-pair state; a pair that fails is refreshed exactly, and every certified call is checked against the full float64 maximum, so all certificates below are exact by construction and differ only in how often they certify. The first call of each run is a full scan for every certificate. \emph{Reuse} is the fraction of token--page calls that are certified; \emph{Refresh} is the fraction of page--calls with at least one refreshed token. \Cref{tab:hierarchy} averages over the three splits and \cref{tab:hierarchy-ds} reports each split at $\eta=5{\times}10^{-4}$.

\paragraph{Certificates.} \emph{Winner only}: the working set is the maximizer alone, with the gap to the runner-up and the page diameter as radius. \emph{Gap--radius}: \cref{prop:cert} with $r{+}1=9$. \emph{Optimal ball}: \cref{prop:ball}. \emph{Best anchor in working set}: a tail patch is excluded if some working-set patch $a$ beats it with margin $\langle\qref,v_{da}-v_{dj}\rangle>\|\dq\|_2\|v_{da}-v_{dj}\|_2$. \emph{Clustered directions}: after a failed gap--radius test, each page's patches are grouped into 32 $k$-means clusters with centers $\mu_c$ and radii $r_c$, and cluster $c$ is excluded if $G_c+\langle\dq,v_{d\jstar}-\mu_c\rangle-\|\dq\|_2r_c>0$, with $G_c$ the smallest reference gap in the cluster. \emph{Low-rank directions}: the tail is bounded through a 16-dimensional principal subspace of the page and the residual norms. \emph{Oracle}: a call is certified whenever the true maximizers lie in the working set of the last refresh.

\paragraph{Per-patch exclusion.} Applying \cref{prop:ball} to each tail patch separately excludes patch $j$ whenever $g_j>\|\dq\|_2\delta_j$, with $g_j$ its reference gap to $\jstar$ and $\delta_j=\|v_{d\jstar}-v_{dj}\|_2$. A token that fails the gap--radius test then rescans only $\head$ and the patches it cannot exclude, without moving its reference, or the whole page if more than half of the page remains. Counting a page read as the union of the rescanned rows plus the stored gaps and distance rows ($2S/h$ rows per failing token), the streamed data at $\eta=10^{-4}$, $5{\times}10^{-4}$ and $10^{-3}$ is $\PatchLrBCost\%$, $\PatchLrCCost\%$ and $\PatchLrDCost\%$ of a dense run, against $\PatchLrBGapRadius\%$, $\PatchLrCGapRadius\%$ and $\PatchLrDGapRadius\%$ for the gap--radius test and $\PatchLrBOracle\%$, $\PatchLrCOracle\%$ and $\PatchLrDOracle\%$ for the oracle.

\input{tables/hierarchy_by_dataset}

\section{The price of exactness and the working-set size}
\label{app:inexact}

\paragraph{Non-exact reuse.} To measure what exactness costs, we disable the certificate after the first call: the certified kernel then evaluates every pair on the working set of its first full scan for the rest of the run and never refreshes. This is the cheapest reuse our kernels can perform, but it is no longer exact. \Cref{tab:inexact} compares it with the exact certified kernel and the dense twin on one batch per split (16 clean ColNomic queries of equal length, or the largest such batch) and compares its rankings after TTO with the exact ones.

\input{tables/inexact_table}

\paragraph{Working-set size.} \Cref{tab:rsweep} varies the working set from the maximizer alone ($r{+}1=1$) to 15 patches. Larger working sets certify more interactions at the price of more products per certified pair; every size is exact and passed the lockstep check.

\input{tables/rsweep_table}

\section{Deployment changes and regression tests}
\label{app:deploy}

\rev{\paragraph{Protocol.} We use the ReFIT setting of \cref{sec:ce} at the operating points selected there, on all \DcN{} test queries of the four BEIR datasets. Seven executors (\cref{tab:deploy}) each run in four batch compositions: alone, in batches of 16 and 64 grouped by token count and index, and in batches of 64 formed in a random order (seed 1). ColBERTv2 queries always have 32 tokens and pools 100 documents, so no batch is padded, and GQR's autograd loop can run whole batches with the KL divergence summed over queries, which is mathematically the same as optimizing every query alone. For every distinct refined query, identified by the bytes of its tokens, we score the whole corpus with MaxSim in FP64 on one GPU and sort by score with ties broken by document index; top-10 and top-100 are compared as ordered lists and, where stated, as sets of documents. The three exact operators reproduce the dense twin's refined queries in every batch composition.}

\rev{\paragraph{Noise and regression tests.} Batching moves the autograd loop's refined queries by a median relative norm of $\DcAgNoiseMedMin$ to $\DcAgNoiseMedMax$ per dataset, but by up to $\DcAgNoiseRelMaxPct\%$ for the worst query of a dataset. The regression test of \cref{sec:deploy} compares, per query, the batched output of a changed loop with the single-request output of the unchanged loop, and flags a query when their relative difference exceeds the largest difference that batching alone produced on that dataset, the smallest tolerance with no false alarm. The Adam-$\epsilon$ change alters the top-100 of \RgEpsTopHundred{} queries and the top-10 of \RgEpsTopTen; the missing step alters the top-100 of all and the top-10 of \RgStepTopTen{}. A test that flags a dataset when any of its queries exceeds the tolerance catches both changes on all four datasets; the per-query tests of \cref{sec:deploy} matter when individual results are audited. A per-query test can also use zero tolerance with the autograd loop if its reference reruns the unchanged loop on exactly the production batch: the changed outputs then differ for $\RgFixedBatchAgDetectedPct\%$ of the changed queries, provided the loop is deterministic for a fixed batch. This requires logging and reproducing each batch's composition, order and kernels; with \method{}, a single replay suffices.}

\section{Serving new requests from persistent graphs}
\label{app:serving}

\rev{For every operator, batch size and token bucket (multiples of eight), we capture one CUDA graph of the whole loop on the first batch that needs it and keep it. A new batch is staged in pinned host memory (query tokens padded with copies of the first token, targets, pool masks, token counts and the pool's document indices; missing rows are copies of the first request and are discarded), copied into the graph's static buffers, and the pool's FP32 documents, their BF16 copies, page-norm bounds and FP32 radii are gathered with \texttt{index\_select} from tensors precomputed once per corpus. The certified operator then uses a guard computed from the largest query-token norm of the dataset and the largest vector norm of the corpus, which is at least as large as the per-batch guard and only makes certificates more conservative, so values and selections are unchanged (\cref{thm:fp32}). After the replay, the final scores are copied back to the host. We serve the 64 test queries of every combination in length-grouped batches twice, the first time including captures, and report the second pass; captures take \GrCaptureMs\,ms per graph (median). Inputs and operating points are those of \cref{sec:main}, and so is the operator choice: the batch rule for $B=16$ and 64, and for $B=1$ the single-request launch configuration chosen as in \cref{tab:serving}, served from its own graphs (\GrSingleBits{} more results, all equal to those of \cref{tab:serving}). With all input updates, single requests run at $\GrSingleVsGqrOne\times$ GQR's scorer ($\GrSingleFreshVsGqrOne\times$ with replays only). \Cref{tab:reuse} gives the result per retriever. The served lead is smaller than the replay-only lead for two reasons: token buckets and pools are padded to fixed shapes, which costs \method{}'s kernels more than GQR's \texttt{einsum} (the replays alone give \method{} $\GrReplayVsGqrBig\times$ at $B=64$), and staging and gathering take a larger share of \method{}'s shorter replays ($\GrOursInputShareBigPct\%$ of the batch time at $B=64$).}

\input{tables/reuse_table}

\section{Single-request profile}
\label{app:profile}

\rev{We profile one graph replay of the fused loop per query (CUDA events for the replay time, the PyTorch profiler for the kernels inside three replays) for the first four test queries of every combination, alone. \Cref{tab:kernels} gives the shares of the replay time. GQR's scorer spends its time in one matrix product and one reduction per step, the product run by \KbGemmBlocks{} thread blocks (median). \method{}'s operators split a step into dependent phases, certify, refresh and merge for the certified operator and filter, verify and fallback scan for the exact dense one. Launched as for batches, with at most one thread block per pool document and phase, GQR's pools of at most 20 documents give (medians) \KbCertifyBlocks{} thread blocks for the certificate test and for merging, \KbRefreshBlocks{} for refreshes, \KbFilterBlocks{} for the tensor-core filter and \KbVerifyBlocks{} for FP32 verification, which recomputes each winner with one sequential chain of $h$ fused multiply--adds, as the fixed summation order requires. Most of the A100's 108 multiprocessors stay idle, and a step of the exact dense operator takes \KbStepUsDense\,$\mu$s against \KbStepUsGqr\,$\mu$s for GQR's scorer (medians over combinations).}

\rev{\paragraph{Single-request launch configuration.} For single requests the two tensor-core operators launch the same computations over more thread blocks. Verification gives each (page, token) pair its own warp, which reads the query token and the candidate vector with coalesced loads and runs the same multiply--add chain; refresh splits a page into up to 32 parts instead of 8, and each part keeps its best candidates by warp-wide selection rather than by inserting them lane by lane; merging reduces the parts across a warp and splits the tokens of a page over several thread blocks. No product changes its order of multiply--adds, and maxima and selected vectors are fixed by the order of value, then index, which no partition or reduction order changes; the results are therefore bitwise identical to the batched configuration, which we checked for every served test query (up to 64 per combination) of all \SvSplits{} combinations, alone and in batches of 16 and 64. Verification then runs on \KbSmallVerifyBlocks{} thread blocks and refreshes on \KbSmallRefreshBlocks{}, and a step of the exact dense operator takes \KbStepUsSmallDense\,$\mu$s; filter, verification, refresh, merge and the Adam update each take a few microseconds (\cref{tab:kernels}), so fusing kernels is one possible next step. The certificate test of a token needs that token's Adam update from the previous step, so for a given token the two cannot overlap, although tests of some tokens could overlap with updates of others. As an idealized bound, subtracting the certificate-test kernels' recorded time ($\KbSmallCertCertifyPct\%$ of the certified operator's replay time, median) and keeping all other kernels unchanged gives $\KbStepUsSmallCertNoTest\,\mu$s per certified step, against $\KbStepUsSmallDense\,\mu$s for the exact dense operator; certification would then be faster on \KbNoTestFaster{} of \KbSplits{} combinations, and choosing the faster operator per combination would raise single-request throughput by $\KbNoTestGain\times$ (geometric mean; at most $\KbNoTestGainMax\times$). We therefore did not build such a kernel; at $B=1$ the exact dense operator is the faster one on every combination.}

\rev{\paragraph{Connected pipeline.} \Cref{tab:e2e} serves the first 16 test queries of every dataset one at a time and the first 64 as one batch (three timed repetitions), after a pass that captures every graph shape and warms up the encoders. Each stage consumes the previous stage's output: the query encoders' live output (the primary retriever and Qwen3-Embedding-4B, or ColBERTv2 alone for ReFIT), the first stage (exhaustive MaxSim over the corpus plus the dense retriever and the pool union, or the top-100 and 100 cross-encoder scores), TTO in a persistent graph including input updates, and the final ranking (for ReFIT, a second full-corpus retrieval). Each request runs twice: once timed end to end with a single synchronization at the end, and once synchronized at stage boundaries for the breakdown. The encoders run in BF16 (ColNomic, ColPali) or FP16 (ColBERTv2, Qwen3). Their live output can differ in rounding from the stored embeddings, which were encoded in other batch sizes and, for Qwen3 on ViDoRe, in FP32, so the certificate parameters include the live tokens and the rankings serve only for timing. ReFIT's cross-encoder scores the 100 pool documents of each query in FP16.}

\input{tables/latency_fused_table}

\input{tables/e2e_table}

\input{tables/kernel_table}

\input{tables/ce_table}

\FloatBarrier  %
\section{Portability to Hopper}
\label{app:hopper}

\rev{We reran the tensor-core and exactness experiments of \cref{app:tc,app:system,app:deploy} unchanged on one NVIDIA H20 (Hopper, compute capability 9.0): the same kernel sources compiled for \texttt{sm\_90}, the same inputs and the same operating points.

\paragraph{Accumulation and exactness.} Over $\HpPairsB$ billion products on the two tensor-core paths, the largest accumulation error is $\HpMaxRatio$ of the summed magnitudes, $\HpBelowOurs\times$ below our $\gamma'$. The lockstep audit compares $\HpLockTokensM$ million token--document maxima of every exact operator with the dense twin, and the tie and near-tie tests make $\HpBoundaryCompM$ million comparisons; no bit differs, and every exact tie selects the lower index.

\paragraph{Across GPUs.} On the frozen serving inputs (\HpServingSplits{} combinations, \HpServingN{} test queries), every exact operator returns the same final-score bits on the H20 as on the A100 for every test query it serves, at $B=1$, 16 and 64, and for the \HpDeployN{} refined ReFIT queries of \cref{app:deploy} the same refined queries in every batch composition. FLASH-MaxSim's TF32 path agrees across the two GPUs on \HpTfSame{} queries, and GQR's autograd loop on \HpAgSame{} of the \HpDeployN{} refined queries. Equality across GPU models is an observation on these two GPUs, not a guarantee: it requires the same compiled FP32 arithmetic.

\paragraph{Speed.} In the same fused loop on the H20, \method{} serves $\HpVsGqrBig\times$ as many queries per second as GQR's scorer at $B=64$ ($\SvOursTcBig\times$ on the A100) and $\HpVsGqrMid\times$ at $B=16$. For single requests, the single-request launch configuration (\cref{app:profile}) raises this ratio from $\HpSingleBatchedOne\times$ to $\HpSingleOne\times$ ($\SvOursOne\times$ on the A100), and all four exact implementations, the two operators in both launch configurations, return the A100's bits on all \HpSingleN{} served test queries.} \revb{These speeds are those of the base operators; the optimized operators of \cref{app:lean} serve $\LnHpVsGqrBig\times$ as many queries as GQR's scorer on the H20 at $B=64$, $\LnHpVsGqrSixteen\times$ at $B=16$ and $\LnHpVsGqrOne\times$ for single requests.}

\section{\revb{Optimized operators}}
\label{app:lean}

\revb{\paragraph{Exact dense operator ($R=2$).} The Triton filter of \cref{sec:system} keeps, per token and document segment, the $R{+}1$ largest approximate scores in registers, replacing the smallest entry when a larger score arrives, and sorts them by value, then index, at the end. A verification kernel (four warps per block, one lane group per token--document pair) merges the segments of a document, recomputes the $R$ candidates with the highest approximate scores in FP32 from the BF16 copy of the document, which converts to FP32 exactly, and accepts the FP32 winner when its value exceeds $U$, formed from the $(R{+}1)$-th approximate score as in \cref{thm:tc}; a tie across segments makes the test fail. Rejected pairs are appended to a list and rescanned in FP32; when few pairs fall back, each page scan is split across thread blocks and the per-segment maxima are merged by a 64-bit (value, index) atomic maximum, the last block recomputing the winner, so the scan spreads over the GPU rather than running on a single block. A token whose coordinates are all $\pm0$ receives $(+0,0)$ without a scan, which is the twin's result: every fused multiply--add then returns $+0$.

\paragraph{Certified operator ($r{+}1=4$).} Certify assigns four lanes to each token--document pair and stages the query rows in shared memory; the lanes compute $\hat t$ as in \cref{thm:fp32} (correctly rounded square root), evaluate the four working-set products with the FP32 routine and apply tests (a) and (b) of \cref{prop:cert} in the form of \cref{thm:fp32}, rounding every operation on the right-hand sides upward. The constants are conservative: $\tilde R\ge\lambda_hR_{d\jstar}$ and $\tilde V\ge\lambda_hV_d$ are formed in FP64 and rounded up to FP32, $\varepsilon$ is the guard of \cref{thm:fp32}, and $\hat U$ is the refresh bound $U$, which is itself formed with upward rounding. A pair that fails marks its document. Refresh runs the filter with $R=4$ on the marked documents only, for all their tokens, and stores per pair the working set, the gap $\fl_\downarrow(m-U)$, the winner's inflated radius, $\hat U$ and the index of the call whose query is the reference; each call's query is kept once, so the state is $16+4(r{+}1)$ bytes per pair plus $4h$ bytes per query token and call. Pairs rejected by the verification are rescanned in FP32 and certify nothing, so they are refreshed again at the next call. The operator returns indices, and the fused loop reads the selected vectors from the FP32 documents. Neither operator synchronizes with the host, so both are captured in the same CUDA graphs as the base ones.

\paragraph{Lockstep audit.} We ran the three optimized operators (exact dense with $R=2$, certified with $r{+}1\in\{4,8\}$) on the first eight test queries of every combination alone and on the first 16 in one batch, and compared every call with the dense twin on the same input: over \LnLockCalls{} calls and $\LnLockPairs$ million token--document maxima per operator, every value and every index was identical. The exact dense operator fell back to FP32 on a median $\LnFallbackDenseMedPct\%$ of the pairs, and the certified operators refreshed a median $\LnRefreshCertFourMed\%$ ($r{+}1=4$) and $\LnRefreshCertEightMed\%$ ($r{+}1=8$) of the documents per call. In serving (\cref{tab:serving}), all exact operators returned the same bits for every test query and batch size, and every optimized operator returned each query's bits unchanged at $B=16$ and $B=64$ (\LnInvQueries{} queries).

\paragraph{Replay of the certificates.} To separate the design choices, we replayed GQR's trajectories for the first eight test queries of every combination in float64 and tracked each certificate's state as the certified operator does, refreshing all tokens of a document when one fails. Verifying the best two tensor-core candidates instead of one lowers the share of pairs that fall back from $\LnSimFbOnePct\%$ to $\LnSimFbTwoPct\%$ (medians over combinations). With working sets of four vectors, test (a) alone refreshes a median $\LnSimRefreshRelFour\%$ of the documents per call and tests (a) or (b) $\LnSimRefreshBothFour\%$, close to the $\LnRefreshCertFourMed\%$ measured on the GPU; with nine vectors, $\LnSimRefreshRelNine\%$ and $\LnSimRefreshBothNine\%$.

\paragraph{Where certification loses.} At $B=64$, the certified operator serves $\LnCertDenseBigNomClean\times$ as many queries as the exact dense one on clean ColNomic, $\LnCertDenseBigPali\times$ on ColPali, $\LnCertDenseBigNomOff\times$ on official ColNomic and $\LnCertDenseBigCb\times$ on ColBERTv2 (geometric means). It is slower on all \LnCertLargeEtaN{} combinations with $\eta\ge10^{-3}$, where most documents are refreshed per call, and on \LnCertSlowZero{} official ColNomic combinations: there the zero tokens make it refresh $\LnZeroRefreshLo$--$\LnZeroRefreshHi\%$ of the documents per call, whereas the same queries without zero tokens, at the same operating points, refresh none and run faster with certification. On \LnCertNearTieN{} further official ColNomic combination the certified operator is within a few percent ($\LnCertNearTieBig\times$) at a larger step size, where the same clean queries refresh a similar share, so the small gap reflects the step size, not the zero tokens.

\paragraph{Working-set size and selection.} Larger working sets refresh fewer documents but evaluate more products in every call: with $r{+}1=8$, the certified operator serves $\LnCertEightOverFourBig\times$ as many queries as with $r{+}1=4$ at $B=64$ (geometric mean), and adding it to the operators the paper's rule selects from changes \method{}'s throughput only from $\LnNewVsGqrBig\times$ to $\LnNewThreeVsGqrBig\times$ that of GQR's scorer, so \method{} keeps two operators. The rule picks the certified operator for batches on \LnChoiceCert{} of \LnSplits{} combinations and the faster of the two at $B=64$ on \LnRuleRight{}; choosing in hindsight would give $\LnNewOracleBig\times$. The batch rule of \cref{app:setup} instead times one batch of 16 development queries; it picks the certified operator on \LnDevbatchChoiceCert{} and the faster one on \LnDevbatchRight{} combinations, and gives $\LnDevbatchVsGqrBig\times$ at $B=64$ and $\LnDevbatchVsGqrSixteen\times$ at $B=16$; all other numbers use the paper's rule. For single requests, the candidates also include the base exact dense operator with its single-request launch, which uses more thread blocks (\cref{app:profile}).

\revb{\paragraph{Speed against TF32.} With the paper's rule, \method{} serves $\LnNewVsGqrSixteen\times$ as many queries per second as GQR's scorer at $B=16$ and $\LnNewVsGqrBig\times$ at $B=64$, and $\LnNewOverTfSixteen\times$ and $\LnNewOverTfBig\times$ as many as FLASH-MaxSim's inexact TF32 path (\cref{tab:serving}). At $B=64$, two inexact TF32 kernels have higher throughput (geometric means): a fused TF32 maximum with tuned tiles, $\TnFusedTfFasterBig\times$ (\cref{app:setup}), and FLASH-MaxSim's TF32 path on the 100-document ColBERTv2 pools of ReFIT, $\CeTfVsOursBig\times$ (\cref{sec:ce}).}

\paragraph{Hopper.} We reran the lockstep audit and the serving runs of the optimized operators unchanged on the H20 of \cref{app:hopper}. Over $\LnHpLockPairs$ million token--document maxima per operator, every value and every index equaled the dense twin's on the H20, and both optimized operators, as well as the base exact dense operator in the single-request launch configuration of \cref{app:profile}, returned the A100's final scores for all \LnHpN{} served test queries at $B=1$, 16 and 64. The optimized filter uses the same two-term BF16 formulation as the measured one (one matrix product per term, added in FP32); we did not measure its accumulation error separately, so its exactness rests, as before, on the bound $\gamma'$ of \cref{thm:tc}, which the audits on both GPUs did not contradict. On the H20, \method{} serves $\LnHpVsGqrBig\times$ as many queries per second as GQR's scorer at $B=64$, $\LnHpVsGqrSixteen\times$ at $B=16$ and $\LnHpVsGqrOne\times$ for single requests.

\paragraph{Scope.} \Cref{fig:serving}, \cref{tab:serving}, the batched comparisons of \cref{sec:main} and the ReFIT throughput of \cref{sec:ce} use the optimized operators. The other appendix analyses (the random sample and selection rules of \cref{app:setup}, step sizes, ablations, single-request profiles and the measurements of \cref{app:hopper}) were run with the base operators; all rankings, including the ReFIT distillation gains, are unchanged because every exact operator returns the same bits. On ColBERTv2, the retriever of the ReFIT experiments, the optimized operators serve GQR's batches of 64 at $\LnNewOverOldBigCb\times$ the speed of the base ones.}

%% file: tables/ablation_table.tex
\begin{table}[h]
\centering
\caption{Kernel design ablation: speedup over FLASH-MaxSim with IEEE FP32 products for whole TTO runs ($T=25$) under CUDA graphs. Every row is exact and passed the lockstep check.}
\label{tab:ablation}
\small
\setlength{\tabcolsep}{4pt}
\begin{tabular}{lw{r}{31pt}w{r}{31pt}w{r}{31pt}w{r}{31pt}}
\toprule
 & \multicolumn{2}{c}{$B=16$, 100 docs} & \multicolumn{2}{c}{$B=1$, GQR pools} \\
\cmidrule(lr){2-3}\cmidrule(lr){4-5}
Operator, $\eta$ & $10^{-4}$ & $10^{-3}$ & $10^{-4}$ & $10^{-3}$ \\
\midrule
\emph{Dense} &  &  &  &  \\
\quad FP32 document-major & 1.30 & 1.30 & 2.12 & 2.12 \\
\quad + tensor-core filter, WMMA & 2.85 & 2.84 & 1.52 & 1.52 \\
\quad + FLASH-style Triton filter & 5.28 & 5.29 & 1.95 & 1.96 \\
\emph{Certified} &  &  &  &  \\
\quad FP32 document-major & 4.74 & 1.48 & 2.20 & 1.54 \\
\quad + BF16 storage, double-buffered FP32 refresh & 5.99 & 2.47 & 2.24 & 1.60 \\
\quad + tensor-core refresh & 6.90 & 3.30 & 2.20 & 1.60 \\
\bottomrule
\end{tabular}
\end{table}

%% file: tables/v4_table.tex
\begin{table}[h]
\centering
\caption{Refresh ablation under whole-loop CUDA graphs on the same batches (padded queries of the released pipeline; geometric means): the split refresh with 128-bit shared-memory loads used throughout the paper against a single-block refresh with scalar loads. Both are bitwise identical to each other and to the dense twin in every call (36 configurations, 10.00 million token--page calls).}
\label{tab:v4}
\small
\setlength{\tabcolsep}{3.5pt}
\begin{tabular}{@{}lrrw{r}{37.5pt}w{r}{37.5pt}w{r}{46pt}w{r}{46pt}@{}}
\toprule
 & & & \multicolumn{2}{c}{Split over single-block} & \multicolumn{2}{c}{Certified vs.\ FLASH} \\
\cmidrule(lr){4-5}\cmidrule(l){6-7}
Batches & $n$ & Refresh (\%) & Dense & Certified & Single-block & Split \\
\midrule
100-page pools & 4 & 54.0 & 1.38 & 1.25 & 1.62 & 2.02 \\
10-page pools & 4 & 47.7 & 1.34 & 1.63 & 0.87 & 1.42 \\
Table~\ref{tab:phase} batches, $\eta\le10^{-4}$ & 21 & 58.6 & 1.36 & 1.65 & 0.72 & 1.20 \\
Table~\ref{tab:phase} batches, $\eta>10^{-4}$ & 7 & 97.8 & 1.29 & 1.30 & 0.61 & 0.79 \\
\bottomrule
\end{tabular}
\end{table}

%% file: tables/phase_table.tex
\begin{table}[t]
\centering
\caption{Where the time goes, summed over 28 batches with 10-page pools from the released GQR pipeline (queries keep their padding tokens; step sizes up to $10^{-3}$; A100, milliseconds). Eager: PyTorch execution with CUDA events at phase boundaries (median of five runs per batch); forward, backward and optimizer columns include host launch gaps. Graph: the whole run (initial call and 25 steps) captured in one CUDA graph and replayed. Ratios are relative to query-only FLASH-MaxSim in the same mode.}
\label{tab:phase}
\small
\setlength{\tabcolsep}{4pt}
\begin{tabular}{@{}lrrrrrrr@{}}
\toprule
 & \multicolumn{5}{c}{Eager} & \multicolumn{2}{c}{CUDA graph} \\
\cmidrule(lr){2-6}\cmidrule(l){7-8}
Scoring operator & Fwd & Bwd & Adam & Total & Ratio & Total & Ratio \\
\midrule
GQR scorer~\citep{uzan2026gqr} & 158 & 1053 & 75 & 1317 & 1.85 & 1208 & 4.55 \\
FLASH-MaxSim~\citep{pony2026flashmaxsim} & 343 & 220 & 168 & 766 & 1.08 & 311 & 1.17 \\
FLASH-MaxSim, query-only & 340 & 167 & 167 & 711 & 1.00 & 265 & 1.00 \\
\addlinespace[3pt]
Pair-parallel dense & 482 & 61 & 117 & 702 & 0.99 & 521 & 1.97 \\
Pair-parallel certified & 321 & 117 & 150 & 636 & 0.90 & 334 & 1.26 \\
\addlinespace[3pt]
Document-major dense twin (ours) & 220 & 153 & 162 & 567 & 0.80 & 233 & 0.88 \\
Document-major certified (ours) & 238 & 157 & 155 & 602 & 0.85 & 249 & 0.94 \\
\bottomrule
\end{tabular}
\end{table}

%% file: tables/stepsize_table.tex
\begin{table}[t]
\centering
\caption{Speedup over FLASH-MaxSim with IEEE FP32 products for whole TTO runs ($T=25$) under CUDA graphs, by step size and workload (geometric means over batches or queries). The document refresh rate is that of the certified operator. $^\dagger$Not exact.}
\label{tab:stepsize}
\small
\setlength{\tabcolsep}{3pt}
\begin{tabular}{lw{r}{27pt}w{r}{27pt}w{r}{31pt}w{r}{27pt}w{r}{27pt}w{r}{27pt}w{r}{31pt}w{r}{27pt}}
\toprule
 & \multicolumn{4}{c}{$B=16$, 100-document pools} & \multicolumn{4}{c}{$B=1$, GQR pools, clean queries} \\
\cmidrule(lr){2-5}\cmidrule(lr){6-9}
$\eta$ & $10^{-5}$ & $10^{-4}$ & $5{\times}10^{-4}$ & $10^{-3}$ & $10^{-5}$ & $10^{-4}$ & $5{\times}10^{-4}$ & $10^{-3}$ \\
\midrule
Document refresh rate (\%) & 3.8 & 13.1 & 68.4 & 84.5 & 3.8 & 11.9 & 71.7 & 88.0 \\
\midrule
GQR scorer (FP32) & 0.16 & 0.16 & 0.16 & 0.16 & 2.49 & 2.49 & 2.49 & 2.49 \\
FLASH TF32$^\dagger$ & 6.01 & 6.02 & 6.02 & 6.02 & 3.16 & 3.16 & 3.16 & 3.16 \\
Dense twin (FP32) & 1.30 & 1.30 & 1.30 & 1.30 & 2.13 & 2.12 & 2.12 & 2.12 \\
Certified (FP32) & 7.75 & 4.74 & 1.87 & 1.48 & 2.98 & 2.20 & 1.72 & 1.54 \\
Exact dense (tensor cores) & 5.30 & 5.28 & 5.28 & 5.29 & 1.99 & 1.95 & 1.96 & 1.96 \\
Certified (tensor cores) & 9.19 & 6.90 & 3.99 & 3.30 & 2.83 & 2.20 & 1.78 & 1.60 \\
\bottomrule
\end{tabular}
\end{table}

%% file: tables/stepsize_all_table.tex
\begin{table}[h]
\centering
\caption{As \cref{tab:stepsize}, for 10-document pools ($B=16$) and GQR pools with the official, zero-padded ColNomic queries ($B=1$).}
\label{tab:stepsize-all}
\small
\setlength{\tabcolsep}{3pt}
\begin{tabular}{lw{r}{27pt}w{r}{27pt}w{r}{31pt}w{r}{27pt}w{r}{27pt}w{r}{27pt}w{r}{31pt}w{r}{27pt}}
\toprule
 & \multicolumn{4}{c}{$B=16$, 10-document pools} & \multicolumn{4}{c}{$B=1$, GQR pools, official queries} \\
\cmidrule(lr){2-5}\cmidrule(lr){6-9}
$\eta$ & $10^{-5}$ & $10^{-4}$ & $5{\times}10^{-4}$ & $10^{-3}$ & $10^{-5}$ & $10^{-4}$ & $5{\times}10^{-4}$ & $10^{-3}$ \\
\midrule
Document refresh rate (\%) & 3.8 & 12.1 & 61.7 & 77.4 & 80.4 & 80.6 & 97.6 & 99.6 \\
\midrule
GQR scorer (FP32) & 0.24 & 0.24 & 0.24 & 0.24 & 2.70 & 2.71 & 2.71 & 2.71 \\
FLASH TF32$^\dagger$ & 4.00 & 4.01 & 4.01 & 4.01 & 3.69 & 3.69 & 3.69 & 3.69 \\
Dense twin (FP32) & 1.21 & 1.21 & 1.21 & 1.21 & 1.97 & 1.97 & 1.96 & 1.96 \\
Certified (FP32) & 3.97 & 2.35 & 1.39 & 1.19 & 1.28 & 1.28 & 1.20 & 1.12 \\
Exact dense (tensor cores) & 2.52 & 2.51 & 2.52 & 2.51 & 2.40 & 2.37 & 2.36 & 2.36 \\
Certified (tensor cores) & 4.14 & 2.77 & 1.96 & 1.67 & 1.36 & 1.36 & 1.26 & 1.18 \\
\bottomrule
\end{tabular}
\end{table}

%% file: tables/splits_table.tex
\begin{table}[h]
\centering
\caption{ViDoRe splits. Vectors: patch vectors per page (padded); padding: share of ColNomic query tokens that are zero vectors from batch padding (\cref{app:padding}); batches: number of batches of 16 queries with equal token count, for ColNomic queries without and with padding tokens (in parentheses: the largest batch used where there is none of 16).}
\label{tab:splits}
\small
\setlength{\tabcolsep}{4pt}
\begin{tabular}{@{}lrrrrr@{\hspace{2pt}}lrrr@{}}
\toprule
 & & & \multicolumn{5}{c}{ColNomic-7B} & \multicolumn{2}{c}{ColPali-v1.3} \\
\cmidrule(lr){4-8}\cmidrule(l){9-10}
 & & & & Padding & \multicolumn{3}{c}{Batches} & & \\
\cmidrule(lr){6-8}
Split & Queries & Pages & Vectors & (\%) & \multicolumn{2}{c}{clean} & padded & Vectors & Batches \\
\midrule
ArxivQA & 500 & 500 & 779 & 29.0 & 17 &  & 22 & 1030 & 18 \\
DocVQA & 451 & 500 & 779 & 24.4 & 21 &  & 22 & 1030 & 22 \\
InfoVQA & 494 & 500 & 779 & 28.3 & 20 &  & 23 & 1030 & 21 \\
TabFQuAD & 280 & 70 & 771 & 22.8 & 5 &  & 10 & 1030 & 3 \\
TAT-DQA & 1646 & 277 & 755 & 24.0 & 85 &  & 95 & -- & -- \\
ShiftProject & 100 & 1000 & 747 & 21.4 & 0 & (11) & 2 & 1030 & 0 \\
AI & 100 & 968 & 779 & 18.9 & 0 & (11) & 4 & 1030 & 0 \\
Energy & 100 & 977 & 770 & 28.3 & 0 & (12) & 2 & 1030 & 0 \\
Government & 100 & 972 & 770 & 20.7 & 1 &  & 3 & 1030 & 2 \\
Healthcare & 100 & 965 & 779 & 22.0 & 0 & (10) & 4 & 1030 & 0 \\
Biomedical (v2) & 640 & 1016 & 779 & 17.6 & 25 &  & 30 & 1030 & 26 \\
Economics (v2) & 232 & 452 & 770 & 19.4 & 2 &  & 10 & 1030 & 4 \\
ESG (v2) & 228 & 1538 & 767 & 19.4 & 0 & (13) & 10 & 1030 & 2 \\
ESG-human (v2) & 52 & 1538 & 767 & 26.3 & 0 & (8) & 1 & -- & -- \\
\bottomrule
\end{tabular}
\end{table}

%% file: tables/docling_table.tex
\begin{table}[h]
\centering
\caption{Page text of the complementary retriever: ColNomic-7B with Linq, nDCG@5 on the test queries, and GQR's gain in points with clean and official ColNomic queries. OCR is the RapidOCR text of \cref{tab:quality-full}; Docling is Docling 2.94.0 run with GQR's conversion code. ColNomic embeddings and the selection rule are unchanged; each union pool is rebuilt from the guide's own top-10, as in GQR's protocol. GQR reports 55.3 for Linq alone and a gain of $+$2.5 on ViDoRe v2; with Docling text our gain is $+$3.2 (95\% CI [$+$2.1, $+$4.3]).}
\label{tab:docling}
\small
\setlength{\tabcolsep}{4pt}
\begin{tabular}{lrrrrrr}
\toprule
 & \multicolumn{2}{c}{Linq alone} & \multicolumn{2}{c}{Gain, clean} & \multicolumn{2}{c}{Gain, official} \\
\cmidrule(lr){2-3}\cmidrule(lr){4-5}\cmidrule(lr){6-7}
Split & OCR & Docling & OCR & Docling & OCR & Docling \\
\midrule
Biomedical (v2) & 61.7 & 56.8 & $+$2.8 & $+$2.2 & $+$2.9 & $+$2.1 \\
Economics (v2) & 48.1 & 50.7 & $+$3.0 & $+$3.0 & $+$2.9 & $+$2.8 \\
ESG (v2) & 58.8 & 46.6 & $+$8.2 & $+$6.8 & $+$9.3 & $+$8.0 \\
ESG-human (v2) & 66.4 & 56.4 & $+$5.6 & $+$0.9 & $+$6.4 & $+$0.6 \\
\midrule
ViDoRe v2 mean & 58.8 & 52.6 & $+$4.9 & $+$3.2 & $+$5.4 & $+$3.4 \\
\bottomrule
\end{tabular}
\end{table}

%% file: tables/quality_full_table.tex
\begin{table}[h]
\centering
\caption{GQR under its official protocol: test nDCG@5 (\%), macro-averaged over datasets (number in parentheses). ColNomic$^\ast$ uses the official, zero-padded queries; Guide is the complementary retriever. Primary and Guide score the whole corpus alone, Fusion ranks the pool by the target of \cref{eq:target}, and GQR runs at the operating point selected on the development split. $\Delta$: GQR minus Primary with a 95\% stratified bootstrap interval, bold and colored when it excludes zero; $\uparrow$/$\downarrow$: datasets with a significant paired change ($p<0.05$, randomization test). GQR's reported numbers use Docling text~\citep{uzan2026gqr}.}
\label{tab:quality-full}
\small
\setlength{\tabcolsep}{4pt}
\begin{tabular}{lllrrrrr@{\hspace{3pt}}r@{\hspace{2.5pt}}lc}
\toprule
 & \multicolumn{2}{c}{Retrievers} & \multicolumn{3}{c}{Without TTO} & & & & & \\
\cmidrule(lr){2-3}\cmidrule(lr){4-6}
Benchmark & Primary & Guide & Primary & Guide & Fusion & GQR & $\Delta$ & \multicolumn{2}{c}{95\% CI} & $\uparrow$/$\downarrow$ \\
\midrule
ViDoRe v1 (10) & ColNomic & Qwen3 & 89.4 & 74.1 & 84.9 & 89.3 & 0.0 & [$-$0.2, & $+$0.1] & 1/0 \\
 & ColNomic & Linq & 89.4 & 71.5 & 86.8 & 89.3 & $-$0.1 & [$-$0.2, & \phantom{+}0.0] & 0/2 \\
 & ColNomic$^\ast$ & Qwen3 & 89.4 & 74.1 & 81.0 & 89.3 & $-$0.1 & [$-$0.2, & \phantom{+}0.0] & 0/0 \\
 & ColNomic$^\ast$ & Linq & 89.4 & 71.5 & 83.5 & 89.3 & $-$0.1 & [$-$0.1, & \phantom{+}0.0] & 0/0 \\
 & ColPali (9) & Qwen3 & 86.4 & 77.7 & 85.6 & 87.8 & \textcolor{cgOkText}{{\bfseries\boldmath $+$1.4}} & \textcolor{cgOkText}{{\bfseries\boldmath [$+$0.8,}} & \textcolor{cgOkText}{{\bfseries\boldmath $+$1.9]}} & 3/0 \\
 & ColPali (9) & Linq & 86.4 & 75.3 & 86.0 & 87.3 & \textcolor{cgOkText}{{\bfseries\boldmath $+$0.9}} & \textcolor{cgOkText}{{\bfseries\boldmath [$+$0.2,}} & \textcolor{cgOkText}{{\bfseries\boldmath $+$1.6]}} & 0/0 \\
\midrule
ViDoRe v2 (4) & ColNomic & Qwen3 & 60.4 & 50.3 & 58.4 & 61.4 & $+$1.0 & [$-$0.5, & $+$2.6] & 0/0 \\
 & ColNomic & Linq & 60.4 & 58.8 & 65.1 & 65.3 & \textcolor{cgOkText}{{\bfseries\boldmath $+$4.9}} & \textcolor{cgOkText}{{\bfseries\boldmath [$+$2.7,}} & \textcolor{cgOkText}{{\bfseries\boldmath $+$7.0]}} & 3/0 \\
 & ColNomic$^\ast$ & Qwen3 & 60.4 & 50.3 & 57.2 & 61.4 & $+$0.9 & [$-$0.1, & $+$2.1] & 1/0 \\
 & ColNomic$^\ast$ & Linq & 60.4 & 58.8 & 64.6 & 65.8 & \textcolor{cgOkText}{{\bfseries\boldmath $+$5.4}} & \textcolor{cgOkText}{{\bfseries\boldmath [$+$3.2,}} & \textcolor{cgOkText}{{\bfseries\boldmath $+$7.6]}} & 3/0 \\
 & ColPali (3) & Qwen3 & 54.4 & 48.6 & 55.1 & 55.2 & $+$0.8 & [$-$0.6, & $+$2.1] & 1/0 \\
 & ColPali (3) & Linq & 54.4 & 56.2 & 60.0 & 59.9 & \textcolor{cgOkText}{{\bfseries\boldmath $+$5.5}} & \textcolor{cgOkText}{{\bfseries\boldmath [$+$3.9,}} & \textcolor{cgOkText}{{\bfseries\boldmath $+$7.1]}} & 3/0 \\
\emph{GQR paper} & ColNomic & Qwen3 & 60.3 & & & 61.0 & $+$0.7 & & & \\
 & ColNomic & Linq & 60.3 & & & 62.8 & $+$2.5 & & & \\
\midrule
BEIR (4) & ColBERTv2 & Qwen3 & 36.2 & 49.2 & 45.5 & 46.4 & \textcolor{cgOkText}{{\bfseries\boldmath $+$10.2}} & \textcolor{cgOkText}{{\bfseries\boldmath [$+$9.2,}} & \textcolor{cgOkText}{{\bfseries\boldmath $+$11.2]}} & 4/0 \\
\bottomrule
\end{tabular}
\end{table}

%% file: tables/ops_table.tex
\begin{table}[h]
\centering
\caption{Operating points $\eta^\star/T^\star$ selected on the development split for every primary retriever (top row), complementary retriever and dataset (ViDoRe v1, ViDoRe v2 and BEIR, separated by rules); ColNomic$^\ast$ uses the official, zero-padded queries.}
\label{tab:ops}
\footnotesize
\setlength{\tabcolsep}{3pt}
\begin{tabular}{lccccccc}
\toprule
 & \multicolumn{2}{c}{ColNomic} & \multicolumn{2}{c}{ColNomic$^\ast$} & \multicolumn{2}{c}{ColPali} & \multicolumn{1}{c}{ColBERTv2} \\
\cmidrule(lr){2-3}\cmidrule(lr){4-5}\cmidrule(lr){6-7}\cmidrule(lr){8-8}
Dataset & Qwen3 & Linq & Qwen3 & Linq & Qwen3 & Linq & Qwen3 \\
\midrule
ArxivQA & $5{\times}10^{-5}$/65 & $5{\times}10^{-5}$/25 & $10^{-5}$/70 & $10^{-5}$/65 & $5{\times}10^{-3}$/5 & $5{\times}10^{-4}$/70 & -- \\
DocVQA & $5{\times}10^{-5}$/45 & $5{\times}10^{-5}$/30 & $5{\times}10^{-5}$/25 & $10^{-5}$/75 & $5{\times}10^{-5}$/70 & $5{\times}10^{-5}$/30 & -- \\
InfoVQA & $5{\times}10^{-5}$/90 & $10^{-5}$/5 & $5{\times}10^{-5}$/75 & $10^{-5}$/5 & $5{\times}10^{-4}$/60 & $5{\times}10^{-4}$/75 & -- \\
TabFQuAD & $5{\times}10^{-4}$/30 & $10^{-5}$/5 & $10^{-4}$/60 & $10^{-5}$/5 & $5{\times}10^{-3}$/10 & $10^{-5}$/75 & -- \\
TAT-DQA & $10^{-4}$/60 & $5{\times}10^{-4}$/15 & $5{\times}10^{-5}$/100 & $5{\times}10^{-5}$/75 & -- & -- & -- \\
ShiftProject & $10^{-5}$/5 & $10^{-5}$/5 & $10^{-5}$/5 & $10^{-5}$/5 & $10^{-4}$/100 & $5{\times}10^{-3}$/10 & -- \\
AI & $10^{-5}$/5 & $10^{-5}$/5 & $10^{-5}$/5 & $10^{-5}$/5 & $5{\times}10^{-4}$/25 & $5{\times}10^{-4}$/25 & -- \\
Energy & $10^{-5}$/5 & $10^{-5}$/5 & $10^{-5}$/5 & $10^{-5}$/5 & $10^{-5}$/5 & $10^{-5}$/5 & -- \\
Government & $10^{-5}$/5 & $10^{-5}$/5 & $10^{-5}$/5 & $10^{-5}$/5 & $10^{-5}$/5 & $10^{-5}$/5 & -- \\
Healthcare & $10^{-5}$/5 & $10^{-5}$/5 & $10^{-5}$/5 & $10^{-5}$/5 & $10^{-5}$/5 & $5{\times}10^{-4}$/30 & -- \\
\midrule
Biomedical & $5{\times}10^{-4}$/45 & $10^{-3}$/40 & $5{\times}10^{-4}$/40 & $5{\times}10^{-4}$/25 & $10^{-3}$/10 & $10^{-3}$/40 & -- \\
Economics & $10^{-5}$/55 & $5{\times}10^{-4}$/30 & $10^{-5}$/45 & $5{\times}10^{-4}$/30 & $5{\times}10^{-4}$/30 & $5{\times}10^{-3}$/5 & -- \\
ESG & $5{\times}10^{-4}$/35 & $5{\times}10^{-3}$/5 & $5{\times}10^{-4}$/35 & $5{\times}10^{-3}$/5 & $5{\times}10^{-4}$/60 & $10^{-3}$/35 & -- \\
ESG-human & $5{\times}10^{-4}$/40 & $5{\times}10^{-3}$/40 & $10^{-4}$/55 & $5{\times}10^{-4}$/50 & -- & -- & -- \\
\midrule
SciFact & -- & -- & -- & -- & -- & -- & $5{\times}10^{-3}$/10 \\
NFCorpus & -- & -- & -- & -- & -- & -- & $5{\times}10^{-3}$/15 \\
FiQA & -- & -- & -- & -- & -- & -- & $5{\times}10^{-3}$/15 \\
SciDocs & -- & -- & -- & -- & -- & -- & $5{\times}10^{-3}$/10 \\
\bottomrule
\end{tabular}
\end{table}

%% file: tables/pool_table.tex
\begin{table}[h]
\centering
\caption{Larger union pools. GQR's pool is the union of the two retrievers' top-$K$ over the whole corpus; the official protocol uses $K=10$. For $K=50$ we select $(\eta,T)$ again on the same development split. Pool size is the mean number of documents, pool recall the share of relevant documents in the pool (\%), GQR the test nDCG@5 (\%), macro-averaged over datasets, and $\Delta$ the paired difference of test nDCG@5 ($K=50$ minus $K=10$) with a 95\% stratified bootstrap interval, colored when it excludes zero.}
\label{tab:pool}
\footnotesize
\setlength{\tabcolsep}{3pt}
\begin{tabular}{lllrrrrrrr@{\hspace{3pt}}r@{\hspace{2.5pt}}l}
\toprule
 & & & \multicolumn{2}{c}{Pool size} & \multicolumn{2}{c}{Pool recall} & \multicolumn{2}{c}{GQR} & & & \\
\cmidrule(lr){4-5}\cmidrule(lr){6-7}\cmidrule(lr){8-9}
Benchmark & Primary & Guide & $K{=}10$ & $K{=}50$ & $K{=}10$ & $K{=}50$ & $K{=}10$ & $K{=}50$ & $\Delta$ & \multicolumn{2}{c}{95\% CI} \\
\midrule
ViDoRe v1 & ColNomic & Qwen3 & 15.5 & 75.8 & 96.0 & 98.1 & 89.3 & 89.3 & 0.0 & [$-$0.2, & $+$0.1] \\
ViDoRe v2 & ColNomic & Qwen3 & 14.8 & 71.1 & 74.7 & 91.9 & 61.4 & 61.0 & $-$0.4 & [$-$1.6, & $+$0.7] \\
ViDoRe v1 & ColNomic & Linq & 15.7 & 75.9 & 95.7 & 98.1 & 89.3 & 89.3 & $+$0.1 & [\phantom{+}0.0, & $+$0.1] \\
ViDoRe v2 & ColNomic & Linq & 14.9 & 70.5 & 77.9 & 93.4 & 65.3 & 65.1 & $-$0.2 & [$-$1.5, & $+$1.1] \\
BEIR & ColBERTv2 & Qwen3 & 16.2 & 82.1 & 53.0 & 66.4 & 46.4 & 44.7 & \textcolor{cgFailText}{$-$1.7} & \textcolor{cgFailText}{[$-$2.2,} & \textcolor{cgFailText}{$-$1.3]} \\
\bottomrule
\end{tabular}
\end{table}

%% file: tables/latency_table.tex
\begin{table}[t]
\centering
\caption{Median latency (ms) of one request ($B=1$) at each dataset's selected operating point (guide: Qwen3; ColBERTv2 on BEIR, the others on ViDoRe) and speedups of \method{} (geometric means over test queries). GQR scorer: the released loop run eagerly, and its scorer in our whole-loop CUDA graph; FLASH-MaxSim: IEEE FP32 products or its tensor-core path ($^\dagger$TF32, not exact); \method: the exact operator selected on development queries. Last column: timed queries (\%) whose final top-5 under TF32 differs from the exact one.}
\label{tab:latency}
\small
\setlength{\tabcolsep}{3pt}
\begin{tabular}{lrrw{r}{28.5pt}w{r}{28.5pt}>{\columncolor{cgAccent!8}}rw{r}{26pt}w{r}{26pt}w{r}{26pt}r}
\toprule
 & \multicolumn{2}{c}{GQR scorer} & \multicolumn{2}{c}{FLASH-MaxSim} & \multicolumn{1}{c}{} & \multicolumn{3}{c}{\method: speedup over} & TF32 \\
\cmidrule(lr){2-3}\cmidrule(lr){4-5}\cmidrule(lr){7-9}
Primary & eager & graph & FP32 & TF32$^\dagger$ & \method & eager & graph & FP32 & top-5 $\neq$ \\
\midrule
ColNomic & 50.2 & 3.70 & 8.37 & 2.80 & 4.04 & 13 & 0.90 & 2.27 & 0.6 \\
ColNomic$^\ast$ & 51.1 & 4.06 & 9.53 & 2.97 & 4.71 & 11 & 0.82 & 2.04 & 1.8 \\
ColPali & 24.7 & 1.81 & 5.55 & 1.49 & 2.25 & 12 & 0.85 & 2.54 & 0.7 \\
ColBERTv2 & 19.2 & 1.00 & 1.28 & 0.75 & 1.15 & 16 & 0.88 & 1.12 & 0.0 \\
\bottomrule
\end{tabular}
\end{table}

%% file: tables/latency_k50_table.tex
\begin{table}[h]
\centering
\caption{As \cref{tab:latency}, with union pools of the two retrievers' top-50 (\cref{tab:pool}), operating points re-selected on the development split and six test queries per dataset.}
\label{tab:latency-k50}
\small
\setlength{\tabcolsep}{3pt}
\begin{tabular}{lrrw{r}{28.5pt}w{r}{28.5pt}>{\columncolor{cgAccent!8}}rw{r}{26pt}w{r}{26pt}w{r}{26pt}r}
\toprule
 & \multicolumn{2}{c}{GQR scorer} & \multicolumn{2}{c}{FLASH-MaxSim} & \multicolumn{1}{c}{} & \multicolumn{3}{c}{\method: speedup over} & TF32 \\
\cmidrule(lr){2-3}\cmidrule(lr){4-5}\cmidrule(lr){7-9}
Primary & eager & graph & FP32 & TF32$^\dagger$ & \method & eager & graph & FP32 & top-5 $\neq$ \\
\midrule
ColNomic & 128.4 & 7.32 & 10.4\phantom{0} & 3.49 & 6.04 & 24 & 1.22 & 1.85 & 0.0 \\
ColBERTv2 & 89.0 & 2.45 & 2.61 & 1.61 & 3.01 & 30 & 0.85 & 0.88 & 0.0 \\
\bottomrule
\end{tabular}
\end{table}

%% file: tables/serving_lean_table.tex
\begin{table}[t]
\centering
\caption{\revb{Serving TTO requests in batches at the selected operating points (\LnSplits{} dataset--retriever combinations, up to 64 test queries each, queries bucketed by length; all rows timed in the same process). Throughput relative to GQR's FP32 scorer in the same fused loop and batch size (geometric means over combinations). The selected rows choose, on two development queries per dataset, among the tensor-core operators for $B\ge16$ and among all exact operators for $B=1$, where the single-request launch configuration of the base dense operator is fastest (\cref{app:profile}). The base rows use the earlier dense and certified kernels, with their single-request launch at $B=1$. Right: test queries (\%) whose final scores in a batch of 64 have the same bits as when served alone. $^\dagger$Not exact.}}
\label{tab:serving}
\small
\setlength{\tabcolsep}{4pt}
\begin{tabular}{lw{r}{30pt}w{r}{30pt}w{r}{30pt}r}
\toprule
 & \multicolumn{3}{c}{Throughput over GQR scorer} & $B=64$ vs.\ alone \\
\cmidrule(lr){2-4}\cmidrule(lr){5-5}
Scorer in the fused loop & $B=1$ & $B=16$ & $B=64$ & same bits (\%) \\
\midrule
GQR scorer (FP32) & 1.00 & 1.00 & 1.00 & 80.4 \\
FLASH-MaxSim FP32 & 0.17 & 0.81 & 0.77 & 100.0 \\
FLASH-MaxSim TF32$^\dagger$ & 0.93 & 4.22 & 4.60 & 100.0 \\
\rowcolor{cgAccent!8}\method: exact dense ($R=2$) & 0.96 & 3.97 & 4.99 & 100.0 \\
\rowcolor{cgAccent!8}\method: certified ($r{+}1=4$) & 0.81 & 4.35 & 6.53 & 100.0 \\
\rowcolor{cgAccent!8}\method: selected on dev & 1.04 & 4.53 & 5.93 & \multicolumn{1}{c}{as selected} \\
\midrule
base: exact dense ($R=1$) & 1.03 & 2.21 & 2.68 & 100.0 \\
base: certified ($r{+}1=9$) & 0.50 & 1.76 & 2.39 & 100.0 \\
base: selected on dev & 1.03 & 2.52 & 3.05 & \multicolumn{1}{c}{as selected} \\
\bottomrule
\end{tabular}
\end{table}

%% file: tables/serving_groups_table.tex
\begin{table}[h]
\centering
\caption{Serving at $B=64$ by primary retriever and pool size ($K$: top-$K$ of each retriever in the union). GQR's scorer in the fused loop: queries per second (geometric mean over datasets) and test queries whose final scores have the same bits as when served alone; FLASH-MaxSim and \method: throughput relative to GQR's scorer (selected: the tensor-core exact operator chosen on development queries). $^\dagger$Not exact.}
\label{tab:serving-groups}
\small
\setlength{\tabcolsep}{4pt}
\begin{tabular}{lrrrrrr>{\columncolor{cgAccent!8}}r>{\columncolor{cgAccent!8}}r>{\columncolor{cgAccent!8}}r}
\toprule
 & & & \multicolumn{2}{c}{GQR's scorer} & \multicolumn{2}{c}{FLASH-MaxSim} & \multicolumn{3}{c}{\method} \\
\cmidrule(lr){4-5}\cmidrule(lr){6-7}\cmidrule(lr){8-10}
Primary & $K$ & Datasets & q/s & same bits (\%) & FP32 & TF32$^\dagger$ & dense & certified & selected \\
\midrule
ColNomic & 10 & 14 & 1345 & 67.3 & 0.77 & 4.73 & 3.05 & 3.81 & 3.88 \\
ColNomic$^\ast$ & 10 & 14 & 1274 & 100.0 & 0.76 & 4.61 & 2.18 & 1.55 & 2.18 \\
ColPali & 10 & 12 & 1198 & 99.6 & 0.73 & 4.75 & 2.85 & 3.20 & 3.46 \\
ColBERTv2 & 10 & 4 & 8514 & 0.0 & 0.98 & 3.66 & 2.87 & 0.87 & 2.87 \\
\midrule
ColNomic & 50 & 14 & 262 & 99.1 & 0.83 & 4.96 & 3.60 & 4.39 & 4.84 \\
ColBERTv2 & 50 & 4 & 978 & 100.0 & 0.94 & 3.79 & 3.12 & 1.08 & 3.12 \\
\bottomrule
\end{tabular}
\end{table}

%% file: tables/padding_table.tex
\begin{table}[h]
\centering
\caption{Padding tokens and token amplification (float64 replay, protocol of \cref{tab:hierarchy}). Padded: the released pipeline's queries; failure rates of the gap--radius certificate on padding and on real tokens, the page refresh rate, the rate a page would be refreshed if only real tokens counted, and the oracle's rate. Clean: the same queries without padding tokens, re-optimized.}
\label{tab:padding}
\small
\setlength{\tabcolsep}{3.5pt}
\begin{tabular}{@{}lrrrrrrr@{}}
\toprule
 & \multicolumn{5}{c}{Padded queries (\%)} & \multicolumn{2}{c}{Clean queries (\%)} \\
\cmidrule(lr){2-6}\cmidrule(l){7-8}
$\eta$ & Pad fail & Real fail & Refresh & Real-only & Oracle & Refresh & Oracle \\
\midrule
$10^{-5}$ & 77.1 & 3.8 & 77.6 & 3.9 & 15.1 & 3.9 & 3.8 \\
$10^{-4}$ & 77.0 & 4.3 & 80.8 & 13.9 & 15.0 & 13.9 & 3.8 \\
$5{\times}10^{-4}$ & 76.1 & 10.5 & 95.6 & 72.9 & 15.3 & 72.4 & 4.1 \\
$10^{-3}$ & 73.4 & 16.0 & 97.2 & 86.0 & 16.4 & 85.3 & 5.2 \\
\bottomrule
\end{tabular}
\end{table}

%% file: tables/hierarchy_asis_table.tex
\begin{table}[h]
\centering
\caption{Certificate hierarchy for the queries of the released GQR pipeline, which keep their padding tokens (same protocol and queries as \cref{tab:hierarchy}; reuse and page refresh rate in \%).}
\label{tab:hierarchy-asis}
\small
\setlength{\tabcolsep}{3.5pt}
\begin{tabular}{@{}lrrrrrrrr@{}}
\toprule
 & \multicolumn{2}{c}{$\eta=10^{-5}$} & \multicolumn{2}{c}{$10^{-4}$} & \multicolumn{2}{c}{$5{\times}10^{-4}$} & \multicolumn{2}{c}{$10^{-3}$} \\
\cmidrule(lr){2-3}\cmidrule(lr){4-5}\cmidrule(lr){6-7}\cmidrule(l){8-9}
Certificate & Reuse & Refresh & Reuse & Refresh & Reuse & Refresh & Reuse & Refresh \\
\midrule
Winner only & 72.5 & 95.3 & 59.4 & 99.4 & 37.8 & 99.5 & 29.4 & 99.5 \\
Gap--radius (ours) & 77.0 & 77.6 & 76.7 & 80.8 & 72.0 & 95.6 & 68.4 & 97.2 \\
Optimal ball (\cref{prop:ball}) & 78.5 & 71.8 & 78.5 & 72.5 & 76.1 & 90.1 & 73.9 & 94.0 \\
Best anchor in working set & 78.6 & 71.5 & 78.6 & 72.0 & 76.4 & 89.5 & 74.3 & 93.7 \\
Clustered directions ($32$) & 79.9 & 66.5 & 79.9 & 67.1 & 77.7 & 85.6 & 75.9 & 91.4 \\
Low-rank directions ($16$) & 78.9 & 70.5 & 78.9 & 70.9 & 76.3 & 89.6 & 74.0 & 94.2 \\
\addlinespace[3pt]
Oracle & 93.3 & 15.1 & 93.3 & 15.0 & 93.2 & 15.3 & 93.3 & 16.4 \\
\bottomrule
\end{tabular}
\end{table}

%% file: tables/hierarchy_table.tex
\begin{table}[t]
\centering
\caption{How static is TTO? Float64 replay of exact GQR trajectories (32 random queries per split on TAT-DQA, Biomedical-v2 and Energy, top-10 pools, 25 Adam steps). For each certificate: certified token--page interactions (reuse, \%) and page refresh rate (refresh, \%), averaged over the three splits. All certificates are exact and each keeps its own references along the same trajectory; the oracle knows the true maximizer. Queries are used without padding tokens; the last two rows replay the same queries with the padding tokens of the released pipeline (\cref{tab:hierarchy-asis}).}
\label{tab:hierarchy}
\small
\setlength{\tabcolsep}{3.5pt}
\begin{tabular}{@{}lrrrrrrrr@{}}
\toprule
 & \multicolumn{2}{c}{$\eta=10^{-5}$} & \multicolumn{2}{c}{$10^{-4}$} & \multicolumn{2}{c}{$5{\times}10^{-4}$} & \multicolumn{2}{c}{$10^{-3}$} \\
\cmidrule(lr){2-3}\cmidrule(lr){4-5}\cmidrule(lr){6-7}\cmidrule(l){8-9}
Certificate & Reuse & Refresh & Reuse & Refresh & Reuse & Refresh & Reuse & Refresh \\
\midrule
Winner only & 93.3 & 56.7 & 76.5 & 94.3 & 49.0 & 96.1 & 38.4 & 96.1 \\
Gap--radius (ours) & 96.2 & 3.9 & 95.7 & 13.9 & 89.6 & 72.4 & 84.5 & 85.3 \\
Optimal ball (\cref{prop:ball}) & 96.2 & 3.8 & 96.1 & 5.6 & 92.9 & 55.3 & 89.5 & 74.6 \\
Best anchor in working set & 96.2 & 3.8 & 96.1 & 5.2 & 93.1 & 53.5 & 89.8 & 73.6 \\
Clustered directions ($32$) & 96.2 & 3.8 & 96.1 & 5.5 & 93.1 & 52.1 & 89.9 & 72.0 \\
Low-rank directions ($16$) & 96.2 & 3.8 & 96.1 & 5.3 & 92.7 & 56.5 & 89.1 & 75.8 \\
\addlinespace[3pt]
Oracle & 96.2 & 3.8 & 96.2 & 3.8 & 96.1 & 4.1 & 96.1 & 5.2 \\
\midrule
Gap--radius (ours), padded queries & 77.0 & 77.6 & 76.7 & 80.8 & 72.0 & 95.6 & 68.4 & 97.2 \\
Oracle, padded queries & 93.3 & 15.1 & 93.3 & 15.0 & 93.2 & 15.3 & 93.3 & 16.4 \\
\bottomrule
\end{tabular}
\end{table}

%% file: tables/hierarchy_by_dataset.tex
\begin{table}[h]
\centering
\caption{Certificate hierarchy per split at $\eta=5{\times}10^{-4}$ (queries without padding tokens; float64 replay; reuse and page refresh rate in \%).}
\label{tab:hierarchy-ds}
\small
\setlength{\tabcolsep}{3.5pt}
\begin{tabular}{@{}lrrrrrr@{}}
\toprule
 & \multicolumn{2}{c}{TAT-DQA} & \multicolumn{2}{c}{Biomedical-v2} & \multicolumn{2}{c}{Energy} \\
\cmidrule(lr){2-3}\cmidrule(lr){4-5}\cmidrule(lr){6-7}
Certificate & Reuse & Refresh & Reuse & Refresh & Reuse & Refresh \\
\midrule
Winner only & 53.1 & 96.1 & 42.2 & 96.2 & 51.8 & 96.1 \\
Gap--radius (ours) & 91.1 & 65.5 & 87.6 & 82.4 & 90.3 & 69.1 \\
Optimal ball (\cref{prop:ball}) & 93.4 & 48.2 & 92.4 & 64.3 & 92.8 & 53.4 \\
Best anchor in working set & 93.5 & 46.8 & 92.7 & 61.7 & 93.0 & 51.9 \\
Clustered directions ($32$) & 93.8 & 43.4 & 92.1 & 65.7 & 93.4 & 47.2 \\
Low-rank directions ($16$) & 93.0 & 52.1 & 92.3 & 63.5 & 92.7 & 54.0 \\
\addlinespace[3pt]
Oracle & 96.2 & 3.9 & 96.1 & 4.3 & 96.1 & 4.1 \\
\bottomrule
\end{tabular}
\end{table}

%% file: tables/inexact_table.tex
\begin{table}[h]
\centering
\caption{Non-exact working-set reuse: the certified kernel with the certificate disabled, so that after the first full scan no pair is ever refreshed (ColNomic queries without padding tokens, one batch per split, whole-loop CUDA graphs). Time ratios of the exact certified kernel and of the dense twin to this non-exact variant (geometric means over splits); splits whose final queries are bitwise identical to the exact run; queries whose top-5 ranking differs from the exact run; nDCG@5 after exact and non-exact TTO.}
\label{tab:inexact}
\small
\setlength{\tabcolsep}{3.5pt}
\begin{tabular}{@{}rlrrrrrr@{}}
\toprule
 & & \multicolumn{2}{c}{Time over non-exact} & & & \multicolumn{2}{c}{nDCG@5} \\
\cmidrule(lr){3-4}\cmidrule(l){7-8}
$k$ & $\eta$ & Certified & Dense & Identical & Top-5 changed (\%) & Exact & Non-exact \\
\midrule
100 & $10^{-5}$ & 1.00 & 5.51 & 13/13 & 0.0 & 71.3 & 71.3 \\
100 & $10^{-4}$ & 1.59 & 5.51 & 13/13 & 0.0 & 71.1 & 71.1 \\
100 & $5{\times}10^{-4}$ & 3.90 & 5.51 & 0/13 & 0.6 & 70.4 & 70.4 \\
100 & $10^{-3}$ & 4.91 & 5.51 & 0/13 & 2.3 & 69.4 & 69.4 \\
\addlinespace[3pt]
10 & $10^{-5}$ & 1.00 & 3.05 & 14/14 & 0.0 & 74.0 & 74.0 \\
10 & $10^{-4}$ & 1.60 & 3.05 & 14/14 & 0.0 & 73.8 & 73.8 \\
10 & $5{\times}10^{-4}$ & 2.64 & 3.05 & 0/14 & 0.0 & 71.3 & 71.3 \\
10 & $10^{-3}$ & 3.11 & 3.05 & 0/14 & 0.0 & 69.3 & 69.3 \\
\bottomrule
\end{tabular}
\end{table}

%% file: tables/rsweep_table.tex
\begin{table}[h]
\centering
\caption{Working-set size: the exact certified kernel with $r{+}1$ patches per working set (ColNomic queries without padding tokens, 100-page pools, one batch per split); reuse and page refresh rate in \%, time relative to the dense twin under whole-loop CUDA graphs (geometric mean over splits). Every configuration passed the lockstep check.}
\label{tab:rsweep}
\small
\setlength{\tabcolsep}{3.5pt}
\begin{tabular}{@{}rrrrrrr@{}}
\toprule
 & \multicolumn{3}{c}{$\eta=10^{-4}$} & \multicolumn{3}{c}{$\eta=5{\times}10^{-4}$} \\
\cmidrule(lr){2-4}\cmidrule(lr){5-7}
$r{+}1$ & Reuse & Refresh & Time & Reuse & Refresh & Time \\
\midrule
1 & 81.2 & 90.6 & 0.72 & 55.7 & 96.2 & 0.90 \\
3 & 93.4 & 44.5 & 0.40 & 79.5 & 89.7 & 0.77 \\
5 & 95.0 & 25.3 & 0.32 & 85.1 & 81.9 & 0.72 \\
9 & 95.8 & 11.3 & 0.29 & 88.9 & 70.6 & 0.71 \\
15 & 96.1 & 5.7 & 0.33 & 91.0 & 60.0 & 0.78 \\
\bottomrule
\end{tabular}
\end{table}

%% file: tables/reuse_table.tex
\begin{table}[h]
\centering
\caption{\textbf{Serving new requests from persistent graphs}: \method{}'s throughput over GQR's scorer (geometric means over datasets), replaying one graph captured per batch (replay, \cref{sec:main}) and serving every batch through a graph captured once per shape, including all input updates (served). At $B=1$, \method{} uses the single-request launch configuration, chosen as in \cref{tab:serving}.}
\label{tab:reuse}
\footnotesize
\setlength{\tabcolsep}{3.5pt}
\begin{tabular}{lrrrrrr}
\toprule
 & \multicolumn{2}{c}{$B=1$} & \multicolumn{2}{c}{$B=16$} & \multicolumn{2}{c}{$B=64$} \\
\cmidrule(lr){2-3}\cmidrule(lr){4-5}\cmidrule(lr){6-7}
Retriever & replay & served & replay & served & replay & served \\
\midrule
ColNomic, clean & 1.08 & 1.02 & 5.58 & 3.45 & 7.47 & 3.81 \\
ColNomic, official & 1.00 & 0.84 & 3.56 & 2.77 & 4.92 & 3.19 \\
ColPali & 1.05 & 0.99 & 5.45 & 3.33 & 6.60 & 3.76 \\
ColBERTv2 (BEIR) & 0.92 & 1.15 & 2.91 & 1.92 & 3.69 & 1.94 \\
all & 1.03 & 0.96 & 4.53 & 3.02 & 5.93 & 3.37 \\
\bottomrule
\end{tabular}
\end{table}

%% file: tables/latency_fused_table.tex
\begin{table}[t]
\centering
\caption{Latency (ms) of one whole TTO run ($B=1$, pool given) at each dataset's operating point (guide: Qwen3; geometric means over datasets of medians over twelve test queries; ColBERTv2 on BEIR, the others on ViDoRe). Released: GQR's loop, eager; Autograd: GQR's scorer in the autograd loop, captured; fused loop: ours, with GQR's scorer, FLASH-MaxSim (FP32 or $^\dagger$TF32, not exact) or \method{} (the exact operator selected on development queries). Right: speedups of \method{} over the same-named columns. ColNomic$^\ast$: official zero-padded queries.}
\label{tab:latency-fused}
\small
\setlength{\tabcolsep}{4pt}
\begin{tabular}{lrrrrr>{\columncolor{cgAccent!8}}rrrr}
\toprule
 & & & \multicolumn{4}{c}{Fused loop (ours)} & \multicolumn{3}{c}{\method: speedup over} \\
\cmidrule(lr){4-7}\cmidrule(lr){8-10}
Primary & Released & Autograd & GQR & \begin{tabular}[b]{@{}c@{}}FLASH\\FP32\end{tabular} & \begin{tabular}[b]{@{}c@{}}FLASH\\TF32$^\dagger$\end{tabular} & \method & Released & Autograd & GQR \\
\midrule
ColNomic & 30.5 & 2.14 & 0.78 & 4.90 & 0.89 & 0.73 & 42 & 2.93 & 1.07 \\
ColNomic$^\ast$ & 31.7 & 2.53 & 0.97 & 5.78 & 1.03 & 0.96 & 33 & 2.63 & 1.00 \\
ColPali & 25.0 & 1.99 & 0.80 & 5.53 & 0.92 & 0.76 & 33 & 2.63 & 1.06 \\
ColBERTv2 & 16.6 & 0.97 & 0.32 & 0.81 & 0.28 & 0.36 & 46 & 2.73 & 0.91 \\
\bottomrule
\end{tabular}
\end{table}

%% file: tables/e2e_table.tex
\begin{table}[h]
\centering
\caption{\textbf{The connected pipeline} on one A100 (ms; medians over datasets): query encoding, first stage, TTO in a persistent graph with input updates, and final ranking, each consuming the previous stage's output. Total: end-to-end time per request with \method{}'s operator (single requests in the single-request launch configuration) or GQR's scorer in the fused loop; stage times and TTO shares come from a second, stage-synchronized pass. The two exact operators, in both launch configurations, return identical bits on all 7{,}021 requests.}
\label{tab:e2e}
\footnotesize
\setlength{\tabcolsep}{3pt}
\begin{tabular}{lrrrrrrrrr}
\toprule
 & \multicolumn{6}{c}{one request} & \multicolumn{3}{c}{batch of 64, per query} \\
\cmidrule(lr){2-7}\cmidrule(lr){8-10}
Setting & encode & 1st stage & TTO & total & GQR & TTO \% & total & GQR & TTO \% \\
\midrule
ColNomic & 80.7 & 1.06 & 1.84 & 83.9 & 83.9 & 2.2 & 7.20 & 8.16 & 5.7 \\
ColPali & 55.5 & 1.14 & 1.16 & 58.1 & 60.3 & 2.0 & 5.15 & 5.85 & 9.2 \\
ColBERTv2 & 47.5 & 2.79 & 0.74 & 51.6 & 52.9 & 1.4 & 5.32 & 5.40 & 2.4 \\
ReFIT & 10.2 & 266.3 & 1.17 & 280.3 & 278.9 & 0.4 & 206.5 & 206.2 & 0.1 \\
\bottomrule
\end{tabular}
\end{table}

%% file: tables/kernel_table.tex
\begin{table}[h]
\centering
\caption{\textbf{Where a single request's time goes} (share of the graph replay in \%, median over 44 combinations, $B=1$, kernels recorded inside the replays). Scoring: library matrix products and reductions, FLASH-MaxSim, or FP32 scans of the dense twin. Medians need not add up to 100.}
\label{tab:kernels}
\small
\setlength{\tabcolsep}{4.5pt}
\begin{tabular}{lrrrrrrrrr}
\toprule
Operator & cert. & TC filter & verify & refresh & merge & scoring & update & memset & gaps \\
\midrule
GQR scorer & -- & -- & -- & -- & -- & 70 & 28 & -- & 1 \\
FLASH-MaxSim FP32 & -- & -- & -- & -- & -- & 95 & 4 & 1 & -- \\
dense twin (FP32) & -- & -- & -- & 80 & 11 & -- & 8 & -- & 1 \\
\method{}, exact dense & -- & 11 & 39 & 35 & 6 & -- & 8 & -- & 1 \\
\quad single-request launch & -- & 25 & 13 & 30 & 11 & -- & 18 & -- & 1 \\
\method{}, certified & 17 & -- & -- & 51 & 20 & -- & 6 & 3 & 1 \\
\quad single-request launch & 25 & -- & -- & 39 & 16 & -- & 10 & 5 & -- \\
\bottomrule
\end{tabular}
\end{table}

%% file: tables/ce_table.tex
\begin{table}[t]
\centering
\caption{Distilling bge-reranker-v2-m3 into ColBERTv2 queries over the top-100, then retrieving from the whole corpus. Teacher: the cross-encoder's order of the top-100; $\eta$, $T$: selected step size and steps. $^\ast$$p<0.05$ against ColBERTv2 (paired permutation test). Right: TTO-loop throughput of \method{} at $B=64$ over GQR's scorer and FLASH-MaxSim FP32 (average: geometric mean).}
\label{tab:ce}
\small
\setlength{\tabcolsep}{3pt}
\begin{tabular}{lrr<{\hspace{3pt}}rrr<{\hspace{3pt}}r@{}lrrr}
\toprule
 & \multicolumn{3}{c}{nDCG@10 (\%)} & \multicolumn{2}{c}{Recall@100 (\%)} & & & & \multicolumn{2}{c}{$B=64$ speedup} \\
\cmidrule(lr){2-4}\cmidrule(lr){5-6}\cmidrule(lr){10-11}
Dataset & ColBERTv2 & +TTO & Teacher & ColBERTv2 & +TTO & \multicolumn{2}{c}{$\eta$} & $T$ & vs GQR & vs FP32 \\
\midrule
SciFact & 64.5 & 71.2\rlap{$^\ast$} & 71.3 & 89.0 & 92.2\rlap{$^\ast$} & 0 & .5 & 10 & 4.01 & 4.30 \\
NFCorpus & 33.5 & 35.4\rlap{$^\ast$} & 34.2 & 27.9 & 28.9 & 0 & .1 & 10 & 4.21 & 4.51 \\
FiQA & 34.7 & 41.0\rlap{$^\ast$} & 41.2 & 63.3 & 64.7 & 0 & .2 & 50 & 4.04 & 4.22 \\
SciDocs & 15.7 & 18.5\rlap{$^\ast$} & 17.7 & 36.2 & 40.5\rlap{$^\ast$} & 0 & .01 & 5 & 4.29 & 4.53 \\
\midrule
Average & 37.1 & 41.5 & 41.1 & 54.1 & 56.6 & & & & 4.13 & 4.39 \\
\bottomrule
\end{tabular}
\end{table}